\pdfoutput=1
\documentclass[10pt,twocolumn,letterpaper]{article}
\providecommand{\fcpnew}[1]{#1}
\providecommand{\tealnew}[1]{#1}
\newenvironment{newtext}{}{}

\PassOptionsToPackage{table}{xcolor}
\usepackage[pagenumbers]{cvpr}      %

\usepackage{adjustbox}
\usepackage{multirow}
\usepackage{bbm}
\usepackage{dsfont}
\usepackage{array}
\usepackage{wrapfig}
\usepackage{makecell}
\usepackage{tabularx}
\usepackage{tikz}

\usepackage[accsupp]{axessibility}

\usepackage{pgfplots}
\pgfplotsset{compat=1.18}
\usepgfplotslibrary{groupplots}
\usetikzlibrary{calc}

\usepackage{pifont}
\newcommand{\cmark}{\ding{51}}
\newcommand{\xmark}{\ding{55}}

\usepackage[markup=underlined]{changes}
\definechangesauthor[name={Dion}, color=blue]{dion}

\usepackage{titletoc}
\usepackage{appendix}
\usepackage{cuted}
\newcommand{\authcount}[1]{}

\definecolor{oursblue}{rgb}{0.85,0.92,1.0}
\definecolor{myOrange}{HTML}{D67C41}
\definecolor{myBlue}{HTML}{597EA3}
\definecolor{myTeal}{HTML}{2F9C8C}

\definecolor{appleblue}{RGB}{80,122,255}
\definecolor{applepink}{RGB}{217,127,174}
\definecolor{appleteal}{RGB}{85,163,152}
\definecolor{applepurple}{RGB}{138,107,221}
\definecolor{applemustard}{RGB}{234,179,77}
\definecolor{appleorange}{RGB}{255,127,80}
\definecolor{applegreen}{RGB}{52,199,89}
\definecolor{appleyellow}{RGB}{255,204,0}
\colorlet{oursblue}{appleteal!20}  %

\definecolor{bocpdcol}{HTML}{C98B47}
\definecolor{cusumcol}{HTML}{73A67E}
\definecolor{linconstcol}{HTML}{C26D6D}
\definecolor{linlinecol}{HTML}{8F79B8}
\definecolor{mtcscol}{HTML}{5D86B8}

\definecolor{qwen2bcol}{HTML}{56B4E9} %
\definecolor{qwen8bcol}{HTML}{0072B2} %
\definecolor{wemm2bcol}{HTML}{E69F00} %
\definecolor{wemm8bcol}{HTML}{D55E00} %

\definecolor{pairembedcol}{HTML}{477AAF}
\definecolor{pairscancol}{HTML}{168679}
\definecolor{boundaryscancol}{HTML}{62953F}
\definecolor{rerankercol}{HTML}{9261A9}
\definecolor{sequencecol}{HTML}{DC8854}
\definecolor{captioncol}{HTML}{84919E}
\definecolor{cusumcol}{HTML}{B45569}
\definecolor{bocpdcol}{HTML}{9A7832}
\definecolor{linsegcol}{HTML}{3F94A7}

\usepackage{placeins}

\makeatletter
\renewcommand\paragraph{\@startsection{paragraph}{4}{\z@}{2pt \@plus 1pt \@minus 1pt}{-1em}{\normalfont\normalsize\bfseries}}
\makeatother
\newcommand{\suptabscale}{0.7}        %
\newcommand{\suptabunscale}{1.42857}

\makeatletter\patchcmd{\@maketitle}{\vskip .375in}{}{}{}\makeatother
\AtEndEnvironment{abstract}{ Project page: {\urlstyle{same}\url{https://vrg.fel.cvut.cz/changescan}}}   %
\definecolor{cvprblue}{rgb}{0.21,0.49,0.74}
\usepackage[pagebackref,breaklinks,colorlinks,allcolors=cvprblue]{hyperref}

\def\confName{CVPR}
\def\confYear{2027}

\title{Finding Changes on Earth: \\ Open-Vocabulary Change Localization in Earth Observation}

\author{Dionysis Christopoulos$^{1}$ \quad Bill Psomas$^{2}$ \quad Sotirios Spanos$^{1}$ \quad Valerio Marsocci$^{3}$\\
Valsamis Ntouskos$^{4}$ \quad Giorgos Tolias$^{2}$ \quad Konstantinos Karantzalos$^{1}$\\[2pt]
$^{1}$National Technical University of Athens \quad $^{2}$VRG, FEE, Czech Technical University in Prague\\
$^{3}$European Space Agency \quad $^{4}$Mercatorum University
}

\begin{document}
\maketitle

\def\Lqtrain{\ensuremath{L_q^{\text{\tiny \raisebox{2pt}{train}}}}\xspace}
\def\Lxtrain{\ensuremath{L_x^{\text{\tiny \raisebox{2pt}{train}}}}\xspace}
\def\Lqtest{\ensuremath{L_q^{\text{\tiny \raisebox{2pt}{test}}}}\xspace}
\def\Lxtest{\ensuremath{L_x^{\text{\tiny \raisebox{2pt}{test}}}}\xspace}
\def\Lxasmk{\ensuremath{L^{\text{\tiny \raisebox{2pt}{asmk}}}_x}\xspace}

\newcommand{\ione}{i\hspace{-.05em}+\hspace{-.07em}1}

\newcommand{\mypartight}[1]{\noindent {\bf #1}}
\newcommand{\myparagraph}[1]{\vspace{3pt}\noindent\textbf{#1}\xspace}

\newcommand{\optional}[1]{{#1}}
\newcommand{\alert}[1]{{\color{red}{#1}}}
\newcommand{\gt}[1]{{\color{purple}{GT: #1}}}
\newcommand{\gtt}[1]{{\color{purple}{#1}}}
\newcommand{\gtr}[2]{{\color{purple}\st{#1} {#2}}}

\newcommand{\gkz}[1]{{\color{cyan}{GKZ: #1}}}
\newcommand{\gkzt}[1]{{\color{cyan}{#1}}}
\newcommand{\gkzr}[2]{{\color{cyan}\st{#1} {#2}}}

\newcommand{\bp}[1]{{\color{blue}{BP: #1}}}

\newcommand{\am}[1]{{\color{orange}{AM: #1}}}
\newcommand{\amt}[1]{{\color{orange}{#1}}}
\newcommand{\amr}[2]{{\color{orange}\st{#1} {#2}}}

\newcommand{\gray}[1]{{\color{gray}{#1}}}

\definecolor{appleblue}{RGB}{0,122,255}

\newcolumntype{Y}{>{\centering\arraybackslash}p{4em}}

\def\roxf{$\mathcal{R}$Oxford\xspace}
\def\rox{$\mathcal{R}$Oxf\xspace}
\def\ro{$\mathcal{R}$O\xspace}
\def\rpar{$\mathcal{R}$Paris\xspace}
\def\rpa{$\mathcal{R}$Par\xspace}
\def\rp{$\mathcal{R}$P\xspace}
\def\rdis{$\mathcal{R}$1M\xspace}

\def\dataset{FCEarth\xspace}
\def\ourdataset{FCPrague\xspace}

\def\mtcs{ChangeScan\xspace}
\def\mtcsp{SpanScan\xspace}
\def\mtcsb{StepScan\xspace}
\def\quacs{ChangeQuARI\xspace}   %

\newcommand\resnet[3]{\ensuremath{\prescript{#2}{}{\mathtt{R}}{#1}_{\scriptscriptstyle #3}}\xspace}

\newcommand{\uAP}{$\mu$AP\xspace} %
\newcommand{\ours}{S\uAP} %

\newcommand{\stddev}[1]{\textsubscript{$\pm$#1}}

\newcommand{\diffup}[1]{{\color{OliveGreen}{($\uparrow$ #1)}}}
\newcommand{\diffdown}[1]{{\color{BrickRed}{($\downarrow$ #1)}}}

\newcolumntype{C}{>{\raggedleft\arraybackslash}p{18pt}}

\def\nmsp{\hspace{-6pt}}
\def\nssp{\hspace{-3pt}}
\def\nxssp{\hspace{-1pt}}
\def\zsp{\hspace{0pt}}
\def\xssp{\hspace{1pt}}
\def\ssp{\hspace{3pt}}
\def\msp{\hspace{6pt}}
\def\mlsp{\hspace{9pt}}
\def\lsp{\hspace{12pt}}
\def\xlsp{\hspace{20pt}}

\newcommand{\head}[1]{{\smallskip\noindent\bf #1}}
\newcommand{\equ}[1]{(\ref{equ:#1})\xspace}

\newcommand{\nn}[1]{\ensuremath{\text{NN}_{#1}}\xspace}
\def\l1{\ensuremath{\ell_1}\xspace}
\def\l2{\ensuremath{\ell_2}\xspace}

\newcommand{\tran}{^\top}
\newcommand{\mtran}{^{-\top}}
\newcommand{\zcol}{\mathbf{0}}
\newcommand{\zrow}{\zcol\tran}

\newcommand{\ind}{\mathds{1}}
\newcommand{\expect}{\mathbb{E}}
\newcommand{\nat}{\mathbb{N}}
\newcommand{\zahl}{\mathbb{Z}}
\newcommand{\real}{\mathbb{R}}
\newcommand{\proj}{\mathbb{P}}
\newcommand{\prob}{\mathbf{Pr}}

\newcommand{\mif}{\textrm{if }}
\newcommand{\other}{\textrm{otherwise}}
\newcommand{\minimize}{\textrm{minimize }}
\newcommand{\maximize}{\textrm{maximize }}

\newcommand{\id}{\operatorname{id}}
\newcommand{\const}{\operatorname{const}}
\newcommand{\sgn}{\operatorname{sgn}}
\newcommand{\erf}{\operatorname{erf}}
\newcommand{\var}{\operatorname{Var}}
\newcommand{\mean}{\operatorname{mean}}
\newcommand{\trace}{\operatorname{tr}}
\newcommand{\diag}{\operatorname{diag}}
\newcommand{\vect}{\operatorname{vec}}
\newcommand{\cov}{\operatorname{cov}}

\newcommand{\softmax}{\operatorname{softmax}}
\newcommand{\clip}{\operatorname{clip}}

\newcommand{\defn}{\mathrel{:=}}
\newcommand{\peq}{\mathrel{+\!=}}
\newcommand{\meq}{\mathrel{-\!=}}

\newcommand{\floor}[1]{\left\lfloor{#1}\right\rfloor}
\newcommand{\ceil}[1]{\left\lceil{#1}\right\rceil}
\newcommand{\inner}[1]{\left\langle{#1}\right\rangle}
\newcommand{\norm}[1]{\left\|{#1}\right\|}
\newcommand{\frob}[1]{\norm{#1}_F}
\newcommand{\card}[1]{\left|{#1}\right|\xspace}
\newcommand{\diff}{\mathrm{d}}
\newcommand{\der}[3][]{\frac{d^{#1}#2}{d#3^{#1}}}
\newcommand{\pder}[3][]{\frac{\partial^{#1}{#2}}{\partial{#3^{#1}}}}
\newcommand{\ipder}[3][]{\partial^{#1}{#2}/\partial{#3^{#1}}}
\newcommand{\dder}[3]{\frac{\partial^2{#1}}{\partial{#2}\partial{#3}}}

\newcommand{\wb}[1]{\overline{#1}}
\newcommand{\wt}[1]{\widetilde{#1}}

\newcommand{\cA}{\mathcal{A}}
\newcommand{\cB}{\mathcal{B}}
\newcommand{\cC}{\mathcal{C}}
\newcommand{\cD}{\mathcal{D}}
\newcommand{\cE}{\mathcal{E}}
\newcommand{\cF}{\mathcal{F}}
\newcommand{\cG}{\mathcal{G}}
\newcommand{\cH}{\mathcal{H}}
\newcommand{\cI}{\mathcal{I}}
\newcommand{\cJ}{\mathcal{J}}
\newcommand{\cK}{\mathcal{K}}
\newcommand{\cL}{\mathcal{L}}
\newcommand{\cM}{\mathcal{M}}
\newcommand{\cN}{\mathcal{N}}
\newcommand{\cO}{\mathcal{O}}
\newcommand{\cP}{\mathcal{P}}
\newcommand{\cQ}{\mathcal{Q}}
\newcommand{\cR}{\mathcal{R}}
\newcommand{\cS}{\mathcal{S}}
\newcommand{\cT}{\mathcal{T}}
\newcommand{\cU}{\mathcal{U}}
\newcommand{\cV}{\mathcal{V}}
\newcommand{\cW}{\mathcal{W}}
\newcommand{\cX}{\mathcal{X}}
\newcommand{\cY}{\mathcal{Y}}
\newcommand{\cZ}{\mathcal{Z}}

\newcommand{\vA}{\mathbf{A}}
\newcommand{\vB}{\mathbf{B}}
\newcommand{\vC}{\mathbf{C}}
\newcommand{\vD}{\mathbf{D}}
\newcommand{\vE}{\mathbf{E}}
\newcommand{\vF}{\mathbf{F}}
\newcommand{\vG}{\mathbf{G}}
\newcommand{\vH}{\mathbf{H}}
\newcommand{\vI}{\mathbf{I}}
\newcommand{\vJ}{\mathbf{J}}
\newcommand{\vK}{\mathbf{K}}
\newcommand{\vL}{\mathbf{L}}
\newcommand{\vM}{\mathbf{M}}
\newcommand{\vN}{\mathbf{N}}
\newcommand{\vO}{\mathbf{O}}
\newcommand{\vP}{\mathbf{P}}
\newcommand{\vQ}{\mathbf{Q}}
\newcommand{\vR}{\mathbf{R}}
\newcommand{\vS}{\mathbf{S}}
\newcommand{\vT}{\mathbf{T}}
\newcommand{\vU}{\mathbf{U}}
\newcommand{\vV}{\mathbf{V}}
\newcommand{\vW}{\mathbf{W}}
\newcommand{\vX}{\mathbf{X}}
\newcommand{\vY}{\mathbf{Y}}
\newcommand{\vZ}{\mathbf{Z}}

\newcommand{\va}{\mathbf{a}}
\newcommand{\vb}{\mathbf{b}}
\newcommand{\vc}{\mathbf{c}}
\newcommand{\vd}{\mathbf{d}}
\newcommand{\ve}{\mathbf{e}}
\newcommand{\vf}{\mathbf{f}}
\newcommand{\vg}{\mathbf{g}}
\newcommand{\vh}{\mathbf{h}}
\newcommand{\vi}{\mathbf{i}}
\newcommand{\vj}{\mathbf{j}}
\newcommand{\vk}{\mathbf{k}}
\newcommand{\vl}{\mathbf{l}}
\newcommand{\vm}{\mathbf{m}}
\newcommand{\vn}{\mathbf{n}}
\newcommand{\vo}{\mathbf{o}}
\newcommand{\vp}{\mathbf{p}}
\newcommand{\vq}{\mathbf{q}}
\newcommand{\vr}{\mathbf{r}}
\newcommand{\Vs}{\mathbf{s}}
\newcommand{\vt}{\mathbf{t}}
\newcommand{\vu}{\mathbf{u}}
\newcommand{\vv}{\mathbf{v}}
\newcommand{\vw}{\mathbf{w}}
\newcommand{\vx}{\mathbf{x}}
\newcommand{\vy}{\mathbf{y}}
\newcommand{\vz}{\mathbf{z}}

\newcommand{\vone}{\mathbf{1}}
\newcommand{\vzero}{\mathbf{0}}

\newcommand{\valpha}{{\boldsymbol{\alpha}}}
\newcommand{\vbeta}{{\boldsymbol{\beta}}}
\newcommand{\vgamma}{{\boldsymbol{\gamma}}}
\newcommand{\vdelta}{{\boldsymbol{\delta}}}
\newcommand{\vepsilon}{{\boldsymbol{\epsilon}}}
\newcommand{\vzeta}{{\boldsymbol{\zeta}}}
\newcommand{\veta}{{\boldsymbol{\eta}}}
\newcommand{\vtheta}{{\boldsymbol{\theta}}}
\newcommand{\viota}{{\boldsymbol{\iota}}}
\newcommand{\vkappa}{{\boldsymbol{\kappa}}}
\newcommand{\vlambda}{{\boldsymbol{\lambda}}}
\newcommand{\vmu}{{\boldsymbol{\mu}}}
\newcommand{\vnu}{{\boldsymbol{\nu}}}
\newcommand{\vxi}{{\boldsymbol{\xi}}}
\newcommand{\vomikron}{{\boldsymbol{\omikron}}}
\newcommand{\vpi}{{\boldsymbol{\pi}}}
\newcommand{\vrho}{{\boldsymbol{\rho}}}
\newcommand{\vsigma}{{\boldsymbol{\sigma}}}
\newcommand{\vtau}{{\boldsymbol{\tau}}}
\newcommand{\vupsilon}{{\boldsymbol{\upsilon}}}
\newcommand{\vphi}{{\boldsymbol{\phi}}}
\newcommand{\vchi}{{\boldsymbol{\chi}}}
\newcommand{\vpsi}{{\boldsymbol{\psi}}}
\newcommand{\vomega}{{\boldsymbol{\omega}}}

\newcommand{\rLambda}{\mathrm{\Lambda}}
\newcommand{\rSigma}{\mathrm{\Sigma}}

\makeatletter
\DeclareRobustCommand\onedot{\futurelet\@let@token\@onedot}
\def\@onedot{\ifx\@let@token.\else.\null\fi\xspace}
\def\eg{\emph{e.g}\onedot} \def\Eg{\emph{E.g}\onedot}
\def\ie{\emph{i.e}\onedot} \def\Ie{\emph{I.e}\onedot}
\def\vs{\emph{vs\onedot}}
\def\cf{\emph{cf}\onedot} \def\Cf{\emph{C.f}\onedot}
\def\etc{\emph{etc}\onedot} \def\vs{\emph{vs}\onedot}
\def\wrt{w.r.t\onedot} \def\dof{d.o.f\onedot}
\def\etal{\emph{et al}\onedot}
\makeatother

\newcommand\rurl[1]{%
  \href{https://#1}{\nolinkurl{#1}}%
}

\newcommand{\bentarrow}[1][]{%
  \begin{tikzpicture}[#1]%
    \draw (0,0.7ex) -- (0,0) -- (0.75em,0);
    \draw (0.55em,0.2em) -- (0.75em,0) -- (0.55em,-0.2em);
  \end{tikzpicture}%
}

\definecolor{higha}{HTML}{009b10} %
\definecolor{lowa}{HTML}{ec462e}  %
\definecolor{mediuma}{HTML}{FFFFFF} %

\newcommand*{\opacitya}{50} %
\newcommand*{\minvalcolora}{2.5} %
\newcommand*{\midvalcolora}{11.6} %
\newcommand*{\maxvalcolora}{37.3} %
\newcommand{\grca}[1]{
    \ifdim #1pt < \midvalcolora pt
        \pgfmathparse{(#1-\minvalcolora)/(\midvalcolora-\minvalcolora)}
        \let\normalizedval\pgfmathresult
    
        \pgfmathparse{100*(\normalizedval)^(2.0)} 
        \xdef\tempa{\pgfmathresult}
        \pgfmathparse{min(100,max(0,\tempa))}
        \xdef\tempa{\pgfmathresult}
    
        \cellcolor{mediuma!\tempa!lowa!\opacitya} #1
    \else
        \pgfmathparse{(#1-\midvalcolora)/(\maxvalcolora-\midvalcolora)}
        \let\normalizedval\pgfmathresult
    
        \pgfmathparse{100*(\normalizedval)^(2.0)}
        \xdef\tempa{\pgfmathresult}
        \pgfmathparse{min(100,max(0,\tempa))}
        \xdef\tempa{\pgfmathresult}
    
        \cellcolor{higha!\tempa!mediuma!\opacitya} #1
    \fi
}

\definecolor{highb}{HTML}{009b10} %
\definecolor{lowb}{HTML}{ec462e}  %
\definecolor{mediumb}{HTML}{FFFFFF} %

\newcommand*{\opacityb}{50} %
\newcommand*{\minvalcolorb}{1.8} %
\newcommand*{\midvalcolorb}{8.6} %
\newcommand*{\maxvalcolorb}{31.3} %
\newcommand{\grcb}[1]{
    \ifdim #1pt < \midvalcolorb pt
        \pgfmathparse{(#1-\minvalcolorb)/(\midvalcolorb-\minvalcolorb)}
        \let\normalizedval\pgfmathresult
    
        \pgfmathparse{100*(\normalizedval)^(2.0)} 
        \xdef\tempa{\pgfmathresult}
        \pgfmathparse{min(100,max(0,\tempa))}
        \xdef\tempa{\pgfmathresult}
    
        \cellcolor{mediumb!\tempa!lowb!\opacityb} #1
    \else
        \pgfmathparse{(#1-\midvalcolorb)/(\maxvalcolorb-\midvalcolorb)}
        \let\normalizedval\pgfmathresult
    
        \pgfmathparse{100*(\normalizedval)^(2.0)}
        \xdef\tempa{\pgfmathresult}
        \pgfmathparse{min(100,max(0,\tempa))}
        \xdef\tempa{\pgfmathresult}
    
        \cellcolor{highb!\tempa!mediumb!\opacityb} #1
    \fi
}

\definecolor{highc}{HTML}{009b10} %
\definecolor{lowc}{HTML}{ec462e}  %
\definecolor{mediumc}{HTML}{FFFFFF} %

\newcommand*{\opacityc}{50} %
\newcommand*{\minvalcolorc}{1.7} %
\newcommand*{\midvalcolorc}{5.9} %
\newcommand*{\maxvalcolorc}{20.8} %
\newcommand{\grcc}[1]{
    \ifdim #1pt < \midvalcolorc pt
        \pgfmathparse{(#1-\minvalcolorc)/(\midvalcolorc-\minvalcolorc)}
        \let\normalizedval\pgfmathresult
    
        \pgfmathparse{100*(\normalizedval)^(2.0)} 
        \xdef\tempa{\pgfmathresult}
        \pgfmathparse{min(100,max(0,\tempa))}
        \xdef\tempa{\pgfmathresult}
    
        \cellcolor{mediumc!\tempa!lowc!\opacityc} #1
    \else
        \pgfmathparse{(#1-\midvalcolorc)/(\maxvalcolorc-\midvalcolorc)}
        \let\normalizedval\pgfmathresult
    
        \pgfmathparse{100*(\normalizedval)^(2.0)}
        \xdef\tempa{\pgfmathresult}
        \pgfmathparse{min(100,max(0,\tempa))}
        \xdef\tempa{\pgfmathresult}
    
        \cellcolor{highc!\tempa!mediumc!\opacityc} #1
    \fi
}

\definecolor{highd}{HTML}{009b10} %
\definecolor{lowd}{HTML}{ec462e}  %
\definecolor{mediumd}{HTML}{FFFFFF} %

\newcommand*{\opacityd}{50} %
\newcommand*{\minvalcolord}{1.5} %
\newcommand*{\midvalcolord}{7.5} %
\newcommand*{\maxvalcolord}{19.8} %
\newcommand{\grcd}[1]{
    \ifdim #1pt < \midvalcolord pt
        \pgfmathparse{(#1-\minvalcolord)/(\midvalcolord-\minvalcolord)}
        \let\normalizedval\pgfmathresult
    
        \pgfmathparse{100*(\normalizedval)^(2.0)} 
        \xdef\tempa{\pgfmathresult}
        \pgfmathparse{min(100,max(0,\tempa))}
        \xdef\tempa{\pgfmathresult}
    
        \cellcolor{mediumd!\tempa!lowd!\opacityd} #1
    \else
        \pgfmathparse{(#1-\midvalcolord)/(\maxvalcolord-\midvalcolord)}
        \let\normalizedval\pgfmathresult
    
        \pgfmathparse{100*(\normalizedval)^(2.0)}
        \xdef\tempa{\pgfmathresult}
        \pgfmathparse{min(100,max(0,\tempa))}
        \xdef\tempa{\pgfmathresult}
    
        \cellcolor{highd!\tempa!mediumd!\opacityd} #1
    \fi
}

\definecolor{highe}{HTML}{009b10} %
\definecolor{lowe}{HTML}{ec462e}  %
\definecolor{mediume}{HTML}{FFFFFF} %

\newcommand*{\opacitye}{50} %
\newcommand*{\minvalcolore}{2.3} %
\newcommand*{\midvalcolore}{10.6} %
\newcommand*{\maxvalcolore}{24.7} %
\newcommand{\grce}[1]{
    \ifdim #1pt < \midvalcolore pt
        \pgfmathparse{(#1-\minvalcolore)/(\midvalcolore-\minvalcolore)}
        \let\normalizedval\pgfmathresult
    
        \pgfmathparse{100*(\normalizedval)^(2.0)} 
        \xdef\tempa{\pgfmathresult}
        \pgfmathparse{min(100,max(0,\tempa))}
        \xdef\tempa{\pgfmathresult}
    
        \cellcolor{mediume!\tempa!lowe!\opacitye} #1
    \else
        \pgfmathparse{(#1-\midvalcolore)/(\maxvalcolore-\midvalcolore)}
        \let\normalizedval\pgfmathresult
    
        \pgfmathparse{100*(\normalizedval)^(2.0)}
        \xdef\tempa{\pgfmathresult}
        \pgfmathparse{min(100,max(0,\tempa))}
        \xdef\tempa{\pgfmathresult}
    
        \cellcolor{highe!\tempa!mediume!\opacitye} #1
    \fi
}

\newcommand{\amescol}{cyan}
\newcommand{\sglipcol}{OliveGreen}
\newcommand{\dinocol}{BrickRed}
\newcommand{\globalcol}{BrickRed}

\definecolor{lightred}{RGB}{231, 76, 60}   
\definecolor{lightblue}{RGB}{54, 69, 79}
\definecolor{lightgreen}{RGB}{50, 205, 50} 

\definecolor{appleblue}{RGB}{80,122,255}  %
\definecolor{applepink}{RGB}{217,127,174}  %
\definecolor{appleteal}{RGB}{85,163,152}  %
\definecolor{applepurple}{RGB}{138,107,221}  %
\definecolor{applemustard}{RGB}{234,179,77}  %
\definecolor{appleorange}{RGB}{255,127,80}  %
\definecolor{applegreen}{RGB}{52,199,89}
\definecolor{appleyellow}{RGB}{255,204,0}

\definecolor{cvprblue}{rgb}{0.21,0.49,0.74}
\definecolor{materialPurple}{rgb}{0.615, 0.275, 1} %
\definecolor{plotlyBlue}{rgb}{0, 0.482, 1} %
\definecolor{plotlyGreen}{rgb}{0.157, 0.655, 0.271} %
\definecolor{plotlyRed}{rgb}{0.863, 0.208, 0.271} %
\definecolor{plotlyOrange}{rgb}{1, 0.757, 0.027} %
\definecolor{plotlyYellow}{rgb}{1, 0.843, 0} %
\definecolor{plotlyCyan}{rgb}{0.09, 0.745, 0.812} %
\definecolor{plotlyMagenta}{rgb}{0.917, 0.722, 0.894} %
\definecolor{plotlyTeal}{rgb}{0, 0.545, 0.455} %
\definecolor{plotlyNavy}{rgb}{0.4, 0.063, 0.949} %
\definecolor{plotlyPurple}{rgb}{0.58, 0.404, 0.741} %
\definecolor{plotlyBrown}{rgb}{0.82, 0.604, 0.416} %
\definecolor{plotlyPink}{rgb}{0.89, 0.467, 0.761} %
\definecolor{plotlyGray}{rgb}{0.498, 0.498, 0.498} %
\definecolor{plotlyLightBlue}{rgb}{0.122, 0.467, 0.706} %
\definecolor{plotlyLightOrange}{rgb}{1, 0.733, 0.471} %
\definecolor{plotlyLightGreen}{rgb}{0.596, 0.875, 0.541} %

\definecolor{calendarPurple}{rgb}{0.635, 0.349, 1.000} %
\definecolor{calendarRed}{rgb}{1.000, 0.420, 0.420} %
\definecolor{calendarPinkRed}{rgb}{1.000, 0.396, 0.518} %
\definecolor{calendarLightPink}{rgb}{1.000, 0.663, 0.663} %
\definecolor{calendarLightPurple}{rgb}{0.847, 0.627, 1.000} %
\definecolor{calendarDarkBlue}{rgb}{0.424, 0.435, 1.000} %
\definecolor{calendarBlue}{rgb}{0.000, 0.620, 1.000} %
\definecolor{calendarGreen}{rgb}{0.000, 0.714, 0.427} %
\definecolor{calendarLightMint}{rgb}{0.678, 0.910, 0.827} %
\definecolor{calendarYellow}{rgb}{1.000, 0.922, 0.231} %
\definecolor{calendarAmber}{rgb}{1.000, 0.757, 0.027} %
\definecolor{calendarOrange}{rgb}{1.000, 0.596, 0.000} %
\definecolor{calendarBrown}{rgb}{0.490, 0.353, 0.314} %
\definecolor{calendarGray}{rgb}{0.710, 0.710, 0.710} %
\definecolor{calendarGrayBlue}{rgb}{0.482, 0.604, 0.631} %
\definecolor{calendarLightBlue}{rgb}{0.647, 0.847, 0.867} %
\definecolor{calendarDarkPurple}{rgb}{0.416, 0.051, 0.678} %

\begin{strip}
\centering
\vspace{-42pt}
\includegraphics[width=\textwidth]{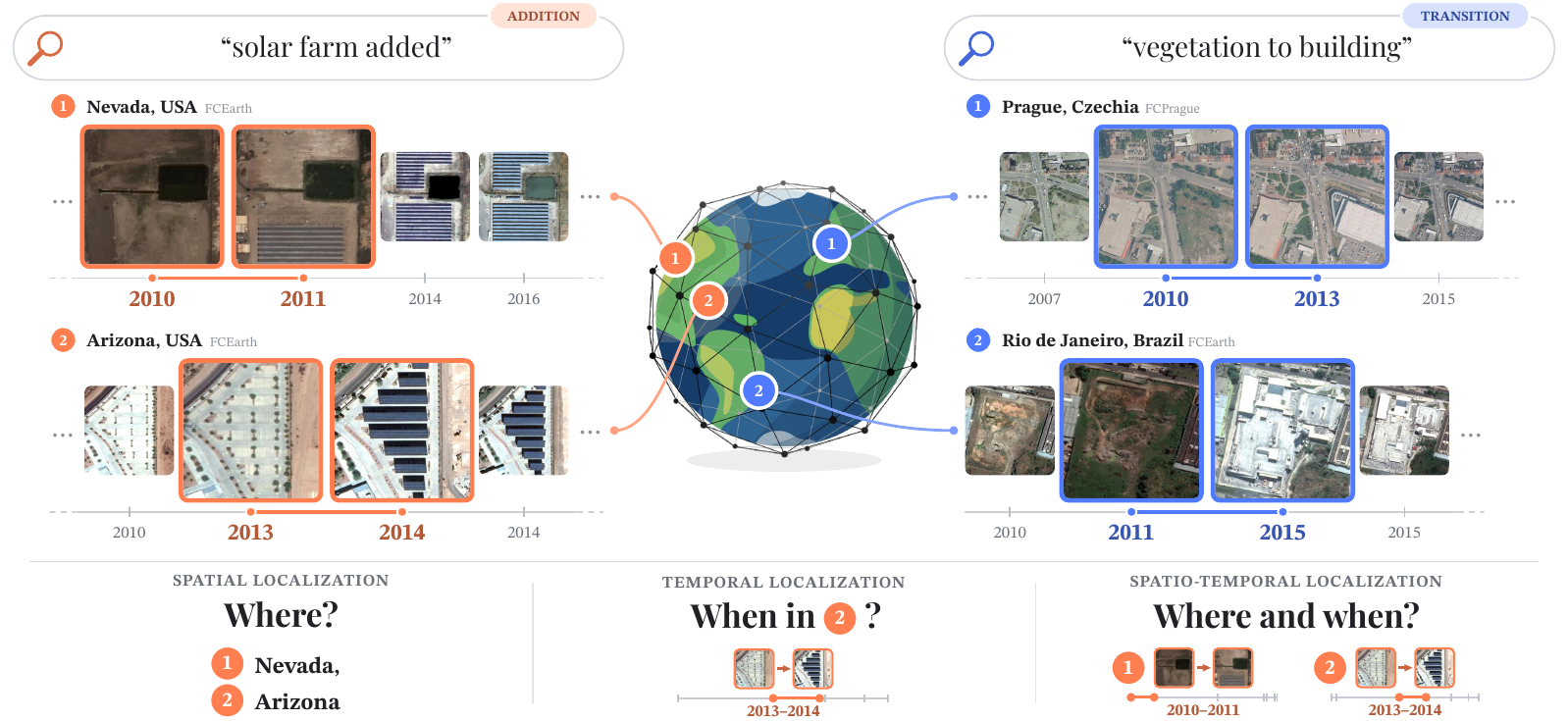}
\vspace{-18pt}
\captionof{figure}{\textbf{Open-vocabulary change localization in Earth observation.} Given a change query in plain words, \eg ``solar farm added'', the three tasks are to find the locations of an archive of image sequences where the change happened (\emph{where}), the interval in which it happened (\emph{when}), and both (\emph{where and when}). Numbers rank each location for its query; colored segments mark ground-truth intervals.}
\label{fig:teaser}
\vspace{-4pt}
\end{strip}

\providecommand{\tealnew}[1]{\textcolor{appleteal}{#1}} %
\providecommand{\fcpnew}[1]{\textcolor{red}{#1}}   %
\begin{abstract}
Earth observation archives hold decades of imagery, yet finding where and when a described change occurred remains an open problem. We formulate open-vocabulary change localization: given a change query in natural language, find where it happened in an archive of image sequences, when, and both. We contribute two datasets annotated from scratch: \dataset, 1,529 satellite sequences from around the world, and \ourdataset, 1,178 new aerial sequences that cover Prague over twenty years. We also introduce \mtcs, a training-free method that works with any vision--language model (VLM): it scores every span of a sequence to find where, and every step to find when. We compare it with 18 baselines from six families, repurposed for the new task. \mtcs is the best method overall on both datasets, answers a query in under a second, and improves as VLMs improve. However, finding a change in space and time is still an open challenge.
\end{abstract}
\providecommand{\tealnew}[1]{\textcolor{appleteal}{#1}} %
\providecommand{\fcpnew}[1]{\textcolor{red}{#1}}   %
\section{Introduction}
\label{sec:intro}

Where were new solar farms built in the last decade, and when? Satellites and aircraft have imaged almost every place on Earth for decades~\cite{longepe2025earth}, so the answer is already in the archives. \emph{Finding} it is another matter.

Existing tools were built for a different question. Change detection compares two images that the user has already chosen~\cite{chen2021remote,marsocci2023inferring}; even its open-vocabulary variants~\cite{dynamicearth2025,zhu2025semantic,guo2026opendpr} assume that the user knows where and when to look. Text-based retrieval ranks image pairs selected in advance~\cite{ferrod2024towards,hoxha2025self,roy2026finding}, so the time of the change is given, not found. Multimodal large language models (MLLMs) localize changes, but only in the sequence a user hands them~\cite{irvin2024teochat,chung2026coordinates}. None of them searches an archive for \emph{where} and \emph{when} a described change happened.

We call this \emph{open-vocabulary change localization} (\Cref{fig:teaser}). The input is a change query in plain words, such as ``solar farm added'', and an archive of image sequences. The output answers three possible questions: \emph{where} did the change happen, \emph{when}, and \emph{both}? To our knowledge, this is the first task to bring open-vocabulary change detection, text-based change retrieval, and temporal localization together, much as moment retrieval did for video~\cite{hendricks2017localizing,escorcia2019temporal}.

Evaluating the task needs annotated sequences. Change descriptions exist mostly for image pairs~\cite{hoxha2022change,liu2022remote,karaca2025robust}, while multi-temporal benchmarks use fixed classes~\cite{toker2022dynamicearthnet,verma2021qfabric}. We build two datasets, both annotated \emph{from scratch} by tracking every change through its sequence. \dataset offers breadth: 1,529 satellite sequences from around the world. \ourdataset offers depth: 1,178 newly collected aerial sequences of Prague, each imaged nine times over twenty years. It covers a whole city, where most locations are distractors and changes must be pinned down in long sequences.

\begin{figure*}[t]
\centering
\includegraphics[width=\textwidth]{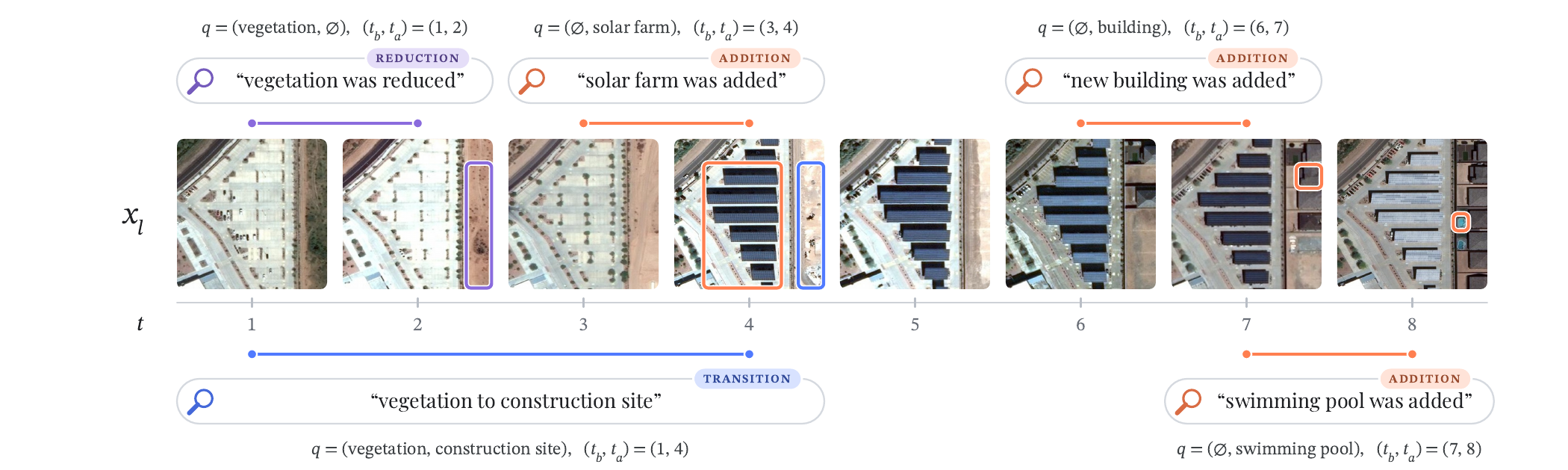} 
\vspace{-18pt}
\caption{\textbf{A sequence $x_l$ of \dataset with five change queries.} Each query is mapped to $q=(s_b,s_a)$, colored by its type and shown with one of its intervals $(t_b,t_a)$, where $t$ indexes the images. Boxes in image $t_a$ mark where the change occurs. The transition from vegetation to construction site passes through bare soil (images 2 and 3), so its $t_b$ and $t_a$ are not consecutive.}
\label{fig:dataset}
\vspace{-10pt}
\end{figure*}

We propose \mtcs, a training-free method that works with any frozen vision--language model (VLM). The VLM produces a similarity curve over the image sequence for each state described by the query. \mtcs ``scans" these curves using two kinds of candidate intervals. It scores every span, \ie, every pair of images: a span from vegetation to the finished building shows the change most clearly, so spans find \emph{where}. It scores every step between consecutive images to find \emph{when}, and combines two steps when a transition passes through an intermediate state, \eg, bare soil before a construction site (\Cref{fig:dataset}). Both scans look at the full image and at each cell of a grid, so that a small change is not lost.

We benchmark \mtcs against 18 baselines from six families, repurposed for the task: from change-point detection and image classification to open-vocabulary change detection and MLLMs. Without training, \mtcs is the best method overall on both datasets, answers a query in under a second, and improves as VLMs improve. The results confirm that where and when need different candidates: with steps instead of spans, \mtcs finds where less well, and with spans instead of steps, it loses more than half of its spatio-temporal AP. Finding a change in space and time remains the open problem: even the best method and VLM reach only 38.4 mAP$_\text{ST}$ on \dataset and 15.9 on \ourdataset. Our contributions are:
\begin{itemize}
\item \textbf{Task.} We formulate open-vocabulary change localization: searching an archive for where and when a described change happened, with three tasks under one protocol.
\item \textbf{Data.} We introduce \dataset and \ourdataset, two datasets annotated from scratch from sequences around the world to a whole city over twenty years.
\item \textbf{Method.} We propose \mtcs, a training-free method that turns any frozen VLM into a change localizer and improves as the VLM improves.
\item \textbf{Benchmark.} We compare \mtcs with 18 baselines from six families over 18 VLMs, and identify spatio-temporal localization in long sequences as the main open challenge.
\end{itemize}

\providecommand{\fcpnew}[1]{\textcolor{red}{#1}}   %
\section{Related Work}
\label{sec:related}

\paragraph{Change detection (CD)} in remote sensing has moved from pixel- and object-based comparison to deep models~\cite{shafique2022deep,bai2023deep,cheng2024change}, from Siamese CNNs~\cite{daudt2018fully} to Transformers~\cite{chen2021remote,bandara2022transformer} and adapted vision foundation models~\cite{li2024new}, which segment a fixed set of change classes~\cite{chen2020spatial,daudt2019multitask,yang2022asymmetric} in a co-registered image pair. Open-vocabulary CD lifts the fixed taxonomy by labeling class-agnostic change proposals~\cite{zheng2024segment} with vision--language models or visual prototypes, often without any training~\cite{dynamicearth2025,zhu2025semantic,guo2026opendpr,omniovcd2026,adaptovcd2026}; vision--language features also guide supervised CD~\cite{dong2024changeclip}. Open-vocabulary segmenters~\cite{li2025segearth,lan2024clearclip,wang2024sclip,carion2026sam3} label a single image; we repurpose them as baselines by comparing their outputs across images. Still, all these methods take the two images as given and output dense masks. In our task, the input is an archive of image sequences, and the output is a ranking of locations, each with a predicted interval of the queried change.

\paragraph{Satellite image time series (SITS)} enable continuous monitoring~\cite{miller2024deep}. Classical methods such as BFAST~\cite{verbesselt2010detecting}, LandTrendr~\cite{kennedy2010detecting}, and CCDC~\cite{zhu2014continuous} fit trend and seasonal models to per-pixel spectral trajectories and detect when a trajectory breaks, much like generic change-point detectors~\cite{page1954continuous,adams2007bayesian}; they flag any departure from the model, regardless of what changed. Deep SITS models~\cite{pelletier2019temporal,garnot2020satellite,garnot2021panoptic,tseng2023lightweight} target crop-type and land-cover mapping with fixed label sets, and multi-temporal benchmarks follow buildings~\cite{vanetten2021multi}, land use, and land cover~\cite{verma2021qfabric,toker2022dynamicearthnet} over time, or support the discovery of change events~\cite{nips2022changeevent}. Datasets with change captions are mostly bi-temporal~\cite{hoxha2022change,liu2022remote,karaca2025robust}; the supplementary material compares them in detail. None of these settings lets a user ask when a described change happened.

\paragraph{Language-driven change understanding and search.}
Language entered change analysis through captioning~\cite{hoxha2022change,liu2022remote,chang2023changes,wang2024ccexpert} and question answering and dialogue~\cite{yuan2022change,liu2024change,deng2024changechat}, which multimodal LLMs extend to longer sequences and to grounding changed regions~\cite{irvin2024teochat,elgendy2024geollava,soni2024earthdial,xuan2025dynamicvl,guo2026tamms,chung2026coordinates}. These models reason about images that a user provides; our task inverts captioning, as the text is the query and the answer is where and when. Text-based retrieval in remote sensing ranks single images~\cite{yuan2022remote,liu2023remoteclip,zhang2024rs5m,wang2024skyscript} and, recently, bi-temporal pairs~\cite{ferrod2024towards,hoxha2025self,roy2026finding}; since each pair is selected in advance, the time of the change is an input rather than a prediction. Concurrent work~\cite{revankar2026needle} anticipates future events by forecasting VLM embeddings, whereas we localize past changes in space and time without training. In video, the closest problems are moment retrieval~\cite{hendricks2017localizing,gao2017tall,lei2021detecting}, its corpus-level~\cite{escorcia2019temporal} and spatio-temporal~\cite{zhang2020does} variants, and object state-change localization~\cite{soucek2022look,xue2024learning}. Satellite and aerial sequences, in contrast, are short, sparsely and irregularly sampled, and acquired by varying sensors; a change appears only as the difference between a before and an after state, possibly several acquisitions apart.

\providecommand{\tealnew}[1]{\textcolor{appleteal}{#1}}
\providecommand{\fcpnew}[1]{\textcolor{red}{#1}}

\section{Task Definition}
\label{sec:task_description}

\subsection{Problem Setup}
We study \emph{change localization}: given a natural-language description of a change, find \emph{where} and \emph{when} it occurs in an archive of satellite image time series.

\paragraph{Locations and sequences.}
The archive covers a set $\mathcal{L}$ of locations, each a fixed area on the ground; the locations may be scattered across the world or cover a whole region (\Cref{sec:dataset}). Each location $l\in\mathcal{L}$ has a time-ordered sequence of co-registered images $x_l=(x_l^1,\ldots,x_l^{T_l})$, whose length $T_l$, acquisition dates, and sensors may differ across locations.

\paragraph{Change queries.}
A change query $q=(s_b,s_a)$ pairs a state $s_b$ of the scene \emph{before} the change with a state $s_a$ of the scene \emph{after} it. Queries are of three types: a \emph{transition} such as ``vegetation to construction site'' maps to $q=(\text{vegetation},\,\text{construction site})$, an \emph{addition} such as ``solar farm was added'' to $q=(\varnothing,\,\text{solar farm})$, and a \emph{reduction} such as ``vegetation was reduced'' to $q=(\text{vegetation},\,\varnothing)$, where $\varnothing$ stands for the absence of the other state. 

\paragraph{Time indices.}
A change of $q$ in sequence $x_l$ occurs between two images with time indices $t_b<t_a$, where $t_b$ is the last image showing $s_b$ before the change and $t_a$ the first image showing $s_a$ after it. For an addition, $t_b$ is therefore the last image without $s_a$, and for a reduction, $t_a$ is the first image without $s_b$; in both cases the two images are always consecutive. For a transition query, the two images can be consecutive, $t_a=t_b+1$, unless the scene passes through an intermediate state, \eg, bare soil between vegetation and a construction site (\Cref{fig:dataset}). 

\paragraph{Ground truth.}
The pair $(t_b,t_a)$ brackets the change in time: it happened after image $t_b$ and before image $t_a$. We call it an \emph{interval} of $q$ in $x_l$. A sequence can contain several intervals of the same query, \eg, two buildings added in different years, or a field that repeatedly loses its vegetation, while objects that change between the same two images share one interval. We denote the set of intervals by $\mathcal{T}_q(l)$ and call the location $l$ \emph{positive} for $q$ if $|\mathcal{T}_q(l)|>0$.

\paragraph{Tasks.}
For a query $q$, localization \emph{in space} means finding the positive locations, and \emph{in time} finding their intervals. The output for $q$ is a confidence score for each location and for each of its candidate intervals $(t_b,t_a)$; the top-scored interval of a location is its \emph{predicted interval} $(\hat{t}_b,\hat{t}_a)$. We define three tasks, each a ranking:
\begin{itemize}
\item \emph{spatial localization} (where?) ranks all locations, and positive locations should be ranked first;
\item \emph{temporal localization} (when?) ranks the candidate intervals of each positive location $l$, and those that match its ground-truth intervals $\mathcal{T}_q(l)$ should be ranked first;
\item \emph{spatio-temporal localization} (where and when?) ranks the candidate intervals of all locations together, and those that match a ground-truth interval of their location should be ranked first.
\end{itemize}
\paragraph{Candidate intervals.}
Where and when search different \emph{candidate intervals}. Where asks whether a location changed, and any pair of images that spans the change shows it, so its candidates are all pairs $t_b<t_a$, the \emph{spans}. When asks for the interval itself, so its candidates are the possible intervals: the \emph{steps} $(t-1,t)$ between consecutive images for an addition or a reduction, whose two images are always consecutive, and all pairs for a transition, which may pass through an intermediate state. Spatio-temporal localization uses the same candidates as temporal localization. Nine images give 36 spans and 8 steps.

\subsection{Evaluation Protocol}
\label{sec:eval_protocol}
We evaluate all three tasks with average precision (AP). Each task ranks a list of $n$ items by their scores: locations, intervals within a positive location, or intervals across all locations. Unscored intervals are ranked last in a fixed pseudo-random order. The ranking gives a vector $\mathbf{y}\in\{0,1\}^n$, where $y_k=1$ if the item at rank $k$ is correct. AP sums the precision at each correct item and divides by the number of ground-truth positives. For spatial localization, an item is correct if the location is positive. For temporal and spatio-temporal localization, correctness follows one-to-one matching with ground-truth intervals, as in object detection; unmatched ground-truth intervals count as missed. We compare intervals using the absolute temporal error
\begin{equation}
\label{eq:ate}
\text{ATE}=\max\big(|\hat{t}_b-t_b|,\;|\hat{t}_a-t_a|\big),
\end{equation}
and is within a tolerance of $\delta$ images if $\text{ATE}\leq\delta$, \ie, if each of its two images is at most $\delta$ images away from the corresponding image of the ground-truth interval. We count offsets in images rather than the temporal overlap (tIoU) used in moment retrieval~\cite{hendricks2017localizing,gao2017tall}, since with a few irregularly spaced images per sequence, tIoU takes few values and depends on the length of the interval. As object detection averages AP over overlap thresholds~\cite{lin2014microsoft}, we average over $\delta\in\{0,1\}$; $\delta=0$ requires the exact interval. All scores are averaged over queries (mAP).

\paragraph{Spatial localization (mAP$_\text{S}$).}
Locations are ranked by their scores, and a location is correct if it is positive. This measures \emph{where} only: the intervals play no role.

\paragraph{Temporal localization (mAP$_\text{T}$).}
Within each positive location $l$, the ranked intervals are matched one-to-one to its intervals $\mathcal{T}_q(l)$ in the ground truth: each of them is matched by at most one ranked interval, the highest-ranked one within $\delta$. Only matched intervals are correct, so further ranked intervals within $\delta$ of an already matched one are incorrect\footnote{An incorrect interval takes a rank and lowers precision. Without this rule, a method could be credited several times for one change by listing small variations of the same interval, \eg, $(3,4)$, $(2,4)$, and $(3,5)$.}. AP is averaged over the positive locations.

\paragraph{Spatio-temporal localization (mAP$_\text{ST}$).}
The candidate intervals of all locations, positive or not, are ranked together by their scores and matched one-to-one to the ground-truth intervals of their locations, as in temporal localization. The ground truth is the intervals $\mathcal{T}_q(l)$ of all positive locations, so a location that changes several times must be found once for each change, and AP is divided by their number. Unlike temporal localization, this needs interval scores that are comparable across locations.

\providecommand{\fcpnew}[1]{\textcolor{red}{#1}}
\providecommand{\prov}[1]{\textcolor{orange}{#1}}
\colorlet{fcecol}{applemustard}            %
\colorlet{fcpcol}{applepink}               %
\colorlet{fcetext}{applemustard!66!black}  %
\colorlet{fcptext}{applepink!72!black}
\colorlet{fcebin1}{applemustard!35}        %
\colorlet{fcebin2}{applemustard!65}
\colorlet{fcebin3}{applemustard}
\colorlet{fcebin4}{applemustard!75!black}
\colorlet{fcebin5}{applemustard!50!black}
\colorlet{fcpbin1}{applepink!75}           %
\colorlet{fcpbin2}{applepink}
\colorlet{fcpbin3}{applepink!80!black}
\colorlet{fcpbin4}{applepink!62!black}
\colorlet{fcpbin5}{applepink!42!black}
\colorlet{fcpphoto}{black!58}              %
\colorlet{addcol}{appleorange!85!black}    %
\colorlet{redcol}{applepurple!85!black}
\colorlet{tracol}{appleblue!85!black}
\pgfplotsset{
  dsaxis/.style={
    scale only axis, axis lines*=left, axis line style={black!55, line width=0.4pt},
    tick style={black!55, line width=0.4pt}, major tick length=2pt, tick align=outside,
    tick label style={font=\scriptsize, text=black!80}, label style={font=\scriptsize},
    every axis label/.append style={inner sep=1pt},
    title style={font=\footnotesize, anchor=south west, at={(0,1)}, inner sep=0pt, yshift=4pt, xshift=-2pt},
    ymajorgrids, grid style={black!8, line width=0.3pt},
    legend style={font=\scriptsize, draw=none, fill=none, inner sep=1pt, row sep=-2pt},
    legend cell align=left, legend image code/.code={\fill[##1, rounded corners=0.6pt] (0pt,-2pt) rectangle (5pt,2pt);},
    every axis plot post/.append style={rounded corners=0.6pt},   %
    ybar/.append style={y filter/.expression={y==0 ? nan : y}},   %
    ybar interval/.append style={y filter/.expression={y==0 ? nan : y}},
    xbar/.append style={x filter/.expression={x==0 ? nan : x}},
  },
  dsbar/.style={ybar, bar shift=0pt, draw=none},
  dsdot/.style={only marks, mark=*, mark size=1.15pt, mark options={draw=white, line width=0.25pt}},
  dsloc/.style={only marks, mark=*, mark size=1.05pt, mark options={draw=black!75, line width=0.2pt}},   %
  dsloc0/.style={only marks, mark=o, mark size=0.8pt, white, mark options={line width=0.25pt, opacity=0.8}},   %
}
\tikzset{
  fcptile1/.style={fill=fcpbin1, fill opacity=0.14}, fcptile2/.style={fill=fcpbin2, fill opacity=0.25},
  fcptile3/.style={fill=fcpbin3, fill opacity=0.36}, fcptile4/.style={fill=fcpbin4, fill opacity=0.47},
  fcptile5/.style={fill=fcpbin5, fill opacity=0.6},
  fcpnone/.style={draw=white, line width=0.3pt, draw opacity=0.85},   %
  fcppending/.style={fill=white, fill opacity=0.5},   %
  dsmark/.style={fill=black, draw=white, line width=0.3pt},   %
  dsswatch/.style={rounded corners=0.6pt},   %
  dslabel/.style={font=\fontsize{5.5}{6}\selectfont, text=white, fill=black!60, fill opacity=0.85, text opacity=1,
    rounded corners=1pt, inner sep=1pt},
}
\def\fcpbinlista{35/27,10/23,16/24,26/33,12/26,24/21,13/23,24/35,28/32,15/31,20/27,4/26,0/22,35/22,30/20,15/17,13/13,36/11,14/10,10/6,31/13,25/29,26/35,23/34,14/33,25/32,10/31,8/23,17/23,11/22,14/12,33/11,8/7,13/7,27/4,10/24,17/37,23/37,18/33,9/31,20/30,6/29,12/29,26/29,12/27,19/27,19/26,14/23,15/23,36/22,14/19,15/19,12/18,21/18,30/16,23/13,5/11,15/10,27/5}
\def\fcpbinlistb{19/19,31/4,11/30,22/24,5/20,24/17,37/24,11/34,16/12,6/31,19/25,2/21,29/12,34/12,18/9,11/15,20/0,9/32,29/23,18/36,27/36,21/35,20/31,8/30,34/29,6/15,10/25,19/17,9/34,11/28,37/22,26/21,0/20,28/19,35/9,13/34,15/34,21/32,29/31,14/30,31/29,10/27,34/24,6/21,6/19,23/18,25/18,11/17,30/14,24/13,17/11,10/10,11/9,4/8,32/5,24/4,25/13,18/37,19/37,12/35,8/34,16/34,24/34,15/33,27/33,28/33,8/32,14/32,16/32,20/32,22/32,26/32,30/32,17/31,32/31,27/30,34/30,3/29,35/29,7/28,14/28,6/27,13/26,21/26,12/25,15/25,18/25,15/24,24/23,34/23,8/22,14/22,21/22,27/22,28/22,36/21,16/20,31/20,5/19,20/19,37/19,12/17,13/17,17/17,16/16,4/15,5/15,8/15,9/15,12/15,26/15,4/14,22/14,27/14,12/13,28/13,29/13,35/13,6/12,10/12,12/12,18/11,3/10,15/9,24/9,34/9,23/8,26/8,15/7,11/6,18/6,27/6,9/4,27/3,15/1}
\def\fcpbinlistc{3/30,0/18,15/8,28/21,2/12,17/1,7/34,9/8,26/5,30/25,33/31,12/11,23/28,4/16,26/25,33/23,17/5,28/2,20/3,30/30,25/14,3/9,9/11,32/28,22/19,6/8,18/32,3/23,15/22,9/21,12/21,17/21,21/21,34/18,37/18,2/17,26/16,23/15,10/13,19/11,20/8,31/7,7/6,29/5,15/4,10/3,24/33,27/23,5/22,24/19,16/10,19/6,1/26,17/38,20/37,25/34,8/33,21/29,27/27,9/26,17/25,11/24,23/23,22/22,27/20,29/16,0/14,32/12,34/10,13/9,32/8,5/7,20/5,26/3,9/2,26/1,22/25,9/27,20/38,14/37,15/37,24/37,11/36,13/36,24/36,25/36,9/35,19/35,20/35,23/35,28/35,10/34,20/34,22/34,17/33,19/33,29/32,7/31,14/31,25/31,27/31,4/30,5/30,7/30,12/30,29/30,4/29,9/29,20/29,28/29,29/29,2/28,17/28,24/28,33/28,35/28,18/27,23/27,28/27,34/27,2/26,8/26,10/26,14/26,25/26,30/26,9/25,20/25,25/25,33/25,13/24,25/24,12/23,35/23,6/22,20/22,29/22,32/22,7/21,14/21,16/21,18/21,27/21,29/21,6/20,11/20,15/20,21/20,37/20,13/19,18/19,23/19,6/18,18/18,24/18,26/18,28/18,29/18,18/17,30/17,11/16,14/16,22/16,23/16,0/15,6/14,18/14,24/14,29/14,34/14,8/13,11/13,32/13,34/13,9/12,13/12,22/12,28/12,33/12,35/12,10/11,13/11,35/11,4/10,17/10,7/9,10/9,16/9,17/9,22/9,16/8,31/8,6/7,9/7,18/7,24/7,25/7,8/6,9/6,10/5,31/5,14/4,16/4,26/4,8/3,9/3,24/3,24/2,26/2,14/0,17/0}
\def\fcpbinlistd{25/37,37/13,13/37,26/11,11/1,27/29,19/38,14/15,16/33,22/33,7/27,15/28,32/19,28/17,35/16,6/11,19/34,2/27,17/16,21/16,1/15,16/37,22/37,12/8,23/3,13/32,24/31,26/19,33/6,10/36,14/35,22/30,5/29,13/29,28/26,8/25,19/15,33/14,5/13,23/7,14/6,25/2,15/0,16/35,11/32,26/31,22/26,24/25,5/18,30/18,16/14,35/14,18/13,4/11,24/10,23/5,6/4,12/3,17/3,20/23,21/25,15/36,23/36,29/35,17/34,6/33,10/33,5/32,4/31,28/30,32/30,10/29,18/28,5/27,13/27,30/27,15/26,31/26,28/24,6/23,4/21,7/20,10/20,23/20,34/20,1/19,35/19,36/17,36/15,21/14,26/13,8/12,21/12,15/11,2/10,7/10,20/10,30/10,26/9,22/8,34/8,24/6,28/6,30/6,5/5,11/4,13/4,18/4,29/3,13/1,19/1,18/0,18/34,14/36,29/11,33/30,30/13,21/37,16/36,19/36,10/35,11/35,13/35,18/35,25/35,12/34,14/34,27/34,29/34,7/33,9/33,13/33,21/33,23/33,6/32,12/32,15/32,27/32,32/32,5/31,13/31,21/31,22/31,28/31,6/30,10/30,13/30,15/30,16/30,19/30,21/30,23/30,25/30,11/29,22/29,23/29,30/29,32/29,13/28,16/28,20/28,30/28,34/28,3/27,4/27,16/27,22/27,24/27,26/27,29/27,31/27,32/27,36/27,5/26,7/26,16/26,27/26,3/25,6/25,7/25,11/25,27/25,28/25,34/25,8/24,21/24,23/24,26/24,30/24,32/24,33/24,36/24,1/23,4/23,7/23,9/23,18/23,19/23,21/23,22/23,26/23,31/23,32/23,1/22,2/22,3/22,10/22,16/22,17/22,23/22,25/22,26/22,3/21,8/21,11/21,13/21,19/21,22/21,23/21,31/21,32/21,4/20,8/20,9/20,13/20,17/20,19/20,22/20,28/20,29/20,32/20,35/20,2/19,4/19,9/19,10/19,25/19,33/19,36/19,1/18,2/18,9/18,14/18,22/18,36/18,1/17,10/17,16/17,20/17,23/17,26/17,27/17,31/17,34/17,35/17,37/17,1/16,2/16,5/16,7/16,8/16,13/16,15/16,18/16,19/16,25/16,31/16,2/15,7/15,10/15,13/15,17/15,21/15,22/15,30/15,35/15,7/14,9/14,10/14,11/14,17/14,19/14,23/14,36/14,3/13,6/13,9/13,27/13,33/13,36/13,3/12,5/12,7/12,18/12,31/12,36/12,7/11,11/11,14/11,16/11,20/11,22/11,23/11,27/11,28/11,34/11,11/10,19/10,21/10,33/10,4/9,6/9,12/9,20/9,25/9,27/9,3/8,7/8,8/8,17/8,33/8,14/7,20/7,33/7,5/6,13/6,23/6,29/6,6/5,7/5,8/5,14/5,19/5,30/5,12/4,17/4,25/4,29/4,30/4,14/3,15/3,16/3,18/3,22/3,28/3,13/2,17/2,19/2,20/2,22/2,27/2,14/1,16/1,18/1,19/0,21/0}
\def\fcpbinliste{4/6,23/0,19/29,31/15,21/6,1/24,20/13,33/9,29/8,8/4,5/24,22/10,7/17,25/8,14/2,19/22,17/30,25/27,33/26,14/25,3/19,8/19,3/14,23/12,31/11,28/10,35/25,33/21,32/17,37/16,21/9,12/36,12/33,20/33,7/32,23/32,16/29,26/28,6/26,36/26,2/25,32/25,7/24,9/24,31/24,36/23,25/20,0/16,33/16,27/15,1/13,22/13,25/12,27/12,1/11,5/10,32/10,8/9,21/4,16/2,18/2,21/2,22/1,24/1,1/25,11/31,28/23,25/5,22/36,26/36,17/35,22/35,18/31,23/31,18/30,24/30,31/30,15/29,17/29,18/29,24/29,33/29,10/28,19/28,21/28,22/28,25/28,27/28,28/28,31/28,8/27,14/27,21/27,23/26,24/26,26/26,29/26,32/26,34/26,35/26,4/25,5/25,13/25,23/25,29/25,31/25,36/25,2/24,3/24,4/24,6/24,14/24,17/24,20/24,24/24,27/24,29/24,0/23,2/23,5/23,4/22,9/22,18/22,33/22,34/22,1/21,5/21,10/21,15/21,20/21,1/20,2/20,24/20,26/20,0/19,7/19,30/19,31/19,34/19,3/18,4/18,7/18,8/18,31/18,32/18,33/18,0/17,3/17,4/17,5/17,6/17,8/17,9/17,33/17,3/16,6/16,20/16,24/16,27/16,28/16,32/16,34/16,36/16,3/15,16/15,20/15,24/15,25/15,28/15,29/15,32/15,33/15,37/15,1/14,2/14,20/14,26/14,31/14,32/14,37/14,2/13,4/13,19/13,21/13,4/12,17/12,19/12,20/12,24/12,26/12,30/12,2/11,3/11,21/11,24/11,25/11,30/11,32/11,6/10,8/10,9/10,12/10,13/10,23/10,25/10,26/10,27/10,29/10,31/10,35/10,2/9,5/9,9/9,28/9,29/9,30/9,32/9,5/8,10/8,11/8,13/8,14/8,21/8,24/8,27/8,28/8,30/8,4/7,7/7,12/7,21/7,22/7,26/7,28/7,29/7,30/7,32/7,6/6,12/6,20/6,22/6,25/6,26/6,31/6,32/6,11/5,13/5,15/5,16/5,18/5,21/5,22/5,24/5,28/5,7/4,10/4,19/4,20/4,22/4,23/4,28/4,11/3,13/3,21/3,10/2,11/2,12/2,15/2,12/1,20/1,21/1,23/1,25/1,16/0,22/0}
\def\fcpnochangelist{8/14,36/20,30/34,14/20,10/18,12/5,7/22,31/32,9/28,29/28,17/27,25/23,31/22,16/19,13/18,9/16,28/14,27/7,28/34,31/9,17/7,29/33,12/31,7/29,3/28,6/28,18/26,18/24,18/20,20/20,11/19,17/18,20/18,27/18,22/17,12/16,34/15,12/14,7/13,15/13,11/12,23/9,11/7,16/6,9/5,30/23,37/21,23/2,18/38,17/36,20/36,21/36,15/35,27/35,21/34,26/34,11/33,25/33,30/33,31/33,10/32,17/32,19/32,24/32,8/31,16/31,19/31,30/31,31/31,9/30,26/30,8/29,14/29,4/28,5/28,8/28,12/28,11/27,15/27,33/27,3/26,11/26,17/26,20/26,16/25,12/24,19/24,35/24,11/23,16/23,37/23,12/22,13/22,24/22,30/22,0/21,25/21,30/21,34/21,35/21,3/20,12/20,33/20,12/19,17/19,21/19,27/19,29/19,11/18,15/18,16/18,19/18,35/18,14/17,21/17,25/17,29/17,10/16,15/15,18/15,5/14,13/14,14/14,15/14,14/13,16/13,17/13,1/12,15/12,8/11,18/10,14/9,19/9,18/8,19/8,10/7,16/7,19/7,15/6,17/6,19/3,25/3}
\def\fcppendinglist{}
\edef\fcpalllist{\fcpbinlista,\fcpbinlistb,\fcpbinlistc,\fcpbinlistd,\fcpbinliste,\fcpnochangelist}
\newcommand{\fcptiles}{%
  \foreach \x/\y in \fcpbinlista {\fill[fcptile1] (\x,\y) rectangle +(1,1);}
  \foreach \x/\y in \fcpbinlistb {\fill[fcptile2] (\x,\y) rectangle +(1,1);}
  \foreach \x/\y in \fcpbinlistc {\fill[fcptile3] (\x,\y) rectangle +(1,1);}
  \foreach \x/\y in \fcpbinlistd {\fill[fcptile4] (\x,\y) rectangle +(1,1);}
  \foreach \x/\y in \fcpbinliste {\fill[fcptile5] (\x,\y) rectangle +(1,1);}}
\newcommand{\fcppending}{}%
\newcommand{\fcpnochange}{\foreach \x/\y in \fcpnochangelist {\draw (\x,\y) rectangle +(1,1);}}
\def\fcpW{38}\def\fcpH{39}\def\fcpcx{18.925}\def\fcpcy{19.343}\def\fcpr{19.531}\def\fcpri{18.52}
\def\fcpcastle{9.825,11.251}
\def\fcpoldtown{15.093,13.555}
\def\fcpholesovice{21.931,8.136}
\def\fcpsmichov{9.238,20.422}
\def\fcppankrac{17.809,29.933}
\def\fcpstrasnice{34.126,22.083}
\def\fcpkarlin{23.308,12.491}
\def\fcpdejvice{8.002,6.877}

\begin{figure*}[t]
\centering
\input{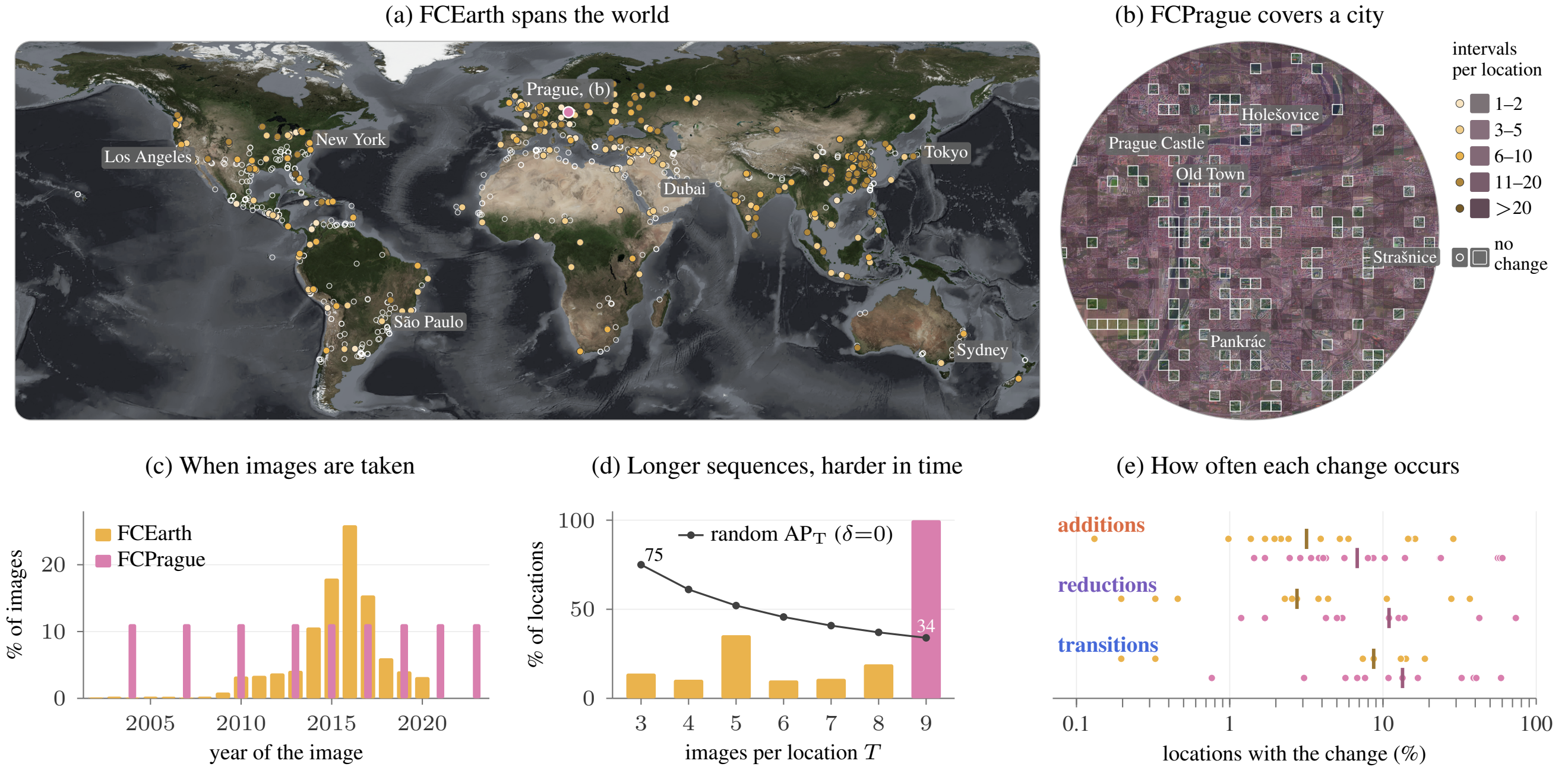}
\vspace{-18pt}
\caption{\textbf{\dataset and \ourdataset at a glance.} (a) The locations of \dataset{}, colored by their number of intervals; white rings mark locations without change, and the pink dot marks Prague. (b) The tiles of \ourdataset, colored the same way; white outlines mark annotated tiles without change, and the disc crops the outermost tiles. (c) Year of the images: spread over two decades in \dataset, nine flights in \ourdataset. (d) Images per location (bars) and the temporal AP of a random ranking of the steps at $\delta=0$ (line), which falls as sequences grow. (e) How often each change query occurs (32 in \dataset, 42 in \ourdataset): the share of locations with at least one interval of the query (dots) and its median per change type (bars). A random ranking of locations has about this share as AP, so rare changes are hard to find.}
\label{fig:datasets}
\vspace{-8pt}
\end{figure*}

\section{Datasets}
\label{sec:dataset}

\begin{figure}[t]
\centering
\input{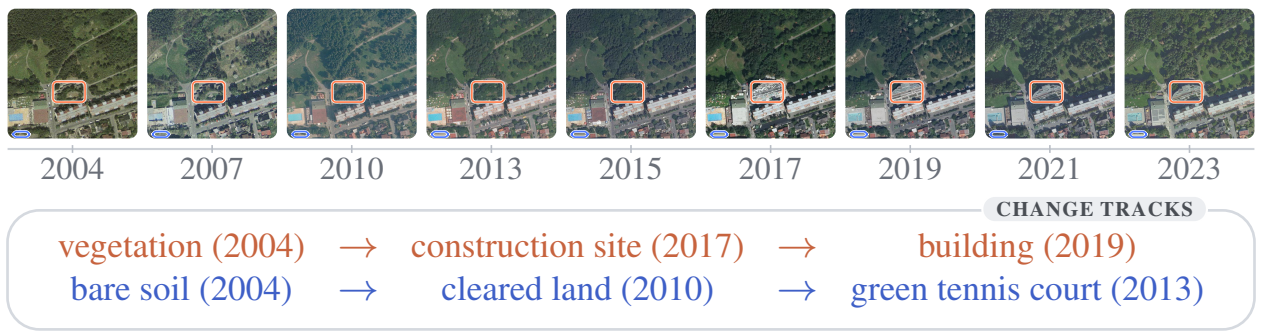}
\vspace{-18pt} 
\caption{\textbf{Annotation of a sequence of \ourdataset.} Every region that changes is a track (colored box), with a state in each image; below, each state is listed with the year of the first image that shows it. The intervals of every query follow from these labels, \eg the orange track gives the intervals (2015, 2019) of ``vegetation to building'' and (2017, 2019) of ``construction site to building''. Two of its five tracks are shown.}
\label{fig:states}
\vspace{-12pt}
\end{figure}

\begin{table}[t]
\centering
\caption{\textbf{\dataset and \ourdataset statistics.} Random mAP$_\text{S}$ and mAP$_\text{T}$ are means of 20 random rankings, mAP$_\text{T}$ at $\delta=0$\,/\,$\delta=1$.}
\label{tab:datasets}
\vspace{-8pt}
\providecommand{\fcpnew}[1]{\textcolor{red}{#1}}   %
\resizebox{\columnwidth}{!}{%
\begin{tabular}{l cc}
\toprule
& \dataset & \ourdataset \\
\midrule
Imagery & fMoW, QFabric, DEN & \v{C}\'{U}ZK archive (new) \\
Platform, resolution & satellite, 0.3--3\,m & aircraft, 0.5\,m \\
Locations & 1,529, worldwide & 1,178, one city (77\,km$^2$) \\
Images per location & 3--8 (5.5) & 9 \\
Years & 2002--2020 & 2004--2023 \\
\midrule
Locations with a change & 766 (50\%) & 1,036 (88\%) \\
Tracks per changed location & 2.3 & 5.1 \\
Queries with a positive location & 32 & 42 \\
Positive (query, location) pairs & 3,899 & 9,558 \\
Intervals & 4,768 & 16,142 \\
\midrule
Random mAP$_\text{S}$ & 8.3 & 19.8 \\
Random mAP$_\text{T}$ & 46.9\,/\,75.3 & 29.8\,/\,54.0 \\
\bottomrule
\end{tabular}%
}

\vspace{-12pt}
\end{table}

Searching archives for changes requires sequences in which every change is labeled with what changed and when. We build two such datasets (\Cref{tab:datasets,fig:datasets}): \dataset spans the world, and \ourdataset covers a whole city.

\paragraph{Annotation.}
\label{sec:gt_generation}
Annotators do not look for changes in a fixed list of queries. They go through every sequence and mark each region that changes as a track: a box shared by all images of the sequence, with a state annotated in every image, \eg, \emph{vegetation}, \emph{construction site}, \emph{building} (\Cref{fig:states}). Locations without change do not get track.
The intervals of a query are then computed from the tracks, \eg, ``vegetation to building’’ has an interval wherever a track goes from a vegetation state to a building state. The same states thus serve every query, including changes that no one was looking for, and a new query does not need a new annotation. 

\paragraph{\dataset.}
\label{sec:sub_datasets}
We annotate 1,529 image sequences from fMoW~\cite{christie2018functional} and QFabric~\cite{verma2021qfabric}, through TEOChatlas~\cite{irvin2024teochat},  and DynamicEarthNet~\cite{toker2022dynamicearthnet}: satellite images from six continents at 0.3 to 3\,m per pixel, 3 to 8 per location, taken between 2002 and 2020 at intervals of days to years (\Cref{fig:datasets}a,c,d). Half of the sequences contain at least one change of the queries (\Cref{tab:datasets}); the others contain none, so they are negatives for every query and act as distractors.

\paragraph{\ourdataset.}
We collect new imagery from the archive of the Czech Office for Surveying, Mapping and Cadastre (\v{C}\'{U}ZK)\footnote{Images of Prague in this paper: Archival Orthophoto of the Czech Republic, 2004--2023 (\Cref{fig:datasets}b: 2023) \copyright{} \v{C}\'{U}ZK.}: 1,178 tiles of 256\,m that cover 77\,km$^2$ of Prague without gaps (\Cref{fig:datasets}b), each imaged by nine flights between 2004 and 2023 at 0.5\,m per pixel and aligned to the pixel across years. The tiles are not chosen for their changes, yet changes are dense and recurrent: 88\% of the tiles change, a changed tile has 5.1 tracks, and 32\% of the changing tracks return to an earlier state.

\paragraph{Complementary benchmarks.}
\dataset challenges spatial localization through diverse imagery and rare changes: it spans six continents, several satellites, and a tenfold range of resolutions, while a query occurs in a median of only 4\% of locations (\Cref{fig:datasets}e). \ourdataset instead covers one city at a fixed resolution, with nine images per location over twenty years; its longer sequences and recurrent changes challenge temporal localization. Random rankings reflect this contrast: spatial AP is lower on \dataset (8.3 vs.\ 19.8 mAP$_\text{S}$), while temporal AP is lower on \ourdataset (29.8 vs.\ 46.9 mAP$_\text{T}$ at $\delta=0$; \Cref{tab:datasets}). We will release both datasets with their tracks.

\providecommand{\tealnew}[1]{\textcolor{appleteal}{#1}}
\providecommand{\fcpnew}[1]{\textcolor{red}{#1}}

\section{Method}
\label{sec:method}
\label{sec:mtcs}

\begin{figure}[t]
\centering
\input{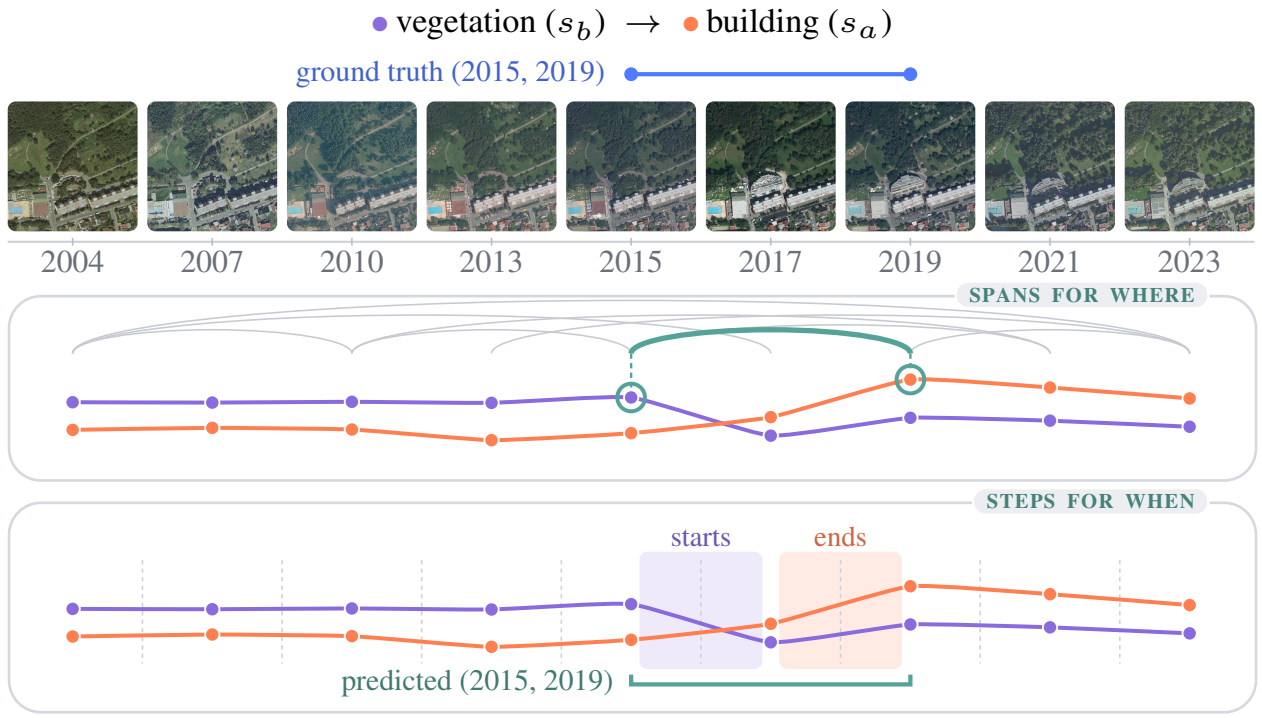}
\vspace{-18pt}
\caption{\textbf{Spans for where, steps for when} for \emph{vegetation $\rightarrow$ building}, whose ground-truth interval is (2015, 2019), with a construction site in 2017. The curves give the similarity of each image to each state, with WeMM-Emb.\ 9B on the cell of the spatial grid that \mtcs selects. \textbf{Top:} \mtcs scores every span (gray, a few of the 36) and keeps the top-scored one (teal), which spans the change. \textbf{Bottom:} it scores every step; an addition or a reduction is one step, this transition two: the step where vegetation falls and the step where building rises give the predicted interval.}
\label{fig:scans}
\vspace{-12pt}
\end{figure}

A VLM can predict how much an image looks like \emph{vegetation} or like a \emph{construction site}. Over the images of a location, this gives each state a similarity curve over time, and a change of a query $q=(s_b,s_a)$ shows up where the curve of $s_b$ falls and the curve of $s_a$ rises. \mtcs scans these curves for changes. It needs no training and works with any VLM, and it scans the candidate intervals of \Cref{sec:task_description}: spans for \emph{where} and steps for \emph{when} (\Cref{fig:scans}). Both scans also look at each cell of a spatial grid over the image since a change may fill only part of it.

\paragraph{Similarity curves.}
We embed each image $x_l^t$ with the VLM image encoder into $\mathbf{f}^t$, omitting $l$ when it is fixed, and each state $s$, a short noun phrase such as \emph{construction site}, with the text encoder into $\mathbf{g}_s$, averaged over prompt templates such as ``an aerial photo of a $\{\cdot\}$''~\cite{radford2021learningtransferablevisualmodels}. The curve of state $s$ is
\begin{equation}
\label{eq:curve}
\rho_s(t)=\cos\big(\mathbf{f}^{t},\,\mathbf{g}_s-\bar{\mathbf{g}}\big),\quad t=1,\ldots,T_l,
\end{equation}
where $\bar{\mathbf{g}}$ is the mean embedding of a corpus of 1,000 remote-sensing terms. Text embeddings of CLIP-like models share a large offset and are not centered at the origin~\cite{levi2025the}. In the dot product with image $t$, $\mathbf{f}^t\!\cdot(\mathbf{g}_s-\bar{\mathbf{g}})=\mathbf{f}^t\!\cdot\mathbf{g}_s-\mathbf{f}^t\!\cdot\bar{\mathbf{g}}$, so centering subtracts the same term $\mathbf{f}^t\!\cdot\bar{\mathbf{g}}$ from every state. This term depends on the image but not on the state; without centering, its variation over time would move all curves together. The image features are not changed. The empty state $\varnothing$ has no curve, so an addition uses only $\rho_{s_a}$ and a reduction only $\rho_{s_b}$.

\paragraph{Change and presence.}
A rise of a curve can be noise, \eg, a different sensor, and a high similarity without a rise is not a change. We therefore score a pair of images $(t_b,t_a)$, a \emph{candidate interval}, by two terms. The \emph{change} measures how much $\rho_{s_b}$ falls and $\rho_{s_a}$ rises from $t_b$ to $t_a$,
\begin{equation}
\label{eq:change}
\begin{split}
c(t_b,t_a)&=\tfrac{1}{2}\big[\rho_{s_b}(t_b)-\rho_{s_b}(t_a)\big]_+\\
&\quad+\tfrac{1}{2}\big[\rho_{s_a}(t_a)-\rho_{s_a}(t_b)\big]_+,
\end{split}
\end{equation}
where $[x]_+=\max(x,0)$ is the positive part. The \emph{presence} measures how clearly $x^{t_b}$ shows $s_b$ and $x^{t_a}$ shows $s_a$,
\begin{equation}
\label{eq:presence}
p(t_b,t_a)=\big[\rho_{s_b}(t_b)\big]_+\,\big[\rho_{s_a}(t_a)\big]_+.
\end{equation}
A centered similarity is negative when an image is less similar to $s$ than to the corpus mean $\bar{\mathbf{g}}$; the positive parts then set the presence to zero, so two negative similarities cannot multiply into a positive presence. The terms of an empty state are dropped, \eg, an addition keeps only the rise of $\rho_{s_a}$ and the presence of $s_a$ at $t_a$. The score is their weighted geometric mean,
\begin{equation}
\label{eq:score}
S(t_b,t_a)=c(t_b,t_a)^{1-\lambda}\,p(t_b,t_a)^{\lambda},
\end{equation}
with $\lambda=0.5$. It acts as a logical AND: a candidate scores high only if the scene changes \emph{and} ends in the queried state.

\paragraph{Spans for where.} \mtcs scores every span of a location with \Cref{eq:score}, and the location by their maximum. A change is spanned by many pairs, \eg, 20 of the 36 when it falls in the middle of nine images, so a single noisy image rarely hides it. This makes spans robust for finding \emph{where}, but the highest-scoring span is often wider than the interval.

\paragraph{Steps for when.} \mtcs scores the steps between consecutive images: one step for an addition or a reduction, and two, a fall and a rise, for a transition. A step depends on two images only, so one noisy image could fake or hide a change. At the step $t$, from $x^{t-1}$ to $x^{t}$, \mtcs therefore evaluates \Cref{eq:score} on weighted means of the curves over a few images before the step and from the step on. The mean over a window $J$ of images is
\begin{equation}
\label{eq:means}
\langle\rho_s\rangle_{J}=\frac{\sum_{j\in J}w(|j-t|)\,\rho_s(j)}{\sum_{j\in J}w(|j-t|)},\qquad w(d)=e^{-\gamma d},
\end{equation}
so images closer to the step weigh more. A transition may pass through an intermediate state (\Cref{sec:task_description}), so its fall and rise can be at different steps: the fall of $s_b$ at a step $t$ is scored as a reduction, the rise of $s_a$ at the same or a later step $t'$ as an addition, and the interval $(t-1,t')$ by the mean of the two scores (\Cref{fig:scans}, bottom).

\paragraph{Spatial grid.}
A change may fill a small part of an image, and the full image dilutes it, so both scans also look \emph{within} the image. We cut every image of a location into the same $3\times3$ grid, so a cell shows the same ground at every time, and score every candidate on each cell, embedded as an image, as on the full image. One cell suffices to show a change and the full image keeps the context, so the top-scored cell votes with the full image,
\begin{equation}
\label{eq:space}
\hat{S}(t_b,t_a)=\tfrac{1}{2}\,z\big(S_0(t_b,t_a)\big)+\tfrac{1}{2}\,z\big(\max_{r}\,S_r(t_b,t_a)\big),
\end{equation}
where $S_0$ is the score of \Cref{eq:score} on the full images and $S_r$ on cell $r=1,\ldots,9$, and $z$ standardizes over all candidates of the query, so the votes share a scale.

\providecommand{\tealnew}[1]{\textcolor{appleteal}{#1}}
\providecommand{\fcpnew}[1]{\textcolor{red}{#1}}
\providecommand{\prov}[1]{\textcolor{orange}{#1}}
\providecommand{\ph}{\prov{xx.x}}

\section{Experiments}
\label{sec:exp}

We evaluate \mtcs on \dataset and \ourdataset and ask three questions. Does it localize changes better than existing approaches (\Cref{sec:exp_main})? Does it work with any VLM (\Cref{sec:exp_plug})? And what makes it work (\Cref{sec:exp_ablation})?

\begin{table*}[t]
\centering
\caption{\textbf{Change localization on \dataset and \ourdataset:} mAP (\%) of where (S), when (T), and both (ST). Cost on one GPU, on \ourdataset: one-time processing of the archive without model loading (Index) and median time per query (Query); --: none. Segmenters and change detectors fix their vocabulary at Index time, so a new state re-runs part or all of the Index; \mtcs only embeds the new text, and its cost includes the nine cells of its grid. Methods are grouped by model, with \mtcs last, and baseline families are in italics. Change points are detected on the full-image curves of \mtcs; pair embedding and captions use the mean of five query paraphrases.}
\label{tab:exp_main}
\vspace{-8pt}
{\small\providecommand{\tealnew}[1]{\textcolor{appleteal}{#1}} %
\providecommand{\fcpnew}[1]{\textcolor{red}{#1}}   %
\setlength{\tabcolsep}{3.9pt}
\resizebox{\textwidth}{!}{%
\begin{tabular}{l l cc ccc ccc}
\toprule
& & \multicolumn{2}{c}{Cost on one GPU} & \multicolumn{3}{c}{\dataset} & \multicolumn{3}{c}{\ourdataset} \\
\cmidrule(lr){3-4}\cmidrule(lr){5-7}\cmidrule(l){8-10}
Method & Model & Index & Query & mAP$_\text{S}$ & mAP$_\text{T}$ & mAP$_\text{ST}$ & mAP$_\text{S}$ & mAP$_\text{T}$ & mAP$_\text{ST}$ \\
\midrule
Random & -- & -- & -- & 8.3 & 61.1 & 2.8 & 19.8 & 41.9 & 4.7 \\
\midrule
\emph{Change points:} CUSUM~\cite{page1954continuous} & GeoRSCLIP L/14~\cite{zhang2024rs5m} & 0.03\,h & 0.8\,s & 35.0 & 58.7 & 8.9 & 28.7 & 41.4 & 5.3 \\
\emph{Change points:} BOCPD~\cite{adams2007bayesian} & GeoRSCLIP L/14 & 0.03\,h & 34\,s & 5.0 & 64.1 & 1.3 & 16.4 & 40.5 & 3.3 \\
\emph{Change points:} linear segmentation~\cite{truong2020selective} & GeoRSCLIP L/14 & 0.03\,h & 1.1\,s & 11.4 & 77.9 & 6.7 & 21.9 & 48.9 & 6.1 \\
\emph{Classify, compare:} top-1 label, query states~\cite{singh1989digital} & GeoRSCLIP L/14 & 0.03\,h & 0.7\,s & 38.2 & 71.6 & 23.3 & 25.3 & 43.6 & 7.0 \\
\emph{Classify, compare:} probabilities, query states & GeoRSCLIP L/14 & 0.03\,h & 0.6\,s & 46.7 & 79.4 & 27.9 & 32.2 & 48.6 & 7.9 \\
\emph{Classify, compare:} probabilities, 1,000 corpus terms & GeoRSCLIP L/14 & 0.03\,h & 0.9\,s & 38.6 & 75.6 & 18.3 & 32.6 & 48.4 & 6.9 \\
\emph{Trained:} Text-ITSR TFF~\cite{hoxha2025self} & GeoRSCLIP L/14 & 0.20\,h & 0.01\,s & \textbf{52.0} & 79.3 & 31.8 & 34.3 & 52.2 & 11.7 \\
\rowcolor{oursblue}
\mtcs (ours) & GeoRSCLIP L/14 & 0.26\,h & 0.01\,s & 51.3 & \textbf{82.2} & \textbf{32.0} & \textbf{40.6} & \textbf{60.3} & \textbf{15.8} \\
\midrule
\emph{Segment, compare:} SegEarth-OV~\cite{li2025segearth} & CLIP B/16~\cite{radford2021learningtransferablevisualmodels} & 3.0\,h & 0.04\,s & 30.7 & 74.0 & 15.5 & 29.7 & 52.5 & 8.5 \\
\emph{Segment, compare:} ClearCLIP~\cite{lan2024clearclip} & CLIP B/16 & 0.28\,h & 0.04\,s & 17.4 & 73.5 & 8.2 & 26.3 & 49.1 & 6.8 \\
\emph{Segment, compare:} SCLIP~\cite{wang2024sclip} & CLIP B/16 & 0.38\,h & 0.04\,s & 22.6 & 72.8 & 12.4 & 23.3 & 47.1 & 5.7 \\
\emph{Segment, compare:} SAM 3~\cite{carion2026sam3} & SAM 3 & 4.8\,h & 0.04\,s & 25.1 & 69.5 & 10.9 & 31.7 & 49.0 & 8.6 \\
\emph{Detect changes:} AnyChange~\cite{zheng2024segment} & SAM-H~\cite{kirillov2023segment}, CLIP B/16 & 8.1\,h & 0.01\,s & 32.5 & \textbf{77.8} & 16.6 & 32.6 & 55.2 & 10.4 \\
\emph{Detect changes:} DynamicEarth M-C-I~\cite{dynamicearth2025} & SAM-H, DINOv2-B~\cite{oquab2024dinov2}, CLIP B/16 & 8.5\,h & 0.01\,s & 31.6 & 77.2 & 16.2 & 35.0 & \textbf{56.5} & \textbf{12.0} \\
\emph{Detect changes:} DynamicEarth I-M-C~\cite{dynamicearth2025} & GDINO-L~\cite{liu2024grounding}, SAM 2.1-L~\cite{ravi2025sam2}, DINO-B~\cite{caron2021emerging} & 27\,h & 0.01\,s & 12.3 & 65.8 & 4.6 & 25.4 & 47.4 & 7.1 \\
\rowcolor{oursblue}
\mtcs (ours) & CLIP B/16 & 0.10\,h & 0.01\,s & \textbf{35.9} & 77.2 & \textbf{17.9} & \textbf{35.3} & 54.4 & 11.4 \\
\midrule
\emph{MLLM:} pair embedding & WeMM-Emb.\ 9B~\cite{zhou2026wemm} & 4.2\,h & 0.3\,s & 47.5 & 76.9 & 25.5 & 39.7 & 53.7 & 11.6 \\
\rowcolor{oursblue}
\mtcs (ours) & WeMM-Emb.\ 9B & 5.9\,h & 0.2\,s & \textbf{56.3} & \textbf{83.3} & \textbf{36.3} & \textbf{40.4} & \textbf{60.3} & \textbf{15.9} \\
\midrule
\emph{MLLM:} pair reranker & Qwen3-VL-Reranker 8B~\cite{li2026qwen3vlembedding} & -- & 2.3\,h & 36.1 & 73.1 & 18.0 & 37.1 & 55.5 & 12.6 \\
\emph{MLLM:} captions, text retrieval & Qwen3-VL 8B~\cite{bai2025qwen3vl} & 31\,h & 0.4\,s & 29.8 & 66.9 & 10.7 & 31.1 & 47.8 & 8.4 \\
\emph{MLLM:} temporal choice, pair reranker & Qwen3-VL 8B & -- & 2.9\,h & 31.5 & 78.0 & 10.0 & 33.4 & 54.3 & 8.2 \\
\rowcolor{oursblue}
\mtcs (ours) & Qwen3-VL-Emb.\ 8B~\cite{li2026qwen3vlembedding} & 2.0\,h & 0.09\,s & \textbf{49.0} & \textbf{79.7} & \textbf{29.3} & \textbf{39.5} & \textbf{57.6} & \textbf{13.8} \\
\bottomrule
\end{tabular}%
}
}
\vspace{-12pt}
\end{table*}

\subsection{Setup}
\label{sec:exp_setup}

\paragraph{Protocol.}
We report mAP$_\text{S}$, mAP$_\text{T}$, and mAP$_\text{ST}$, averaged over $\delta\in\{0,1\}$, on the 1,529 locations of \dataset with its 32 queries and on the 1,178 tiles of \ourdataset with its 42 queries. Every method uses one setting for both datasets. Nothing is tuned on \ourdataset or on \dataset.

\paragraph{Compared methods.}
We repurpose six families of baselines for the task (\Cref{tab:exp_main}): change-point detection on the curves of \mtcs (CUSUM~\cite{page1954continuous}, BOCPD~\cite{adams2007bayesian}, and linear segmentation); post-classification comparison~\cite{singh1989digital}, which classifies each image zero-shot and compares the labels; open-vocabulary segmentation (SegEarth-OV~\cite{li2025segearth}, ClearCLIP~\cite{lan2024clearclip}, SCLIP~\cite{wang2024sclip}, SAM~3~\cite{carion2026sam3}) and change detection (AnyChange~\cite{zheng2024segment}, DynamicEarth~\cite{dynamicearth2025}), which score two images by the area that changes as the query says; MLLMs used directly, to embed, rerank, or caption image pairs, or to choose the interval; and Text-ITSR~\cite{hoxha2025self}, trained to match image pairs with change captions. All methods see the same images, queries, and state names and run with their authors' code and default settings; all score the candidate intervals of \Cref{sec:task_description}: spans for where, and steps, with all pairs for transitions, for when. \Cref{tab:exp_main} groups the methods by model, and \mtcs runs in every group, with GeoRSCLIP ViT-L/14~\cite{zhang2024rs5m}, CLIP ViT-B/16, WeMM-Emb.\ 9B, and Qwen3-VL-Emb.\ 8B. The supplementary material details the setup, variants, and cost of every method, so that every result can be reproduced.

\subsection{Results}
\label{sec:exp_main}

\paragraph{\mtcs is the best overall.}
Without any training, \mtcs is the best method overall on both datasets (\Cref{tab:exp_main}). With WeMM-Emb.\ 9B, it leads in where and when by 4.5 mAP$_\text{ST}$ on \dataset (36.3 against 31.8 for the trained Text-ITSR) and by 3.3 on \ourdataset (15.9 against 12.6 for the MLLM reranker).

\paragraph{Scanning an MLLM's embeddings beats asking it.}
The same WeMM-Emb.\ 9B is better inside \mtcs, which embeds one image at a time, than as a pair embedder, which embeds the two images of a pair as one input: $+10.8$ mAP$_\text{ST}$ on \dataset and $+4.3$ on \ourdataset. With Qwen3-VL, \mtcs on its embedder also beats its reranker and its temporal choice in all three tasks on both datasets, and asking is slow: the reranker takes 2.3 GPU-hours per query on \ourdataset, against 0.09\,s for \mtcs.

\paragraph{Change points are not enough.}
On the GeoRSCLIP curves of \mtcs, change-point detectors come close in \emph{when} on \dataset (77.9 mAP$_\text{T}$ for linear segmentation, against 82.2) but fail at \emph{where} (at most 35.0 mAP$_\text{S}$, against 51.3): they react to any change of a curve, while \mtcs requires the change to end in the queried state.

\paragraph{Training does not beat scanning.}
Text-ITSR trains a head on the same GeoRSCLIP for 4 GPU-hours, on change captions and on events from fMoW and QFabric, two sources of \dataset. It is the strongest baseline there, level with \mtcs (31.8 against 32.0 mAP$_\text{ST}$), but falls behind on \ourdataset (11.7 against 15.8).

\paragraph{Segmenting images is not enough.}
Segmenters and change detectors look at every pixel, yet \mtcs with only their CLIP ViT-B/16 ranks locations better than all of them (35.9 against at most 32.5 mAP$_\text{S}$ on \dataset, 35.3 against 35.0 on \ourdataset). Change detectors, which add SAM, date changes slightly better, by up to 2.1 mAP$_\text{T}$ and 0.6 mAP$_\text{ST}$, but their Index takes over 8 GPU-hours, against 0.1 for \mtcs, and a new state re-runs part of it.

\paragraph{Classifying images needs the classes in advance.}
With GeoRSCLIP and the states of the queries as classes, comparing the label probabilities of two images ranks locations below \mtcs on the same model (46.7 against 51.3 mAP$_\text{S}$ on \dataset, 32.2 against 40.6 on \ourdataset). It also needs every state in advance: with the 1,000 terms of the centering corpus as classes, it drops to 38.6 on \dataset, though not on \ourdataset.

\begin{figure}[t]
\centering
\pgfplotsset{
ptaxis/.style={dsaxis, width=1.2in, height=1.0in, ybar=0.3pt, bar width=2.3pt, ymin=0, clip=false,
  symbolic x coords={add,red,tra}, xtick=data, enlarge x limits=0.22,
  xticklabels={\textcolor{addcol}{additions},\textcolor{redcol}{reductions},\textcolor{tracol}{transitions}},
  xticklabel style={font=\fontsize{6}{6.5}\selectfont}, major x tick style={draw=none},
  title style={anchor=south, at={(0.5,1)}, xshift=0pt}},
ptpe/.style={fill=black!14, draw=none},
pttc/.style={fill=black!28, draw=none},
ptpcc/.style={fill=black!42, draw=none},
ptti/.style={fill=black!58, draw=none},
ptours/.style={fill=appleteal, draw=none},
}
\begin{tikzpicture}
\begin{axis}[ptaxis, name=s, ymax=70, ytick={0,20,40,60}, ylabel={mAP$_\text{S}$}, title={(a) Where}]
  \addplot[ptpe] coordinates {(add,56.8) (red,33.3) (tra,51.3)};
  \addplot[pttc] coordinates {(add,36.8) (red,16.6) (tra,44.5)};
  \addplot[ptpcc] coordinates {(add,48.5) (red,47.0) (tra,42.9)};
  \addplot[ptti] coordinates {(add,63.8) (red,38.6) (tra,49.4)};
  \addplot[ptours] coordinates {(add,62.5) (red,47.5) (tra,57.4)};
\end{axis}
\begin{axis}[ptaxis, name=st, at={($(s.south east)+(0.36in,0)$)}, anchor=south west, ymax=50, ytick={0,10,20,30,40,50},
  ylabel={mAP$_\text{ST}$}, title={(b) Where and when}]
  \addplot[ptpe] coordinates {(add,35.8) (red,16.8) (tra,18.6)};
  \addplot[pttc] coordinates {(add,11.7) (red,7.0) (tra,11.3)};
  \addplot[ptpcc] coordinates {(add,33.4) (red,31.8) (tra,10.9)};
  \addplot[ptti] coordinates {(add,45.3) (red,28.1) (tra,10.9)};
  \addplot[ptours] coordinates {(add,43.7) (red,36.0) (tra,21.9)};
\end{axis}
\node[anchor=north, inner sep=0pt, font=\scriptsize, align=center] at ($(s.south west)!0.5!(st.south east)+(0,-0.2in)$) {%
  \tikz[baseline=-0.6ex]\fill[black!14, rounded corners=0.6pt] (0,-2pt) rectangle (5pt,2pt);~Pair embedding\quad
  \tikz[baseline=-0.6ex]\fill[black!28, rounded corners=0.6pt] (0,-2pt) rectangle (5pt,2pt);~Temporal choice\quad
  \tikz[baseline=-0.6ex]\fill[black!42, rounded corners=0.6pt] (0,-2pt) rectangle (5pt,2pt);~Classify, compare\\[1pt]
  \tikz[baseline=-0.6ex]\fill[black!58, rounded corners=0.6pt] (0,-2pt) rectangle (5pt,2pt);~Text-ITSR\quad
  \tikz[baseline=-0.6ex]\fill[appleteal, rounded corners=0.6pt] (0,-2pt) rectangle (5pt,2pt);~\mtcs};
\end{tikzpicture}
\vspace{-4pt}
\caption{\textbf{Where the gain comes from}: mean AP by change type on \dataset for \mtcs with WeMM-Emb.\ 9B and four baselines of \Cref{tab:exp_main}.}
\label{fig:per_type}
\vspace{-8pt}
\end{figure}
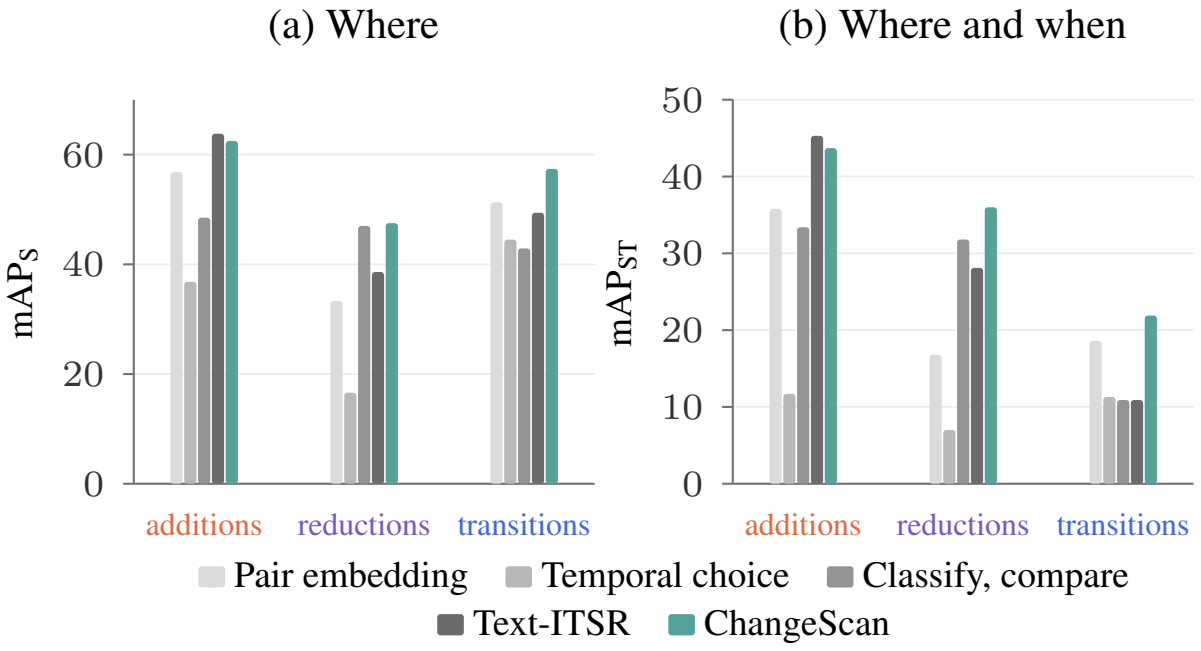

\paragraph{Where the gain comes from.}
\mtcs wins on reductions and transitions, in spatial and in spatio-temporal localization, and on additions it is on par with the trained Text-ITSR and ahead of the other baselines (\Cref{fig:per_type}). The pair embedder and Text-ITSR match the query with an image pair: they look for what the query names, and in a reduction it is gone from the later image. \mtcs sees the state before it disappears, in the falling curve of $s_b$. Classification, which also compares states, holds up on reductions, but not on additions and transitions.

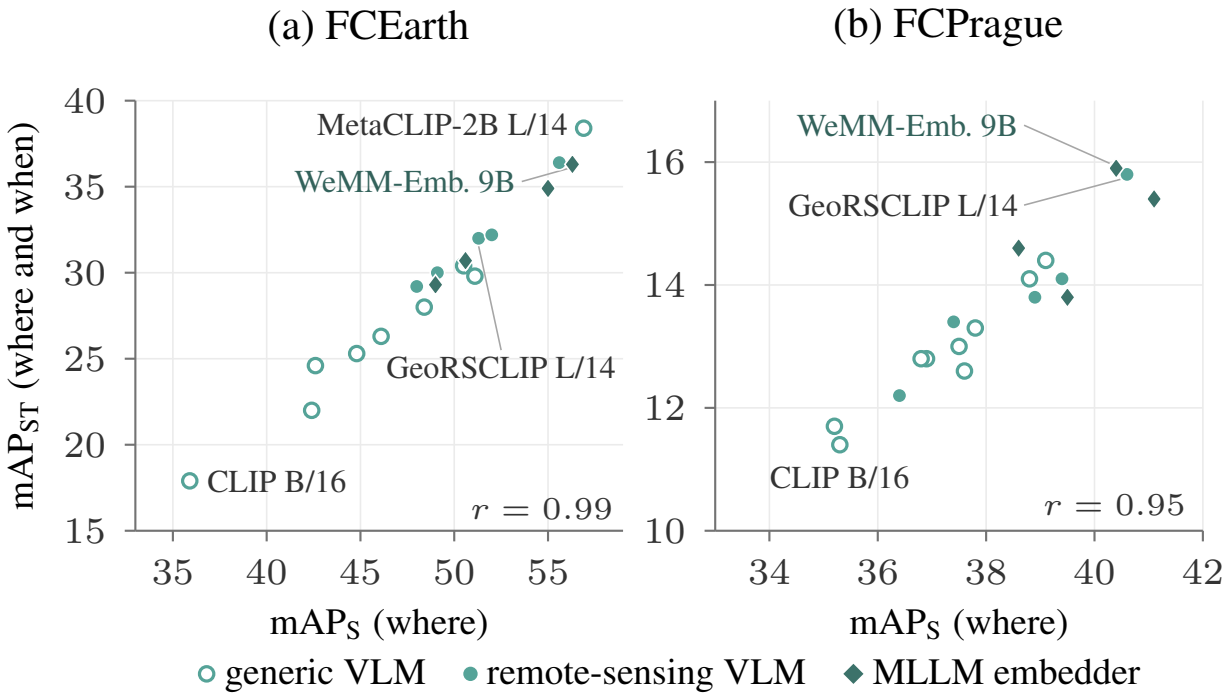
\begin{figure}[t]
\centering
\providecommand{\fcpnew}[1]{\textcolor{red}{#1}}   %
\pgfplotsset{
pptitle/.style={title style={anchor=south, at={(0.5,1)}, xshift=0pt}},   %
ppaxis/.style={dsaxis, pptitle, width=1.27in, height=1.12in, xmin=33, xmax=57, ymin=12, ymax=40,
  xtick={35,40,45,50,55}, ytick={15,20,25,30,35,40}, xmajorgrids, clip=false, xlabel={\mtcsp mAP$_\text{S}$ (where)}},
ppgen/.style={only marks, mark=*, mark size=1.35pt, appleteal, mark options={fill=white, line width=0.6pt}},           %
pprs/.style={only marks, mark=*, mark size=1.35pt, appleteal, mark options={draw=white, line width=0.3pt}},             %
ppmllm/.style={only marks, mark=diamond*, mark size=1.9pt, appleteal!70!black, mark options={draw=white, line width=0.3pt}},   %
}
\tikzset{pplab/.style={font=\fontsize{6}{6.5}\selectfont, text=black!80, inner sep=1pt},
  pplead/.style={black!35, line width=0.3pt}, ppref/.style={black!40, line width=0.5pt, dash pattern=on 2pt off 1.5pt}}
\begin{tikzpicture}
\begin{axis}[ppaxis, name=fce, xmin=33, xmax=59, ymin=15, ymax=40, xtick={35,40,45,50,55}, ytick={15,20,25,30,35,40}, xlabel={\tealnew{mAP$_\text{S}$ (where)}}, ylabel={\tealnew{mAP$_\text{ST}$ (where and when)}}, title={(a) \dataset}]
  \addplot[ppgen] coordinates {(35.9,17.9) (42.6,24.6) (42.4,22.0) (44.8,25.3) (46.1,26.3) (51.1,29.8) (50.5,30.4) (48.4,28.0) (56.9,38.4)};
  \addplot[pprs] coordinates {(49.1,30.0) (48.0,29.2) (51.3,32.0) (52.0,32.2) (55.6,36.4)};
  \addplot[ppmllm] coordinates {(50.6,30.7) (49.0,29.3) (55.0,34.9) (56.3,36.3)};
  \node[pplab, anchor=east] at (axis cs:56.40,38.60) {MetaCLIP-2B L/14};
  \draw[pplead] (axis cs:56.05,36.05) -- (axis cs:53.6,35.3) node[pplab, anchor=east, text=appleteal!60!black] {WeMM-Emb.\ 9B};
  \draw[pplead] (axis cs:51.30,31.55) -- (axis cs:52.50,25.50) node[pplab, anchor=north] {GeoRSCLIP L/14};
  \node[pplab, anchor=west] at (axis cs:36.50,17.90) {CLIP B/16};
  \node[pplab, anchor=south east] at (axis cs:58.8,15.3) {\tealnew{$r=0.99$}};
\end{axis}
\begin{axis}[ppaxis, name=fcp, at={($(fce.south east)+(0.24in,0)$)}, anchor=south west, xmin=33, xmax=42, ymin=10, ymax=17, xtick={34,36,38,40,42}, ytick={10,12,14,16}, xlabel={\tealnew{mAP$_\text{S}$ (where)}}, title={\fcpnew{(b) \ourdataset}}]
  \addplot[ppgen] coordinates {(35.3,11.4) (37.6,12.6) (35.2,11.7) (36.9,12.8) (37.5,13.0) (38.8,14.1) (39.1,14.4) (36.8,12.8) (37.8,13.3)};
  \addplot[pprs] coordinates {(36.4,12.2) (37.4,13.4) (40.6,15.8) (39.4,14.1) (38.9,13.8)};
  \addplot[ppmllm] coordinates {(38.6,14.6) (39.5,13.8) (41.1,15.4) (40.4,15.9)};
  \draw[pplead] (axis cs:40.28,15.98) -- (axis cs:38.7,16.6) node[pplab, anchor=east, text=appleteal!60!black] {WeMM-Emb.\ 9B};
  \draw[pplead] (axis cs:40.48,15.72) -- (axis cs:38.7,15.3) node[pplab, anchor=east] {GeoRSCLIP L/14};
  \node[pplab, anchor=north] at (axis cs:35.30,11.15) {CLIP B/16};
  \node[pplab, anchor=south east] at (axis cs:41.8,10.15) {\tealnew{$r=0.95$}};
\end{axis}
\node[anchor=north, inner sep=0pt, font=\scriptsize] at ($(fce.south west)!0.5!(fcp.south east)+(0,-0.33in)$) {%
  \tikz[baseline=-0.6ex]\draw[appleteal, fill=white, line width=0.6pt] (0,0) circle (1.35pt);~generic VLM\quad
  \tikz[baseline=-0.6ex]\fill[appleteal] (0,0) circle (1.35pt);~remote-sensing VLM\quad
  \tikz[baseline=-0.6ex]\fill[appleteal!70!black] (0,-1.9pt) -- (1.9pt,0) -- (0,1.9pt) -- (-1.9pt,0) -- cycle;~MLLM embedder};
\end{tikzpicture}
\vspace{-14pt}
\caption{\textbf{Plug and play.} \mtcs with 18 frozen VLMs, 14 CLIP-style and 4 MLLM embedders: where (mAP$_\text{S}$) and where and when (mAP$_\text{ST}$) improve together. Each panel has its own scale.}
\label{fig:plugplay}
\vspace{-8pt}
\end{figure}

\subsection{Plug and play}
\label{sec:exp_plug}

\mtcs turns any frozen VLM into a change localizer and improves with the VLM (\Cref{fig:plugplay}): over 18 VLMs, where and where-and-when improve together ($r=0.99$ on \dataset, $0.95$ on \ourdataset). Remote-sensing training helps at equal size (GeoRSCLIP over CLIP, both ViT-L/14: $+8.7$ mAP$_\text{S}$ on \dataset, $+3.0$ on \ourdataset), but a large generic model is the best on \dataset (MetaCLIP-2B ViT-L/14~\cite{xu2023demystifying}: 56.9 against 51.3 mAP$_\text{S}$), though not on \ourdataset (37.8 against 40.6). 

\begin{table}[t]
\centering
\caption{\textbf{What makes \mtcs work}, with WeMM-Emb.\ 9B: without the grid, text centering, or presence; with steps instead of spans for where, or spans instead of steps for when; or on the first and the last image only. $=$: same as \mtcs by definition.}
\label{tab:exp_ablation}
\vspace{-8pt}
\providecommand{\tealnew}[1]{\textcolor{appleteal}{#1}}
\providecommand{\fcpnew}[1]{\textcolor{red}{#1}}
\resizebox{\columnwidth}{!}{%
\begin{tabular}{l ccc ccc}
\toprule
& \multicolumn{3}{c}{\dataset} & \multicolumn{3}{c}{\ourdataset} \\
\cmidrule(lr){2-4}\cmidrule(l){5-7}
& mAP$_\text{S}$ & mAP$_\text{T}$ & mAP$_\text{ST}$ & mAP$_\text{S}$ & mAP$_\text{T}$ & mAP$_\text{ST}$ \\
\midrule
\rowcolor{oursblue}
\mtcs & 56.3 & 83.3 & 36.3 & 40.4 & 60.3 & 15.9 \\
\quad without centering (Eq.~\ref{eq:curve}) & 46.8 & 79.4 & 26.2 & 36.1 & 56.2 & 13.0 \\
\quad product in Eq.~\ref{eq:change} & 55.4 & $=$ & $=$ & 39.9 & $=$ & $=$ \\
\quad geometric mean in Eq.~\ref{eq:change} & 55.7 & $=$ & $=$ & 40.0 & $=$ & $=$ \\
\quad without presence (Eq.~\ref{eq:presence}) & 53.2 & 83.8 & 35.1 & 36.9 & 61.0 & 14.7 \\
\quad sum in Eq.~\ref{eq:presence} & 55.9 & $=$ & $=$ & 40.3 & $=$ & $=$ \\
\quad geometric mean in Eq.~\ref{eq:presence} & 56.1 & $=$ & $=$ & 40.5 & $=$ & $=$ \\
\quad sum in Eq.~\ref{eq:score} & 54.5 & 81.9 & 31.8 & 41.0 & 59.5 & 13.8 \\
\quad product in Eq.~\ref{eq:score} & 56.3 & 83.1 & 34.9 & 40.4 & 60.9 & 15.3 \\
\quad without the window in time (Eq.~\ref{eq:means}) & $=$ & 83.1 & 37.0 & $=$ & 60.1 & 16.0 \\
\quad without the grid (Eq.~\ref{eq:space}) & 54.8 & 81.1 & 35.8 & 35.9 & 54.8 & 12.5 \\
\quad steps for where & 51.6 & $=$ & $=$ & 39.2 & $=$ & $=$ \\
\quad spans for when & $=$ & 58.5 & 14.6 & $=$ & 30.8 & 4.4 \\
\quad first and last image only & 48.8 & 34.0 & 1.5 & 35.6 & 17.4 & 1.6 \\
\bottomrule
\end{tabular}%
}

\vspace{-10pt}
\end{table}

\subsection{What makes \mtcs work}
\label{sec:exp_ablation}

\paragraph{Centering.}
\fcpnew{Removing the corpus mean from the text embeddings is the key ingredient (\Cref{tab:exp_ablation}): with WeMM-Emb.\ 9B, it adds 9.5 mAP$_\text{S}$ and 10.1 mAP$_\text{ST}$ on \dataset, and 4.3 and 2.9 on \ourdataset, and it helps all 14 CLIP models of the supplementary material.}

\paragraph{Presence.}
\fcpnew{Requiring the queried state to be present helps where, not when (\Cref{tab:exp_ablation}): with WeMM-Emb.\ 9B, it adds 3.1 mAP$_\text{S}$ on \dataset and 3.5 on \ourdataset, but changes mAP$_\text{T}$ by $-0.5$ and $-0.7$. This is expected: mAP$_\text{T}$ ranks only the intervals of positive locations, where the queried change is known to happen.}

\paragraph{\fcpnew{Combining the terms.}}
\fcpnew{How the two states of a transition are combined hardly matters: a product, a sum or a geometric mean in \Cref{eq:change} or \Cref{eq:presence} changes mAP$_\text{S}$ by at most 0.9 (\Cref{tab:exp_ablation}). How change and presence are combined matters more: a sum in \Cref{eq:score} loses 4.5 mAP$_\text{ST}$ on \dataset and 2.1 on \ourdataset, since a large change can then make up for a missing state.}

\paragraph{Spatial grid.}
\fcpnew{The grid helps most on \ourdataset, whose locations hold more changes (5.1 tracks per changed location, against 2.3 in \dataset; \Cref{tab:datasets}): with WeMM-Emb.\ 9B, it adds 4.5 mAP$_\text{S}$ and 5.5 mAP$_\text{T}$ there, against 1.5 and 2.2 on \dataset (\Cref{tab:exp_ablation}).}

\paragraph{Spans tell where, steps tell when.}
\fcpnew{The candidate intervals of \Cref{sec:task_description} are what \mtcs needs (\Cref{tab:exp_ablation}). With steps instead of spans for where, it loses 4.7 mAP$_\text{S}$ with WeMM-Emb.\ 9B, since many spans show a change but only one step does. With spans instead of steps for when, it loses 24.8 mAP$_\text{T}$ and 21.7 mAP$_\text{ST}$, since only the step at which a change occurs shows when. Comparing only the first and the last image cannot tell when (34.0 against 83.3 mAP$_\text{T}$) and loses 7.5 mAP$_\text{S}$, since changes are often undone or followed by others.}

\providecommand{\tealnew}[1]{\textcolor{appleteal}{#1}} %
\providecommand{\fcpnew}[1]{\textcolor{red}{#1}}   %
\section{Conclusion}
\label{sec:conclusion}

Earth observation archives record where and when the world changed, but there was no way to ask them. We posed open-vocabulary change localization as one task, with one protocol for where, when, and both, and annotated two datasets: \dataset around the world and \ourdataset across Prague over twenty years. \mtcs, which needs no training, compares each image and grid cell with the states before and after a change, and scans spans for where and steps for when. It is the best method on both datasets, answers a query in at most 0.2\,s, and improves with the VLM. Where and when together remain hard: at best 15.9 mAP$_\text{ST}$ on \ourdataset. We hope this benchmark makes finding a change on Earth as easy as describing it.

\section*{Acknowledgements}
This work was supported by the EU Horizon Europe programme MSCA PF RAVIOLI (No.~101205297) and the GACR grant GA26-24228S. We acknowledge VSB -- Technical University of Ostrava, IT4Innovations National Supercomputing Center, Czech Republic, for awarding this project (OPEN-37-9) access to the LUMI supercomputer, owned by the EuroHPC Joint Undertaking, hosted by CSC (Finland) and the LUMI consortium, through the Ministry of Education, Youth and Sports of the Czech Republic via the e-INFRA CZ project (ID:~90254). We acknowledge the EuroHPC Joint Undertaking for awarding this project access to the EuroHPC supercomputer LUMI, hosted by CSC (Finland) and the LUMI consortium, through the EuroHPC AI for Science and Collaborative EU Projects access call (EHPC-AIF-2026SC04-325). We also acknowledge the EuroHPC Joint Undertaking for awarding access to the EuroHPC supercomputer LEONARDO, hosted by CINECA (Italy) and the LEONARDO consortium, through a EuroHPC Development Access call (EHPC-DEV-2025D06-091).

{
    \small
    \bibliographystyle{ieeenat_fullname}
    \bibliography{main}
}

\clearpage
\appendix
\let\fcptiles\undefined\let\fcppending\undefined\let\fcpnochange\undefined   %
\setcounter{table}{0}\setcounter{figure}{0}\setcounter{equation}{0}
\renewcommand{\thetable}{S\arabic{table}}
\renewcommand{\thefigure}{S\arabic{figure}}
\renewcommand{\theequation}{S\arabic{equation}}
\adjustboxset{scale=\suptabscale}
\renewcommand{\topfraction}{0.9}\renewcommand{\bottomfraction}{0.5}\renewcommand{\textfraction}{0.08}
\renewcommand{\floatpagefraction}{0.75}\renewcommand{\dbltopfraction}{0.9}\renewcommand{\dblfloatpagefraction}{0.75}
\setcounter{topnumber}{3}\setcounter{dbltopnumber}{3}\setcounter{totalnumber}{5}
\makeatletter\setlength{\@fptop}{0pt}\setlength{\@fpsep}{\floatsep}\setlength{\@fpbot}{0pt plus 1fil}\makeatother

\onecolumn
\begin{center}
  \Large\textbf{Appendix}
\end{center}
\vspace{0.5em}
\startcontents[supp]
\begingroup
  \setcounter{tocdepth}{2}
  \setlength{\parskip}{0pt}
  \printcontents[supp]{l}{1}{}
\endgroup
\twocolumn

\section{Additional Related Work}\label{sec:related_sup}
This section extends Section~2 of the main paper to change detection, satellite image time series, vision--language models in Earth observation, language-based temporal localization beyond Earth observation, and related datasets.

\subsection{Change detection}
Change detection (CD) has been reviewed extensively~\cite{shafique2022deep,bai2023deep,cheng2024change}. Early deep methods compare the two images with Siamese CNNs~\cite{daudt2018fully,daudt2018urban}, with architectures for multi-level difference features~\cite{zhang2020feature,zheng2021clnet} and unsupervised variants~\cite{de2019unsupervised}, treating CD as dense pixel-wise classification. As CNNs capture long-range context poorly, Transformer-based models followed~\cite{chen2021remote,bandara2022transformer,li2022transunetcd,zhang2022swinsunet,jiang2023vct}, and more recently state-space models~\cite{chen2024changemamba} and adapters on vision foundation models~\cite{li2024new}. Semantic CD also predicts the land-cover classes before and after the change~\cite{daudt2019multitask,yang2022asymmetric,ding2024joint}. Other lines of work reduce the annotation cost through single-temporal supervision~\cite{zheng2021change} or synthetic change data~\cite{zheng2023scalable}, or extend CD to 3D~\cite{coletta20223dcd,marsocci2023inferring} and SAR imagery~\cite{gong2015change,cui2024enhanced}. These methods are trained for a fixed set of change classes and assume a given bi-temporal pair.

\paragraph{Open-vocabulary CD.}
Vision--language models first entered CD as a source of text-guided features for supervised training~\cite{dong2024changeclip}. AnyChange~\cite{zheng2024segment} showed that SAM features yield zero-shot, class-agnostic change proposals, and open-vocabulary CD (OVCD) methods assign categories to such proposals: DynamicEarth~\cite{dynamicearth2025} builds and benchmarks training-free pipelines from mask proposal, comparison, and identification models, Semantic-CD~\cite{zhu2025semantic} relies on CLIP for open-vocabulary semantic CD, OpenDPR~\cite{guo2026opendpr} matches proposals to diffusion-generated visual prototypes, OmniOVCD~\cite{omniovcd2026} builds on SAM~3, and AdaptOVCD~\cite{adaptovcd2026} adaptively fuses several foundation models. All of them take a bi-temporal pair and return a change mask for a named category; none searches over time.

\subsection{Satellite image time series}
The shift from snapshots to continuous monitoring has made satellite image time series (SITS) analysis a core topic in remote sensing~\cite{miller2024deep}. Classical approaches detect breaks in per-pixel spectral trajectories: BFAST~\cite{verbesselt2010detecting} decomposes a series into trend, seasonal, and remainder components, LandTrendr~\cite{kennedy2010detecting} segments annual Landsat trajectories, and CCDC~\cite{zhu2014continuous} fits harmonic models to all available Landsat observations, flags breaks, and classifies the resulting segments, an approach used to produce global land-cover dynamics maps~\cite{zhang2024glc_fcs30d}. Generic change-point detectors such as CUSUM~\cite{page1954continuous} and BOCPD~\cite{adams2007bayesian} rest on the same principle; we run them on the similarity curves of \mtcs as baselines. Deep SITS models replaced handcrafted features with recurrent networks~\cite{sharma2018land,sun2019using}, temporal CNNs~\cite{pelletier2019temporal}, and temporal self-attention~\cite{yuan2020self,garnot2020satellite,garnot2021panoptic,tseng2023lightweight}, mainly for crop monitoring~\cite{wu2023challenges} and land-cover mapping; time-series CD is then derived from per-date maps~\cite{he2024time} or from consecutive image pairs~\cite{hafner2024continuous}. Self-supervised and foundation models use time to learn seasonal invariance~\cite{manas2021seasonal}, to separate long-term change from seasonal variation~\cite{mall2023change}, or to encode multi-temporal inputs~\cite{cong2022satmae,astruc2025anysat,tseng2025galileo,brown2025alphaearth}. Multi-temporal benchmarks follow buildings~\cite{vanetten2021multi}, land use, and land cover~\cite{verma2021qfabric,toker2022dynamicearthnet} over time, or support the discovery of change events~\cite{nips2022changeevent}. In all cases, labels come from a fixed taxonomy or are absent, and the output is a map or a break date; none of these methods accepts a free-form description of the change to look for. Prior work treats a time series as a sequence with one label~\cite{garnot2020satellite} or a label per time step~\cite{toker2022dynamicearthnet}; we treat a collection of time series as a searchable archive in which a described change must be localized in space and time.

\subsection{Vision--language models in Earth observation}
The success of CLIP~\cite{radford2021learningtransferablevisualmodels} on natural images sparked vision--language representation learning for Earth observation (EO)~\cite{li2024vision}. Generic VLMs suffer from a domain gap on out-of-distribution imagery~\cite{shu2023clipood,vidit2023clip}, which EO-specific models reduce through contrastive training on remote sensing image--text pairs, \eg, RemoteCLIP~\cite{liu2023remoteclip}, GeoRSCLIP~\cite{zhang2024rs5m}, SkyCLIP~\cite{wang2024skyscript}, and RS-CLIP~\cite{li2023rs}, or by extending the alignment to multispectral data~\cite{marimo2025beyond}, ground-level imagery~\cite{jain2025senclip}, and pixel time series~\cite{jain2026timesenclip}. These models support zero-shot classification, text--image retrieval~\cite{yuan2022remote,silva2024large}, composed image retrieval~\cite{psomas2024composed}, and training-free open-vocabulary segmentation~\cite{li2025segearth}. Multimodal LLMs add captioning, question answering, and grounding~\cite{hu2025rsgpt,kuckreja2024geochat,soni2024earthdial}, open-world interpretation~\cite{zhu2025skysense}, and reasoning over image sequences~\cite{irvin2024teochat}, and generative foundation models such as TerraMind~\cite{jakubik2025terramind} connect many modalities, including text and geolocation. Image--text models, however, encode the content of single images, and temporal MLLMs reason about sequences that a user provides. To our knowledge, none has been used to search an archive for a described change and localize it in time. \mtcs does so by scanning the similarity curves of a frozen VLM.

\subsection{Language-based temporal localization beyond Earth observation}
Localizing a described event in time is well studied for video. Moment retrieval predicts the start and end of the moment described by a sentence~\cite{hendricks2017localizing,gao2017tall}, with DETR-style detectors as a common recent design~\cite{lei2021detecting}; video corpus moment retrieval localizes the moment within a large collection of videos, so the relevant video must also be found~\cite{escorcia2019temporal}; and spatio-temporal video grounding returns a tube in space and time~\cite{zhang2020does}. Closest to our before/after queries, object state-change localization finds the frames that show the initial state, the state-modifying action, and the end state~\cite{soucek2022look}, also in an open-world setting~\cite{xue2024learning}, and STVchrono~\cite{sun2024stvchrono} studies long-term change in street-view image sequences. Open-vocabulary change localization is the Earth-observation counterpart of video corpus moment retrieval, with locations in the role of videos and intervals in the role of moments. The data, however, differ. Satellite sequences hold a few irregularly spaced images from varying sensors, not densely sampled frames. Season, illumination, and viewing geometry vary widely. And a change appears as two states, often several images apart, not as an action.

\subsection{Related datasets}
We compare existing remote sensing change datasets by their \emph{temporal horizon} (bi-temporal \vs multi-temporal) and their \emph{supervision} (dense masks, bounding boxes, or text such as captions and question--answer pairs), and then turn to what none of them offers: what changed, where, and when along a whole sequence.

\paragraph{Temporal horizon.}
Most established benchmarks are \emph{bi-temporal}: each sample is a before--after pair acquired over the same area. Examples include OSCD~\cite{daudt2018urban}, LEVIR-CD~\cite{chen2020spatial}, S2Looking~\cite{shen2021s2looking}, Hi-UCD~\cite{tian2022large}, and Hi-CNA~\cite{sun2024identifying}, as well as the captioned DUBAI-CCD~\cite{hoxha2022change}, LEVIR-CC~\cite{liu2022remote}, WHU-CDC~\cite{shi2024multitask}, and SECOND-CC~\cite{karaca2025robust}. They benchmark binary or semantic change detection and change captioning, and offer many aligned pairs but no temporal context. \emph{Multi-temporal} datasets are scarcer: SpaceNet~7~\cite{vanetten2021multi} tracks building footprints in monthly mosaics, QFabric~\cite{verma2021qfabric} labels change types and construction status over five dates, DynamicEarthNet~\cite{toker2022dynamicearthnet} provides monthly land-cover labels, fMoW~\cite{christie2018functional} offers temporal views of functional categories, and the Change Event Dataset~\cite{nips2022changeevent} targets the discovery of change events. Their temporal labels follow fixed taxonomies rather than free-form descriptions of what changed.

\paragraph{Annotation modality.}
Many benchmarks provide \emph{pixel-level change masks}, which suit segmentation models but carry little semantics beyond a set of predefined categories. In high-resolution urban benchmarks, these categories are often restricted to a few object classes such as buildings and roads (\eg, LEVIR-MCI~\cite{liu2024change}, WHU-CDC, BANDON~\cite{pang2023detecting}), whereas others cover multiple land-cover classes (\eg, SECOND-CC, Hi-UCD, DynamicEarthNet). Text-based supervision is increasingly common, either as \emph{change captions} that describe the transformation in free form (\eg, RSCC~\cite{chen2025rscclargescaleremotesensing}) or as \emph{question--answer} pairs (\eg, CDVQA~\cite{yuan2022change}, ChangeChat~\cite{deng2024changechat}, QAG-360K~\cite{li2024show}, GeoLLaVA~\cite{elgendy2024geollava}, TEOChatlas~\cite{irvin2024teochat}, EarthDial-Instruct~\cite{soni2024earthdial}, and DVL-Bench~\cite{xuan2025dynamicvl}) for grounded question answering and dialogue over remote sensing imagery.

\paragraph{What is missing.}
A persistent limitation appears when moving from bi-temporal to \emph{multi-temporal} settings: while several bi-temporal datasets couple semantics with spatial localization (\eg, through class-specific masks), multi-temporal datasets rarely ground \emph{what} changed and \emph{where} densely across a sequence. A few recent resources move in this direction but remain limited. EarthDial grounds question answering with bounding boxes but over short horizons (up to $\sim$4 timestamps), DynamicEarthNet provides monthly semantic masks over two years but for broad land-cover categories rather than fine-grained change semantics, and DynamicVL~\cite{xuan2025dynamicvl} covers long periods but evaluates question answering and referring change segmentation on given sequences. \tealnew{\dataset and \ourdataset address this gap with \emph{tracks}: a box for every region that changes, with its state in every image, over 3 to 8 images around the world in \dataset and nine images over twenty years across a city in \ourdataset.}

\FloatBarrier
\section{Evaluation Details}\label{sec:eval_sup}
\begin{newtext}
This section complements Section~3 of the main paper. \Cref{sec:eval_sup_cand} details the candidate intervals and the three rankings, \Cref{sec:eval_sup_choices} motivates the design choices, \Cref{sec:eval_sup_chance} gives the chance levels, and \Cref{sec:eval_sup_metrics} defines further metrics.

\subsection{Candidate intervals and rankings}
\label{sec:eval_sup_cand}
\paragraph{Scores.}
Each method scores a location and its candidates. The location score is the maximum over its spans for every method but two: the temporal-choice MLLMs score a location by the reranker score of its chosen span, and the random baseline draws location and candidate scores independently. The predicted interval of a location is its highest-scoring candidate for when. Items with equal scores are ordered by a fixed pseudo-random permutation, a hash of the item identifiers, which is the same for every method, and a ranked interval within $\delta$ of several ground-truth intervals is matched to the one with the smallest ATE, the earliest on ties.

\begin{table*}[tp]
\centering
\caption{\tealnew{\textbf{The three tasks on one location with nine images}, as in \ourdataset: the candidates, what is ranked, when a ranked item is correct, and the ground truth, whose size divides AP. Where counts a positive location once; when and where and when count each of its intervals.}}
\label{tab:three_tasks_sup}
\vspace{-8pt}
\begin{adjustbox}{max width=\linewidth}
\begin{tabularx}{\suptabunscale\linewidth}{@{}>{\raggedright\arraybackslash}p{4.1cm}>{\raggedright\arraybackslash}X>{\raggedright\arraybackslash}X>{\raggedright\arraybackslash}X@{}}
\toprule
& \textbf{Spatial} & \textbf{Temporal} & \textbf{Spatio-temporal} \\
& where, mAP$_\text{S}$ & when, mAP$_\text{T}$ & where and when, mAP$_\text{ST}$ \\
\midrule
\multicolumn{4}{@{}l}{Candidates} \\
\quad addition or reduction & 36 spans & 8 steps & 8 steps \\
\quad transition & 36 spans & 36 spans & 36 spans \\
\addlinespace
Ranked & all locations, each scored from its spans & the candidates of one positive location & the candidates of all locations together \\
\addlinespace
Correct if & the location is positive & ATE $\leq\delta$ to an unmatched ground-truth interval of the location & ATE $\leq\delta$ to an unmatched ground-truth interval of its location \\
\addlinespace
Ground truth (divides AP) & the positive locations & the intervals $\mathcal{T}_q(l)$ of the location & the intervals of all positive locations \\
\addlinespace
Location with three intervals & counts once & three intervals to find & three intervals to find \\
\addlinespace
Averaged over & queries & positive locations, $\delta\in\{0,1\}$, queries & $\delta\in\{0,1\}$, queries \\
\bottomrule
\end{tabularx}
\end{adjustbox}

\vspace{-12pt}
\end{table*}

\paragraph{One location in the three tasks.}
\Cref{tab:three_tasks_sup} follows one location with nine images through the three tasks. Let it have three intervals of a query, \eg, a field that loses its vegetation three times. Where scores the location from its 36 spans and counts it once: it is one of the positive locations, however many intervals it has. When ranks the 8 steps of the location, or its 36 spans for a transition, against its three intervals, and divides the AP of the location by three. Where and when ranks the same candidates together with those of all other locations, and the three intervals are three of the ground-truth intervals of the query. In when and in where and when, each interval needs its own candidate, since one candidate matches at most one interval.

\subsection{Design choices}
\label{sec:eval_sup_choices}
\paragraph{One metric family.}
AP for all three tasks makes them comparable and rewards a confident ranking, which is what a search over an archive needs: a user inspects the top of the list. The three APs also tell where a method fails: a low mAP$_\text{ST}$ with a high mAP$_\text{S}$ and a low mAP$_\text{T}$ means that the time is wrong; with a high mAP$_\text{T}$ too, it means that the candidate scores are not comparable across locations.

\paragraph{Candidates follow the ground truth.}
The interval of an addition or a reduction is a step by definition (Section~3.1 of the main paper), so a span of several steps can never be its exact interval. Ranking only the steps for when gives every method the same, smallest list that contains every ground-truth interval; a transition may pass through an intermediate state, so its list keeps all spans. Where needs no interval: any span over a change shows that the location changed, so each method scores the locations from all spans.

\paragraph{Location-level spatial AP.}
The spatial AP checks only whether a location is positive, not which images a method based its decision on. Such evidence exists only for methods that score pairs of images; a model that takes the whole sequence as input has none. For pair-based methods, the chosen pair is also a choice of time, so requiring it to be correct would mix time into the spatial task. We report this evidence separately (evidence accuracy, \Cref{sec:eval_sup_metrics}).

\paragraph{Every interval in where and when.}
mAP$_\text{ST}$ ranks the candidates of all locations and counts every ground-truth interval, so a location that changes several times must be found once for each change. A variant that ranks only the predicted interval of each location credits at most one change per location; we report it as a further metric (\Cref{sec:eval_sup_metrics}).
\end{newtext}

\paragraph{AP for temporal localization.}
The mean temporal error of a single predicted interval is more intuitive than an AP, but it ignores the scores of all other candidates, cannot account for several intervals at a location, and is unbounded. The temporal AP uses the full ranking of the candidates, handles several intervals through one-to-one matching, and lies in $[0,1]$ like the other two APs. Its chance level depends on the sequence length (\Cref{sec:eval_sup_chance}); we do not normalize it, since a normalization would change the metric, and report a random baseline instead. For readers used to error-based metrics, we also report the success rate (\Cref{sec:eval_sup_metrics}).

\paragraph{Image offsets instead of temporal IoU.}
Moment retrieval in video measures the temporal IoU between the predicted and ground-truth intervals~\cite{hendricks2017localizing,gao2017tall}. Our sequences have 3 to 9 irregularly spaced images, so the IoU of two index intervals takes few values and depends on the length of the ground-truth interval: a prediction shifted by one image has an IoU of 0 for a one-step interval, \eg, $(4,5)$ for $(3,4)$, but of $0.5$ for a three-step interval, \eg, $(2,5)$ for $(1,4)$. The ATE counts the same offset in both cases.

\begin{newtext}
\paragraph{Maximum in the ATE.}
The two images of an interval carry separate facts, the last image showing $s_b$ and the first showing $s_a$, and the maximum of the two offsets requires both to be within $\delta$, as change-point evaluation requires each detected change to lie within a margin of a true one~\cite{truong2020selective}. At $\delta=0$, the maximum and the mean of the offsets coincide. They also coincide when the predicted and ground-truth intervals have the same length, which holds for every step of an addition or a reduction. They differ only for transitions, \eg, for the ground-truth interval $(1,4)$, the mean would also accept $(1,2)$ and $(3,4)$ at $\delta=1$, although each misses one of the two states by two images. With the mean, mAP$_\text{T}$ and mAP$_\text{ST}$ rise by at most 1.3 for the methods of Table~2 of the main paper, and the best method of each group remains the same (\Cref{tab:tolerances_sup}).

\paragraph{Tolerances.}
We average over $\delta\in\{0,1\}$. With 3 to 9 images, $\delta=2$ is too lenient: in a sequence of five images, every step is within two images of a ground-truth step in the middle of the sequence. $\delta=1$ absorbs a one-image ambiguity of the annotation, \eg, when a change is only partly visible or an image is cloudy, while $\delta=0$ requires the exact interval. \Cref{tab:tolerances_sup} reports each tolerance, including $\delta=2$.
\end{newtext}

\begin{table*}[tp]
\centering
\caption{\tealnew{\textbf{Each tolerance, and the mean instead of the maximum in the ATE}, for the methods of Table~2 of the main paper: mAP$_\text{T}$ and mAP$_\text{ST}$ at $\delta\in\{0,1,2\}$ with the ATE of the main paper (maximum of the two offsets), and averaged over $\delta\in\{0,1\}$ with the mean of the two offsets. Grouped by model as Table~2; best of each group in bold.}}
\label{tab:tolerances_sup}
\vspace{-8pt}
\begin{adjustbox}{max width=\linewidth}
\begin{tabular}{l l c c c c c c c c}
\toprule
& & \multicolumn{4}{c}{mAP$_\text{T}$} & \multicolumn{4}{c}{mAP$_\text{ST}$} \\
\cmidrule(lr){3-6}\cmidrule(l){7-10}
& & \multicolumn{3}{c}{maximum of the offsets} & mean & \multicolumn{3}{c}{maximum of the offsets} & mean \\
\cmidrule(lr){3-5}\cmidrule(lr){6-6}\cmidrule(lr){7-9}\cmidrule(l){10-10}
\textit{\dataset} & Model & $\delta{=}0$ & $\delta{=}1$ & $\delta{=}2$ & $\delta{\in}\{0,1\}$ & $\delta{=}0$ & $\delta{=}1$ & $\delta{=}2$ & $\delta{\in}\{0,1\}$ \\
\midrule
Random & -- & 46.9 & 75.3 & 89.3 & 62.0 & 1.9 & 3.8 & 5.0 & 2.9 \\
\midrule
\emph{Change points:} CUSUM & GeoRSCLIP L/14 & 45.3 & 72.1 & 85.3 & 59.1 & 3.2 & 14.7 & 19.9 & 9.0 \\
\emph{Change points:} BOCPD & GeoRSCLIP L/14 & 53.2 & 75.0 & 85.6 & 64.5 & 1.2 & 1.4 & 1.6 & 1.3 \\
\emph{Change points:} linear segmentation & GeoRSCLIP L/14 & 68.3 & 87.5 & 94.4 & 78.5 & 5.5 & 7.9 & 9.0 & 6.8 \\
\emph{Classify, compare:} top-1 label, query states & GeoRSCLIP L/14 & 60.7 & 82.5 & 92.9 & 72.1 & 20.4 & 26.2 & 29.0 & 23.4 \\
\emph{Classify, compare:} probabilities, query states & GeoRSCLIP L/14 & 71.5 & 87.3 & 93.9 & 79.9 & 25.5 & 30.4 & 32.4 & 28.0 \\
\emph{Classify, compare:} probabilities, 1,000 corpus terms & GeoRSCLIP L/14 & 66.6 & 84.6 & 92.1 & 76.0 & 16.5 & 20.1 & 21.6 & 18.4 \\
\emph{Trained:} Text-ITSR TFF & GeoRSCLIP L/14 & 71.2 & 87.4 & 94.4 & 80.3 & 29.3 & \textbf{34.4} & \textbf{36.6} & 32.1 \\
\rowcolor{oursblue}
\mtcs (ours) & GeoRSCLIP L/14 & \textbf{75.4} & \textbf{89.0} & \textbf{95.0} & \textbf{82.7} & \textbf{29.9} & 34.1 & 36.0 & \textbf{32.2} \\
\midrule
\emph{Segment, compare:} SegEarth-OV & CLIP B/16 & 63.8 & 84.1 & 92.6 & 74.8 & 12.2 & 18.7 & 20.6 & 15.6 \\
\emph{Segment, compare:} ClearCLIP & CLIP B/16 & 61.8 & 85.2 & 93.5 & 74.2 & 6.4 & 10.0 & 11.5 & 8.3 \\
\emph{Segment, compare:} SCLIP & CLIP B/16 & 62.7 & 83.0 & 93.5 & 73.7 & 10.7 & 14.1 & 15.4 & 12.5 \\
\emph{Segment, compare:} SAM 3 & SAM 3 & 57.5 & 81.4 & 90.9 & 69.9 & 8.1 & 13.7 & 16.9 & 11.0 \\
\emph{Detect changes:} AnyChange & SAM-H, CLIP B/16 & \textbf{69.9} & 85.6 & 92.2 & \textbf{78.4} & 14.6 & 18.6 & 20.3 & 16.8 \\
\emph{Detect changes:} DynamicEarth M-C-I & SAM-H, DINOv2-B, CLIP B/16 & 69.4 & 85.1 & 92.2 & 78.2 & 13.4 & 19.1 & 20.9 & 16.4 \\
\emph{Detect changes:} DynamicEarth I-M-C & GDINO-L, SAM 2.1-L, DINO-B & 51.6 & 80.0 & 91.4 & 66.4 & 3.3 & 5.9 & 7.3 & 4.7 \\
\rowcolor{oursblue}
\mtcs (ours) & CLIP B/16 & 68.8 & \textbf{85.7} & \textbf{94.3} & 78.1 & \textbf{15.9} & \textbf{19.9} & \textbf{22.1} & \textbf{18.0} \\
\midrule
\emph{MLLM:} pair embedding & WeMM-Emb.\ 9B & 69.0 & 84.8 & 93.5 & 78.1 & 23.1 & 28.0 & 30.2 & 25.7 \\
\rowcolor{oursblue}
\mtcs (ours) & WeMM-Emb.\ 9B & \textbf{77.2} & \textbf{89.3} & \textbf{94.3} & \textbf{83.7} & \textbf{33.7} & \textbf{38.9} & \textbf{40.6} & \textbf{36.5} \\
\midrule
\emph{MLLM:} pair reranker & Qwen3-VL-Reranker 8B & 63.4 & 82.7 & 92.2 & 74.3 & 15.6 & 20.5 & 22.4 & 18.2 \\
\emph{MLLM:} captions, text retrieval & Qwen3-VL 8B & 55.6 & 78.1 & 88.3 & 67.8 & 7.7 & 13.7 & 16.3 & 10.9 \\
\emph{MLLM:} temporal choice, pair reranker & Qwen3-VL 8B & 66.8 & \textbf{89.3} & \textbf{95.5} & 78.6 & 7.4 & 12.6 & 13.8 & 10.1 \\
\rowcolor{oursblue}
\mtcs (ours) & Qwen3-VL-Emb.\ 8B & \textbf{73.4} & 86.0 & 92.9 & \textbf{80.3} & \textbf{26.5} & \textbf{32.0} & \textbf{33.9} & \textbf{29.4} \\
\bottomrule
\end{tabular}%
\end{adjustbox}

\vspace{4pt}
\begin{adjustbox}{max width=\linewidth}
\begin{tabular}{l l c c c c c c c c}
\toprule
& & \multicolumn{4}{c}{mAP$_\text{T}$} & \multicolumn{4}{c}{mAP$_\text{ST}$} \\
\cmidrule(lr){3-6}\cmidrule(l){7-10}
& & \multicolumn{3}{c}{maximum of the offsets} & mean & \multicolumn{3}{c}{maximum of the offsets} & mean \\
\cmidrule(lr){3-5}\cmidrule(lr){6-6}\cmidrule(lr){7-9}\cmidrule(l){10-10}
\textit{\ourdataset} & Model & $\delta{=}0$ & $\delta{=}1$ & $\delta{=}2$ & $\delta{\in}\{0,1\}$ & $\delta{=}0$ & $\delta{=}1$ & $\delta{=}2$ & $\delta{\in}\{0,1\}$ \\
\midrule
Random & -- & 29.8 & 54.0 & 69.4 & 42.8 & 3.2 & 6.3 & 8.8 & 4.9 \\
\midrule
\emph{Change points:} CUSUM & GeoRSCLIP L/14 & 31.7 & 51.0 & 63.2 & 41.9 & 3.8 & 6.7 & 8.6 & 5.3 \\
\emph{Change points:} BOCPD & GeoRSCLIP L/14 & 30.5 & 50.5 & 63.8 & 41.4 & 2.7 & 3.9 & 4.6 & 3.3 \\
\emph{Change points:} linear segmentation & GeoRSCLIP L/14 & 38.3 & 59.4 & 72.9 & 49.6 & 4.8 & 7.5 & 9.2 & 6.2 \\
\emph{Classify, compare:} top-1 label, query states & GeoRSCLIP L/14 & 32.3 & 55.0 & 70.9 & 44.7 & 5.1 & 8.8 & 11.7 & 7.2 \\
\emph{Classify, compare:} probabilities, query states & GeoRSCLIP L/14 & 38.8 & 58.5 & 71.6 & 49.6 & 6.9 & 9.0 & 10.2 & 8.0 \\
\emph{Classify, compare:} probabilities, 1,000 corpus terms & GeoRSCLIP L/14 & 38.5 & 58.2 & 71.4 & 49.2 & 6.1 & 7.7 & 8.7 & 7.0 \\
\emph{Trained:} Text-ITSR TFF & GeoRSCLIP L/14 & 41.1 & 63.3 & 75.7 & 53.4 & 9.0 & 14.3 & 16.7 & 11.9 \\
\rowcolor{oursblue}
\mtcs (ours) & GeoRSCLIP L/14 & \textbf{51.4} & \textbf{69.3} & \textbf{78.9} & \textbf{61.2} & \textbf{13.1} & \textbf{18.6} & \textbf{21.4} & \textbf{16.0} \\
\midrule
\emph{Segment, compare:} SegEarth-OV & CLIP B/16 & 41.5 & 63.5 & 75.7 & 53.7 & 6.1 & 10.9 & 13.1 & 8.6 \\
\emph{Segment, compare:} ClearCLIP & CLIP B/16 & 37.7 & 60.5 & 73.2 & 50.2 & 4.7 & 8.8 & 10.6 & 6.9 \\
\emph{Segment, compare:} SCLIP & CLIP B/16 & 35.6 & 58.5 & 72.5 & 48.2 & 4.0 & 7.4 & 9.0 & 5.8 \\
\emph{Segment, compare:} SAM 3 & SAM 3 & 38.1 & 59.9 & 73.8 & 50.1 & 6.2 & 11.0 & 13.7 & 8.7 \\
\emph{Detect changes:} AnyChange & SAM-H, CLIP B/16 & 45.3 & 65.1 & 75.6 & 56.2 & 8.3 & 12.6 & 14.8 & 10.6 \\
\emph{Detect changes:} DynamicEarth M-C-I & SAM-H, DINOv2-B, CLIP B/16 & \textbf{46.8} & \textbf{66.3} & \textbf{76.7} & \textbf{57.6} & \textbf{9.6} & \textbf{14.3} & \textbf{16.7} & \textbf{12.1} \\
\emph{Detect changes:} DynamicEarth I-M-C & GDINO-L, SAM 2.1-L, DINO-B & 36.5 & 58.2 & 73.1 & 48.5 & 5.2 & 9.1 & 11.4 & 7.3 \\
\rowcolor{oursblue}
\mtcs (ours) & CLIP B/16 & 43.9 & 64.9 & 75.9 & 55.3 & 8.8 & 14.1 & \textbf{16.7} & 11.6 \\
\midrule
\emph{MLLM:} pair embedding & WeMM-Emb.\ 9B & 43.8 & 63.7 & 74.9 & 54.8 & 9.8 & 13.4 & 15.2 & 11.7 \\
\rowcolor{oursblue}
\mtcs (ours) & WeMM-Emb.\ 9B & \textbf{51.7} & \textbf{68.8} & \textbf{78.6} & \textbf{61.2} & \textbf{13.4} & \textbf{18.4} & \textbf{21.1} & \textbf{16.1} \\
\midrule
\emph{MLLM:} pair reranker & Qwen3-VL-Reranker 8B & 46.0 & 65.0 & 76.0 & 56.7 & 10.7 & 14.5 & 16.7 & 12.8 \\
\emph{MLLM:} captions, text retrieval & Qwen3-VL 8B & 36.1 & 59.5 & 73.0 & 48.8 & 6.3 & 10.4 & 13.1 & 8.5 \\
\emph{MLLM:} temporal choice, pair reranker & Qwen3-VL 8B & 41.6 & \textbf{67.0} & \textbf{78.8} & 55.1 & 5.3 & 11.0 & 13.7 & 8.4 \\
\rowcolor{oursblue}
\mtcs (ours) & Qwen3-VL-Emb.\ 8B & \textbf{48.8} & 66.4 & 77.0 & \textbf{58.5} & \textbf{11.4} & \textbf{16.2} & \textbf{18.9} & \textbf{14.0} \\
\bottomrule
\end{tabular}%
\end{adjustbox}

\vspace{-12pt}
\end{table*}

\begin{table*}[tp]
\centering
\caption{\tealnew{\textbf{Further metrics} for the methods of Table~2 of the main paper (\Cref{sec:eval_sup_metrics}): location-level spatio-temporal AP, success rate S@$\delta$, and evidence accuracy (EA), in \%. All \ourdataset sequences have nine images, so S@$\delta$ is not directly comparable across the two datasets.}}
\label{tab:metrics_sup}
\vspace{-8pt}
\begin{adjustbox}{max width=\linewidth}
\begin{tabular}{l l cccc cccc}
\toprule
& & \multicolumn{4}{c}{\dataset} & \multicolumn{4}{c}{\ourdataset} \\
\cmidrule(lr){3-6}\cmidrule(l){7-10}
Method & Model & mAP$_\text{ST}^\text{loc}$ & S@0 & S@1 & EA & mAP$_\text{ST}^\text{loc}$ & S@0 & S@1 & EA \\
\midrule
Random & -- & 2.0 & 24.0 & 59.8 & 29.5 & 2.3 & 13.1 & 35.4 & 19.6 \\
\midrule
\emph{Change points:} CUSUM & GeoRSCLIP L/14 & 7.3 & 22.3 & 57.0 & 24.7 & 3.6 & 15.5 & 36.8 & 21.1 \\
\emph{Change points:} BOCPD & GeoRSCLIP L/14 & 1.3 & 34.6 & 63.4 & 38.4 & 1.8 & 15.1 & 35.7 & 18.8 \\
\emph{Change points:} linear segmentation & GeoRSCLIP L/14 & 6.3 & 54.0 & 81.8 & 57.5 & 5.0 & 23.9 & 49.0 & 28.2 \\
\emph{Classify, compare:} top-1 label, query states & GeoRSCLIP L/14 & 25.2 & 44.3 & 72.0 & 61.7 & 5.0 & 16.5 & 36.9 & 35.8 \\
\emph{Classify, compare:} probabilities, query states & GeoRSCLIP L/14 & 30.4 & 57.4 & 79.5 & 77.0 & 6.9 & 22.5 & 43.8 & 46.6 \\
\emph{Classify, compare:} probabilities, 1,000 corpus terms & GeoRSCLIP L/14 & 21.0 & 49.1 & 75.2 & 75.4 & 6.2 & 22.2 & 43.9 & 47.3 \\
\emph{Trained:} Text-ITSR TFF & GeoRSCLIP L/14 & 32.0 & 58.2 & 80.4 & 76.5 & 10.1 & 26.4 & 49.2 & 49.1 \\
\rowcolor{oursblue}
\mtcs (ours) & GeoRSCLIP L/14 & \textbf{33.5} & \textbf{62.7} & \textbf{82.9} & \textbf{78.0} & \textbf{15.4} & \textbf{38.0} & \textbf{58.5} & \textbf{63.5} \\
\midrule
\emph{Segment, compare:} SegEarth-OV & CLIP B/16 & 15.3 & 47.1 & 74.4 & 69.5 & 6.9 & 26.7 & 49.1 & 49.6 \\
\emph{Segment, compare:} ClearCLIP & CLIP B/16 & 8.0 & 44.4 & 75.9 & 61.9 & 4.9 & 22.2 & 44.5 & 44.6 \\
\emph{Segment, compare:} SCLIP & CLIP B/16 & 12.7 & 46.0 & 72.6 & 66.7 & 3.8 & 20.1 & 42.4 & 44.0 \\
\emph{Segment, compare:} SAM 3 & SAM 3 & 10.7 & 39.5 & 69.9 & 60.5 & 6.5 & 23.1 & 43.7 & 45.1 \\
\emph{Detect changes:} AnyChange & SAM-H, CLIP B/16 & 16.8 & \textbf{55.8} & 76.2 & \textbf{75.3} & 8.7 & 30.3 & 52.1 & 60.1 \\
\emph{Detect changes:} DynamicEarth M-C-I & SAM-H, DINOv2-B, CLIP B/16 & 15.8 & 54.4 & 75.2 & 74.3 & \textbf{10.2} & \textbf{32.3} & \textbf{54.1} & \textbf{62.1} \\
\emph{Detect changes:} DynamicEarth I-M-C & GDINO-L, SAM 2.1-L, DINO-B & 4.0 & 31.1 & 67.7 & 49.8 & 5.4 & 21.2 & 42.5 & 47.4 \\
\rowcolor{oursblue}
\mtcs (ours) & CLIP B/16 & \textbf{18.2} & 53.1 & \textbf{76.9} & 72.6 & 9.9 & 28.9 & 51.6 & 56.0 \\
\midrule
\emph{MLLM:} pair embedding & WeMM-Emb.\ 9B & 27.2 & 54.0 & 76.1 & 69.7 & 11.4 & 28.6 & 52.4 & 51.8 \\
\rowcolor{oursblue}
\mtcs (ours) & WeMM-Emb.\ 9B & \textbf{38.5} & \textbf{65.5} & \textbf{83.1} & \textbf{82.8} & \textbf{15.3} & \textbf{38.3} & \textbf{57.2} & \textbf{64.4} \\
\midrule
\emph{MLLM:} pair reranker & Qwen3-VL-Reranker 8B & 18.4 & 45.4 & 71.7 & 63.5 & 11.2 & 31.5 & 52.2 & 54.1 \\
\emph{MLLM:} captions, text retrieval & Qwen3-VL 8B & 9.2 & 34.2 & 64.3 & 51.0 & 6.2 & 20.2 & 44.4 & 42.2 \\
\emph{MLLM:} temporal choice, pair reranker & Qwen3-VL 8B & 18.3 & 48.5 & \textbf{84.0} & 60.5 & 10.8 & 25.1 & \textbf{55.9} & 43.7 \\
\rowcolor{oursblue}
\mtcs (ours) & Qwen3-VL-Emb.\ 8B & \textbf{30.0} & \textbf{59.1} & 78.0 & \textbf{78.1} & \textbf{13.0} & \textbf{35.4} & 53.9 & \textbf{61.7} \\
\bottomrule
\end{tabular}%
\end{adjustbox}

\vspace{-12pt}
\end{table*}

\begin{newtext}
\subsection{Chance levels}
\label{sec:eval_sup_chance}
\paragraph{Spatial localization.}
A random ranking of $n$ items, $|\mathcal{G}|$ of which are in the ground truth, obtains the expected AP
\begin{equation}
\mathbb{E}[\text{AP}]=\frac{1}{n}\Big(H_n+\frac{(|\mathcal{G}|-1)(n-H_n)}{n-1}\Big),
\end{equation}
where $H_n=\sum_{k=1}^{n}1/k$; for many locations this is close to $|\mathcal{G}|/n$, the positive rate of the query. \Cref{tab:queries} lists the positive locations of each query. Rare queries thus have a low chance level, and mAP$_\text{S}$ should be compared with the random baseline rather than across datasets.

\paragraph{Temporal localization.}
For a positive location with one interval, a random ranking of its $n$ candidates obtains $H_n/n$ at $\delta=0$ (the formula above with $|\mathcal{G}|=1$). An addition or a reduction ranks the $n=T_l-1$ steps: 0.75, 0.61, 0.52, 0.37, and 0.34 for 3, 4, 5, 8, and 9 images; at $\delta=1$, where a neighboring step also matches, 1.00, 0.89, 0.80, 0.62, and 0.58 for a step at a uniformly random position. A transition ranks the $n=T_l(T_l-1)/2$ spans: 0.61, 0.41, 0.29, 0.14, and 0.12. The chance level therefore differs across sources with different sequence lengths, \eg, QFabric (4 or 5 images) and DEN (8 images), and between \dataset (3 to 8 images) and \ourdataset (9 images).

\paragraph{Spatio-temporal localization.}
A random method must also find the interval, so its chance level is below the spatial one. We estimate all chance levels empirically, as the random baseline of the tables, by averaging over 20 random scorings of the same candidates.

\subsection{Further metrics}
\label{sec:eval_sup_metrics}
\paragraph{Location-level spatio-temporal AP.}
mAP$_\text{ST}^\text{loc}$ ranks the locations by their scores, as for where, and counts a positive location as correct if its predicted interval is within $\delta$ images of one of its ground-truth intervals, averaged over $\delta\in\{0,1\}$ as for mAP$_\text{ST}$. It credits one change per location and needs no candidate scores that are comparable across locations.

\paragraph{Success rate.}
At each positive location, we take the ATE of the predicted interval to the nearest ground-truth interval. The success rate S@$\delta$ is the fraction of the positive locations of a query with $\text{ATE}\leq\delta$, averaged over queries.

\paragraph{Evidence accuracy.}
For methods that score pairs of images, the highest-scoring span of a positive location is \emph{valid evidence} if a track of the query shows $s_b$ in its first image and $s_a$ in its second, possibly with other images in between, where $\varnothing$ means that the state is absent. The evidence accuracy (EA) is the fraction of positive locations with valid evidence, averaged over queries; \Cref{tab:queries} lists the number of valid pairs per query.

\Cref{tab:metrics_sup} reports these metrics on both datasets for the methods of Table~2 of the main paper.
\end{newtext}

\FloatBarrier
\section{Dataset Details}\label{sec:dataset_sup}
\providecommand{\fcpnew}[1]{\textcolor{red}{#1}}   %
\providecommand{\prov}[1]{\textcolor{orange}{#1}}
\pgfplotsset{dsaxis/.append style={title style={anchor=south, at={(0.5,1)}, xshift=0pt}}} %

This section complements Section~4 of the main paper. \Cref{sec:dataset_sup_overview} compares the two datasets in more detail, \Cref{sec:dataset_sup_fce} describes the sources and annotation of \dataset, \Cref{sec:dataset_sup_fcp} the collection, annotation, and quality control of \ourdataset, and \Cref{sec:dataset_sup_queries} the change queries and their statistics on both datasets.

\subsection{Overview}
\label{sec:dataset_sup_overview}

\begin{figure*}[tp]
\centering
\begin{tikzpicture}
\pgfplotsset{glance/.style={dsaxis, anchor=north west, width=1.55in, height=0.95in, ymin=0}}
\begin{axis}[glance, at={(0.32in,0)}, xmode=log, xmin=1, xmax=10000, xtick={1,10,100,1000,10000},
  xticklabels={1,10,100,$10^3$,$10^4$}, ymax=72, ytick={0,25,50}, xlabel={days between consecutive images}, ylabel={\% of gaps}, title={(a)}]
  \addplot[ybar interval, fill=fcecol, draw=white, line width=0.2pt] table[x=lo, y=fce, col sep=comma] {csvs_datasets/gaps.csv};
  \addplot[ybar interval, fill=fcpcol, fill opacity=0.85, draw=none] table[x=lo, y=fcp, col sep=comma] {csvs_datasets/gaps.csv};
  \draw[black!50, densely dotted, line width=0.4pt] (axis cs:30,0) -- (axis cs:30,72);
  \node[anchor=north east, inner sep=1pt, font=\fontsize{6}{6.5}\selectfont] at (axis cs:30,72) {month};
  \draw[black!50, densely dotted, line width=0.4pt] (axis cs:365,0) -- (axis cs:365,72);
  \node[anchor=north east, inner sep=1pt, font=\fontsize{6}{6.5}\selectfont] at (axis cs:365,72) {year};
\end{axis}
\begin{axis}[glance, at={(2.62in,0)}, xmin=-0.6, xmax=3.6, xtick={0,1,2,3}, xticklabels={1,2,3,4+}, ymax=88, ytick={0,40,80},
  xlabel={intervals per positive pair}, ylabel={\% of pairs}, title={(b)}, legend style={at={(0.98,0.98)}, anchor=north east}]
  \addplot[ybar, bar width=0.34, bar shift=-0.18, fill=fcecol, draw=none] table[x=k, y=fce, col sep=comma] {csvs_datasets/intervals_per_positive.csv};
  \addplot[ybar, bar width=0.34, bar shift=0.18, fill=fcpcol, draw=none] table[x=k, y=fcp, col sep=comma] {csvs_datasets/intervals_per_positive.csv};
  \legend{\dataset, \ourdataset}
\end{axis}
\begin{axis}[glance, at={(4.92in,0)}, xmin=-0.6, xmax=4.6, xtick={0,...,4}, xticklabels={1,2,3,4,5+}, ymax=75, ytick={0,30,60},
  xlabel={state changes per changing track}, ylabel={\% of tracks}, title={(c)}]
  \addplot[ybar, bar width=0.34, bar shift=-0.18, fill=fcecol, draw=none] table[x=k, y=fce, col sep=comma] {csvs_datasets/label_changes.csv};
  \addplot[ybar, bar width=0.34, bar shift=0.18, fill=fcpcol, draw=none] table[x=k, y=fcp, col sep=comma] {csvs_datasets/label_changes.csv};
  \node[anchor=north east, align=right, inner sep=1pt, font=\fontsize{6}{7}\selectfont] at (rel axis cs:1,1)
    {back to an earlier state:\\\textcolor{fcetext}{\dataset 14\%}\\\textcolor{fcptext}{\ourdataset 32\%}};
\end{axis}
\end{tikzpicture}
\vspace{-5pt}
\caption{\textbf{Distributions of the two datasets.} (a) Days between consecutive images. (b) Intervals per positive (query, location) pair. (c) State changes per changing track; the inset gives the share of changing tracks that return to an earlier state.}
\label{fig:datasets_glance}
\vspace{-8pt}
\end{figure*}
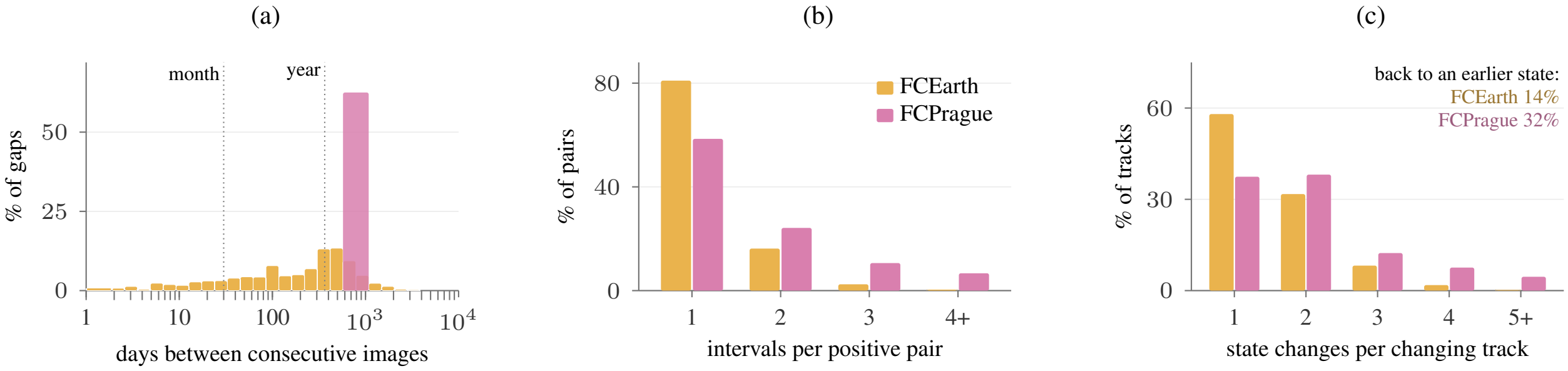

\Cref{tab:datasets_sup} extends Table~1 of the main paper, and \Cref{fig:datasets_glance} shows the distributions behind it. The two datasets differ most in time. \dataset has 3 to 8 images per location, a median of 8 months apart, while \ourdataset has nine images, two to three years apart, so its sequences have \tealnew{36 spans and 8 steps instead of 3 to 28 and 2 to 7}. Changes in \ourdataset are also denser and more recurrent: a changed location has \fcpnew{5.1} tracks instead of 2.3, a changing track changes state \fcpnew{2.0} times instead of 1.5, and \fcpnew{32\%} of the changing tracks return to an earlier state, against 14\% in \dataset.

\begin{table}[tp]
\centering
\caption{\textbf{\dataset and \ourdataset in detail.} Time between images is the median over consecutive images. Annotated tracks counts all tracks; the other statistics of tracks are over locations with at least one change of the \fcpnew{evaluated queries (32 in \dataset, 42 in \ourdataset)}.}
\label{tab:datasets_sup}
\vspace{-8pt}
\begin{adjustbox}{max width=\linewidth}
\begin{tabular}{l cc}
\toprule
& \dataset & \ourdataset \\
\midrule
Images per location & 3--8 (5.5) & 9 \\
Time between images & 8 months & 2 years \\
\tealnew{Spans (steps) per location} & \tealnew{3--28 (2--7)} & \tealnew{36 (8)} \\
Annotated tracks & 1,773 & \fcpnew{5,366} \\
Tracks per changed location (max.) & 2.3 & \fcpnew{5.1 (32)} \\
State changes per changing track & 1.5 & \fcpnew{2.0} \\
Changing tracks back to an earlier state & 14\% & \fcpnew{32\%} \\
Terms & 41 & \fcpnew{96} \\
Queries with a positive location & 32 & \fcpnew{42} \\
Intervals, of which non-consecutive & 4,768 (225) & \fcpnew{16,142 (808)} \\
\bottomrule
\end{tabular}%
\end{adjustbox}
\vspace{-12pt}
\end{table}

\begin{table*}[tp]
\centering
\caption{\textbf{Evaluation queries of \dataset \fcpnew{and \ourdataset}.} For each query $q$, we report the number of positive locations, \ie, locations with at least one interval of $q$, and their fraction of the 1,529 locations \fcpnew{(1,178 in \ourdataset)}, the positive rate, which is close to the chance level of the spatial AP (\Cref{sec:eval_sup_chance}). We also report the number of intervals, $\sum_l|\mathcal{T}_q(l)|$, and the number of valid pairs, \ie, pairs $(t_b,t_a)$ in which a track shows $s_b$ in image $t_b$ and $s_a$ in image $t_a$ (\Cref{sec:eval_sup_metrics}). \fcpnew{Upper rows of each type: queries of \dataset; below the line: the 17 queries of \ourdataset only (--: not a query of \dataset). $^{\ast}$: fewer than five positive locations in \ourdataset, so removed from its queries and not in its totals.}}
\label{tab:queries}
\vspace{-8pt}
\providecommand{\fcpnew}[1]{\textcolor{red}{#1}}   %
\providecommand{\fcpdrop}{$^{\ast}$}
\begin{adjustbox}{max width=\linewidth}
\begin{tabular}{c @{\hspace{6pt}} l @{\hspace{8pt}} r @{\hspace{8pt}} r @{\hspace{8pt}} r @{\hspace{8pt}} r @{\hspace{14pt}} r @{\hspace{8pt}} r @{\hspace{8pt}} r @{\hspace{8pt}} r}
\toprule
& & \multicolumn{4}{c}{\dataset} & \multicolumn{4}{c}{\fcpnew{\ourdataset}} \\
\cmidrule(lr){3-6} \cmidrule(l){7-10}
& \textbf{Query} & \textbf{Positive} & \textbf{Positive} & \textbf{Intervals} & \textbf{Valid} & \fcpnew{\textbf{Positive}} & \fcpnew{\textbf{Positive}} & \fcpnew{\textbf{Intervals}} & \fcpnew{\textbf{Valid}} \\
& & \textbf{locations} & \textbf{rate (\%)} & & \textbf{pairs} & \fcpnew{\textbf{locations}} & \fcpnew{\textbf{rate (\%)}} & & \fcpnew{\textbf{pairs}} \\
\midrule

\multirow{22}{*}{\rotatebox{90}{\textsc{Addition}}} &
\textcolor{appleorange}{new building added} & 440 & 28.8 & 553 & 2,947 & \fcpnew{662} & \fcpnew{56.2} & \fcpnew{1,155} & \fcpnew{11,198} \\
& \textcolor{appleorange}{new vegetation appeared} & 248 & 16.2 & 308 & 1,157 & \fcpnew{684} & \fcpnew{58.1} & \fcpnew{1,299} & \fcpnew{9,211} \\
& \textcolor{appleorange}{new construction site added} & 227 & 14.8 & 264 & 892 & \fcpnew{709} & \fcpnew{60.2} & \fcpnew{1,338} & \fcpnew{7,412} \\
& \textcolor{appleorange}{new road added} & 223 & 14.6 & 233 & 1,290 & \fcpnew{277} & \fcpnew{23.5} & \fcpnew{411} & \fcpnew{4,348} \\
& \textcolor{appleorange}{new parking lot added} & 91 & 6.0 & 97 & 580 & \fcpnew{281} & \fcpnew{23.9} & \fcpnew{385} & \fcpnew{4,539} \\
& \textcolor{appleorange}{water appeared} & 80 & 5.2 & 99 & 419 & \fcpnew{102} & \fcpnew{8.7} & \fcpnew{141} & \fcpnew{1,489} \\
& \textcolor{appleorange}{new sport facility added} & 60 & 3.9 & 64 & 349 & \fcpnew{164} & \fcpnew{13.9} & \fcpnew{197} & \fcpnew{2,295} \\
& \textcolor{appleorange}{new football field added} & 37 & 2.4 & 39 & 222 & \fcpnew{45} & \fcpnew{3.8} & \fcpnew{46} & \fcpnew{525} \\
& \textcolor{appleorange}{snow appeared} & 33 & 2.2 & 39 & 130 & \fcpnew{0\fcpdrop} & \fcpnew{0.0} & \fcpnew{0} & \fcpnew{0} \\
& \textcolor{appleorange}{new swimming pool added} & 30 & 2.0 & 35 & 182 & \fcpnew{66} & \fcpnew{5.6} & \fcpnew{97} & \fcpnew{1,154} \\
& \textcolor{appleorange}{new solar farm added} & 26 & 1.7 & 30 & 160 & \fcpnew{34} & \fcpnew{2.9} & \fcpnew{38} & \fcpnew{425} \\
& \textcolor{appleorange}{new wastewater treatment facility added} & 21 & 1.4 & 24 & 137 & \fcpnew{1\fcpdrop} & \fcpnew{0.1} & \fcpnew{1} & \fcpnew{20} \\
& \textcolor{appleorange}{new race track added} & 15 & 1.0 & 18 & 119 & \fcpnew{3\fcpdrop} & \fcpnew{0.3} & \fcpnew{3} & \fcpnew{36} \\
& \textcolor{appleorange}{new toll booth added} & 2 & 0.1 & 2 & 10 & \fcpnew{0\fcpdrop} & \fcpnew{0.0} & \fcpnew{0} & \fcpnew{0} \\
\cmidrule{2-10}
& \fcpnew{\textcolor{appleorange}{new park or landscaped green area added}} & -- & -- & -- & -- & \fcpnew{121} & \fcpnew{10.3} & \fcpnew{140} & \fcpnew{1,901} \\
& \fcpnew{\textcolor{appleorange}{new footpath or pavement added}} & -- & -- & -- & -- & \fcpnew{94} & \fcpnew{8.0} & \fcpnew{114} & \fcpnew{1,480} \\
& \fcpnew{\textcolor{appleorange}{new forest appeared}} & -- & -- & -- & -- & \fcpnew{50} & \fcpnew{4.2} & \fcpnew{61} & \fcpnew{591} \\
& \fcpnew{\textcolor{appleorange}{new railway or tram track added}} & -- & -- & -- & -- & \fcpnew{48} & \fcpnew{4.1} & \fcpnew{60} & \fcpnew{495} \\
& \fcpnew{\textcolor{appleorange}{new playground added}} & -- & -- & -- & -- & \fcpnew{40} & \fcpnew{3.4} & \fcpnew{42} & \fcpnew{591} \\
& \fcpnew{\textcolor{appleorange}{solar panels added on a roof}} & -- & -- & -- & -- & \fcpnew{29} & \fcpnew{2.5} & \fcpnew{33} & \fcpnew{377} \\
& \fcpnew{\textcolor{appleorange}{new pier or pontoon dock added}} & -- & -- & -- & -- & \fcpnew{20} & \fcpnew{1.7} & \fcpnew{29} & \fcpnew{302} \\
& \fcpnew{\textcolor{appleorange}{new bridge added}} & -- & -- & -- & -- & \fcpnew{17} & \fcpnew{1.4} & \fcpnew{17} & \fcpnew{163} \\
\midrule

\multirow{13}{*}{\rotatebox{90}{\textsc{Reduction}}} &
\textcolor{applepurple}{bare soil was reduced} & 564 & 36.9 & 806 & 3,284 & \fcpnew{858} & \fcpnew{72.8} & \fcpnew{2,005} & \fcpnew{11,358} \\
& \textcolor{applepurple}{vegetation was reduced} & 427 & 27.9 & 542 & 2,498 & \fcpnew{867} & \fcpnew{73.6} & \fcpnew{1,921} & \fcpnew{15,257} \\
& \textcolor{applepurple}{building was reduced} & 162 & 10.6 & 192 & 851 & \fcpnew{501} & \fcpnew{42.5} & \fcpnew{805} & \fcpnew{7,257} \\
& \textcolor{applepurple}{forest area was reduced} & 67 & 4.4 & 76 & 412 & \fcpnew{129} & \fcpnew{11.0} & \fcpnew{191} & \fcpnew{1,942} \\
& \textcolor{applepurple}{water was reduced (drained)} & 58 & 3.8 & 77 & 289 & \fcpnew{64} & \fcpnew{5.4} & \fcpnew{84} & \fcpnew{757} \\
& \textcolor{applepurple}{road was reduced} & 42 & 2.7 & 42 & 187 & \fcpnew{149} & \fcpnew{12.6} & \fcpnew{183} & \fcpnew{1,590} \\
& \textcolor{applepurple}{parking lot was reduced} & 39 & 2.6 & 47 & 291 & \fcpnew{163} & \fcpnew{13.8} & \fcpnew{192} & \fcpnew{2,060} \\
& \textcolor{applepurple}{snow was reduced} & 35 & 2.3 & 45 & 166 & \fcpnew{0\fcpdrop} & \fcpnew{0.0} & \fcpnew{0} & \fcpnew{0} \\
& \textcolor{applepurple}{football field was reduced} & 7 & 0.5 & 7 & 29 & \fcpnew{14} & \fcpnew{1.2} & \fcpnew{14} & \fcpnew{122} \\
& \textcolor{applepurple}{baseball field was reduced} & 5 & 0.3 & 5 & 32 & \fcpnew{0\fcpdrop} & \fcpnew{0.0} & \fcpnew{0} & \fcpnew{0} \\
& \textcolor{applepurple}{swimming pool was reduced} & 3 & 0.2 & 3 & 9 & \fcpnew{20} & \fcpnew{1.7} & \fcpnew{29} & \fcpnew{240} \\
\cmidrule{2-10}
& \fcpnew{\textcolor{applepurple}{railway or tram track removed}} & -- & -- & -- & -- & \fcpnew{59} & \fcpnew{5.0} & \fcpnew{76} & \fcpnew{855} \\
& \fcpnew{\textcolor{applepurple}{industrial area removed}} & -- & -- & -- & -- & \fcpnew{50} & \fcpnew{4.2} & \fcpnew{67} & \fcpnew{777} \\
\midrule

\multirow{14}{*}{\rotatebox{90}{\textsc{Transition}}} &
\textcolor{appleblue}{transition from vegetation to cleared land} & 287 & 18.8 & 349 & 1,132 & \fcpnew{694} & \fcpnew{58.9} & \fcpnew{1,299} & \fcpnew{6,076} \\
& \textcolor{appleblue}{transition from vegetation to building} & 216 & 14.1 & 260 & 1,019 & \fcpnew{457} & \fcpnew{38.8} & \fcpnew{715} & \fcpnew{6,412} \\
& \textcolor{appleblue}{the area changed from construction site to building} & 200 & 13.1 & 225 & 853 & \fcpnew{460} & \fcpnew{39.0} & \fcpnew{697} & \fcpnew{3,596} \\
& \textcolor{appleblue}{the area changed from vegetation to construction site} & 133 & 8.7 & 157 & 486 & \fcpnew{479} & \fcpnew{40.7} & \fcpnew{741} & \fcpnew{3,476} \\
& \textcolor{appleblue}{transition from vegetation to road} & 113 & 7.4 & 120 & 503 & \fcpnew{199} & \fcpnew{16.9} & \fcpnew{285} & \fcpnew{2,583} \\
& \textcolor{appleblue}{the area changed from parking lot to solar farm} & 5 & 0.3 & 7 & 45 & \fcpnew{2\fcpdrop} & \fcpnew{0.2} & \fcpnew{2} & \fcpnew{12} \\
& \textcolor{appleblue}{transition from brown to blue court} & 3 & 0.2 & 3 & 14 & \fcpnew{9} & \fcpnew{0.8} & \fcpnew{9} & \fcpnew{108} \\
\cmidrule{2-10}
& \fcpnew{\textcolor{appleblue}{transition from building to construction site}} & -- & -- & -- & -- & \fcpnew{384} & \fcpnew{32.6} & \fcpnew{569} & \fcpnew{3,275} \\
& \fcpnew{\textcolor{appleblue}{transition from vegetation to parking lot}} & -- & -- & -- & -- & \fcpnew{158} & \fcpnew{13.4} & \fcpnew{190} & \fcpnew{1,846} \\
& \fcpnew{\textcolor{appleblue}{transition from construction site to parking lot}} & -- & -- & -- & -- & \fcpnew{128} & \fcpnew{10.9} & \fcpnew{145} & \fcpnew{808} \\
& \fcpnew{\textcolor{appleblue}{transition from parking lot to construction site}} & -- & -- & -- & -- & \fcpnew{90} & \fcpnew{7.6} & \fcpnew{103} & \fcpnew{491} \\
& \fcpnew{\textcolor{appleblue}{transition from construction site to park}} & -- & -- & -- & -- & \fcpnew{80} & \fcpnew{6.8} & \fcpnew{92} & \fcpnew{506} \\
& \fcpnew{\textcolor{appleblue}{transition from road to construction site}} & -- & -- & -- & -- & \fcpnew{67} & \fcpnew{5.7} & \fcpnew{79} & \fcpnew{356} \\
& \fcpnew{\textcolor{appleblue}{transition from industrial area to construction site}} & -- & -- & -- & -- & \fcpnew{36} & \fcpnew{3.1} & \fcpnew{48} & \fcpnew{352} \\
\midrule
& \textbf{All evaluated queries} (\dataset: 32, \fcpnew{\ourdataset: 42}) & 3,899 & 8.0 & 4,768 & 20,694 & \fcpnew{9,558} & \fcpnew{19.3} & \fcpnew{16,142} & \fcpnew{120,596} \\
\bottomrule
\end{tabular}%
\end{adjustbox}
\vspace{-12pt}
\end{table*}

\subsection{\dataset}
\label{sec:dataset_sup_fce}

\paragraph{Sources.}
\Cref{tab:fce_sources} summarizes the three sources. fMoW~\cite{christie2018functional} provides time series of functional sites and QFabric~\cite{verma2021qfabric} multi-temporal images of urban areas with 4 or 5 dates; we take both from the TEOChatlas~\cite{irvin2024teochat} release. \fcpnew{The QFabric locations are courtesy of its authors; 42 of its 468 sequences have no recorded location and are not shown in Figure~3a of the main paper.} DynamicEarthNet (DEN)~\cite{toker2022dynamicearthnet} provides monthly Planet Fusion images of 75 areas over 2018--2019; we keep one image every three months, \ie, 8 images per location. The sources differ in sensor, resolution, image size, sequence length, and revisit time, from days in fMoW to more than a year in QFabric.

\begin{table}[tp]
\centering
\caption{\textbf{Sources of \dataset.} Time between images is the median over consecutive images.}
\label{tab:fce_sources}
\vspace{-8pt}
\begin{adjustbox}{max width=\linewidth}
\begin{tabular}{l ccc}
\toprule
& fMoW & QFabric & DEN \\
\midrule
Sensor & WorldView-2/3 & WorldView-2/3 & Planet Fusion \\
Resolution (m/pixel) & 0.3--1.5 & 0.3--0.7 & 3 \\
Image size (pixels) & $512^2$ & $256^2$ & $512^2$ \\
Locations & 1,032 & 468 & 29 \\
Locations with a change & 327 & 411 & 28 \\
Images per location & 3--8 (5.7) & 4--5 (5.0) & 8 \\
Years & 2002--2017 & 2012--2020 & 2018--2019 \\
Time between images & 4 months & 15 months & 3 months \\
Positive (query, location) pairs & 1,534 & 2,249 & 116 \\
Intervals & 1,883 & 2,708 & 177 \\
\bottomrule
\end{tabular}%
\end{adjustbox}
\vspace{-12pt}
\end{table}

\paragraph{Selection and annotation.}
Two of the authors selected the sequences of all three sources by visual inspection. One of the authors annotated all of them with the protocol of Section~4 of the main paper: a track for every region that changes, with a box and a state in every image. The 1,773 tracks use 41 terms, most often \emph{bare soil}, \emph{building}, \emph{vegetation}, \emph{construction site}, and \emph{road}.

\subsection{\ourdataset}
\label{sec:dataset_sup_fcp}

\paragraph{Imagery.}
\v{C}\'{U}ZK, the Czech Office for Surveying, Mapping and Cadastre,\footnote{\fcpnew{Images of Prague in this document: Archival Orthophoto of the Czech Republic, 2004--2023 \copyright{} \v{C}\'{U}ZK.}} publishes its archive of national orthophotos through a web map service. The country is flown in two halves in alternate years, so a location is imaged every two to three years; Prague lies in the western half, flown in 2004, 2007, 2010, 2013, 2015, 2017, 2019, 2021, and 2023. The native resolution is 0.5\,m until 2008 and 0.25\,m afterwards; we request every year at 0.5\,m per pixel, so that all images share one resolution. We cut the country into tiles of 256\,m in the national coordinate system (S-JTSK, EPSG:5514) and request every year with the bounds of the tile, which gives $512\times512$ images that are aligned to the pixel across years. \fcpnew{\v{C}\'{U}ZK permits publishing and redistributing excerpts of its archival orthophotos (2002--2023), also in scientific articles and without a written agreement, provided that the source and the year of each image are credited, \eg, ``Map base: Archival Orthophoto of the Czech Republic, 2023 \copyright{} \v{C}\'{U}ZK''; current orthophotos are under CC~BY~4.0. We release the images of \ourdataset with this credit and the year of each image.}

\paragraph{Locations.}
\ourdataset contains every tile whose center lies within 5\,km of the center of Prague, 1,178 tiles covering 77\,km$^2$ of the city: the historic center, dense residential districts, industrial areas, parks, and the river (Figure~3b of the main paper). For annotation, the tiles are ordered by greedy farthest-point sampling, which spreads the first few hundred over the whole area, and split into batches of 50.

\begin{figure*}[tp]
\centering
\input{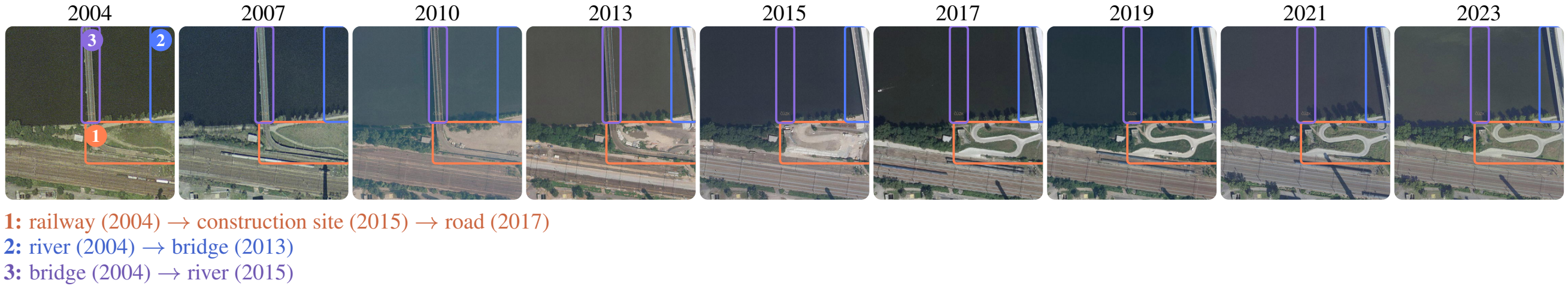} %
\vspace{-5pt}
\caption{\textbf{A location of \ourdataset} with its nine flights and annotated tracks. Each box is a track, and each line below the images gives its states and the flights at which they change.}
\label{fig:fcp_examples}
\vspace{-8pt}
\end{figure*}

\paragraph{Examples.}
Figure~4 of the main paper shows one location of \ourdataset with two of its tracks, and \Cref{fig:fcp_examples} another. Changes overlap in space and time: a location often contains several regions that change at different flights, and a region can change several times, \eg, from vegetation to a construction site and then to a building.

\paragraph{Annotation tool.}
The annotators work in a web tool that shows the nine images of a location side by side, with their dates and a magnifier. A track is a row of states, painted image by image from a palette of 48 terms in eight categories (vegetation, bare and cleared ground, water, built-up, transport, works and plant, sport and leisure, seasonal), and a box drawn on any image and shared by all of them. A missing term can be added together with its category. The work is saved as it progresses.

\paragraph{Annotators and training.}
The main annotator of \ourdataset is an annotation expert, a full-time employee of our institution who has worked on many annotation projects; two of the authors annotated the remaining batches. The annotator was trained for a few days. Training followed a guideline document with detailed rules and illustrated examples and ended with six training locations, for which the tool shows where the labels differ from a reference annotation. The guidelines ask annotators to label every image of a track, including the long stretches without change, since a change can only be found between two labeled images. Every region that changes independently gets its own track. Annotators label what is visible rather than what is known, treat seasonal change as change, and label cleared ground with machinery or foundations as a construction site, neither bare soil nor building. Between two plausible terms, they choose the one that covers more of the region and keep that choice, and they reuse existing terms before adding new ones.

\paragraph{Quality control.}
Every batch went through quality control before entering the ground truth. Automatic checks verify that the annotations carry a checksum of the images they were made on, which must match the released images, and that every term, including those added by the annotators, is assigned to its semantic groups. The tracks of every location are then reviewed on a visualization of the batch, and corrections are requested before the batch is closed. Beyond catching errors, this review kept the level of detail and the use of the vocabulary consistent across annotators. Locations without any change are left without tracks. Duplicate terms are merged when the ground truth is built, \eg, \emph{estate} into \emph{property}, while the stored annotations remain exactly as the annotators saved them.

\begin{figure*}[tp]
\centering
\begin{tikzpicture}
\pgfplotsset{vocab/.style={dsaxis, anchor=north west, width=1.85in, height=1.95in, xbar, bar shift=0pt, bar width=0.62,
  xmin=0, ymin=-0.6, ymax=17.6, ytick={0,...,17}, axis lines*=left, xmajorgrids, ymajorgrids=false,
  yticklabel style={font=\scriptsize}, xlabel={tracks with the term}, title style={text depth=0.25ex}}}
\begin{axis}[vocab, at={(1.25in,0)}, xmax=1050, xtick={0,500,1000}, title style={xshift=-0.59in}, title={\textcolor{fcetext}{\dataset: 41 terms}},   %
  yticklabels from table={csvs_datasets/vocab_fce.csv}{term}, table/col sep=comma]
  \addplot[fill=fcecol, draw=none] table[x=tracks, y=i, col sep=comma] {csvs_datasets/vocab_fce.csv};
\end{axis}
\begin{axis}[vocab, at={(4.55in,0)}, xmax=1700, xtick={0,500,1000,1500}, title style={xshift=-0.52in}, title={\textcolor{fcptext}{\ourdataset: 96 terms}},
  yticklabels from table={csvs_datasets/vocab_fcp.csv}{term}, table/col sep=comma]
  \addplot[fill=applepink!55, draw=none, restrict expr to domain={\thisrow{added}}{0:0}] table[x=tracks, y=i, col sep=comma] {csvs_datasets/vocab_fcp.csv};
  \addplot[fill=fcptext, draw=none, restrict expr to domain={\thisrow{added}}{1:1}] table[x=tracks, y=i, col sep=comma] {csvs_datasets/vocab_fcp.csv};
  \node[anchor=south east, inner sep=1pt, font=\scriptsize, text=fcptext, align=right] at (rel axis cs:1,0.02)
    {dark: added by\\the annotators (55)};
\end{axis}
\end{tikzpicture} %
\vspace{-6pt}
\caption{\textbf{Vocabularies.} The 18 most frequent terms of each dataset, counted as tracks that use them. In \ourdataset, dark bars mark terms added by the annotators to the initial palette.}
\label{fig:label_vocab}
\vspace{-8pt}
\end{figure*}
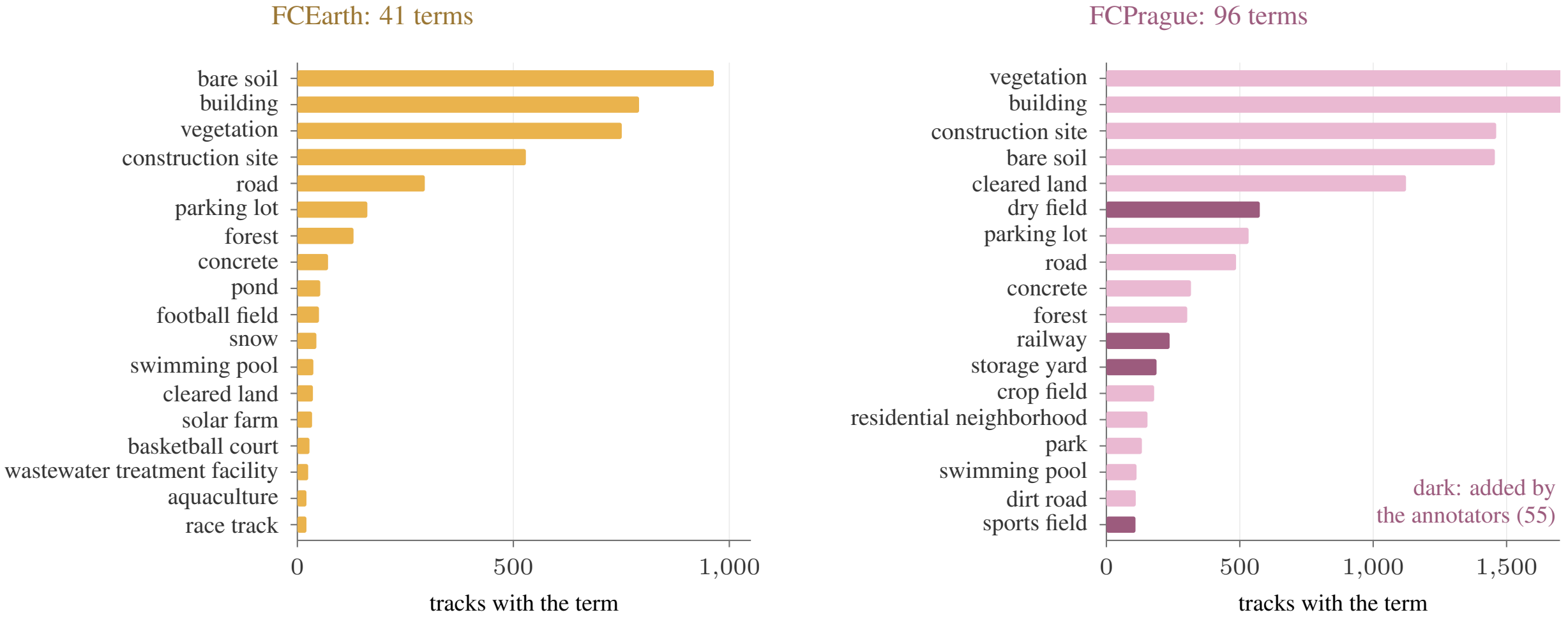

\paragraph{Statistics.}
Of the \fcpnew{1,178} tiles, \fcpnew{88\%} contain a change of the \fcpnew{42} queries. The most frequent changes between consecutive images are vegetation $\leftrightarrow$ bare soil, vegetation $\leftrightarrow$ dry field, construction site $\rightarrow$ building, vegetation $\rightarrow$ construction site, \fcpnew{vegetation $\rightarrow$ building,} and vegetation $\rightarrow$ cleared land. The annotators used \fcpnew{96} terms, \fcpnew{55} of them added to the initial palette, \eg, \emph{dry field}, \emph{railway}, \emph{sports field}, and \emph{storage yard} (\Cref{fig:label_vocab}).

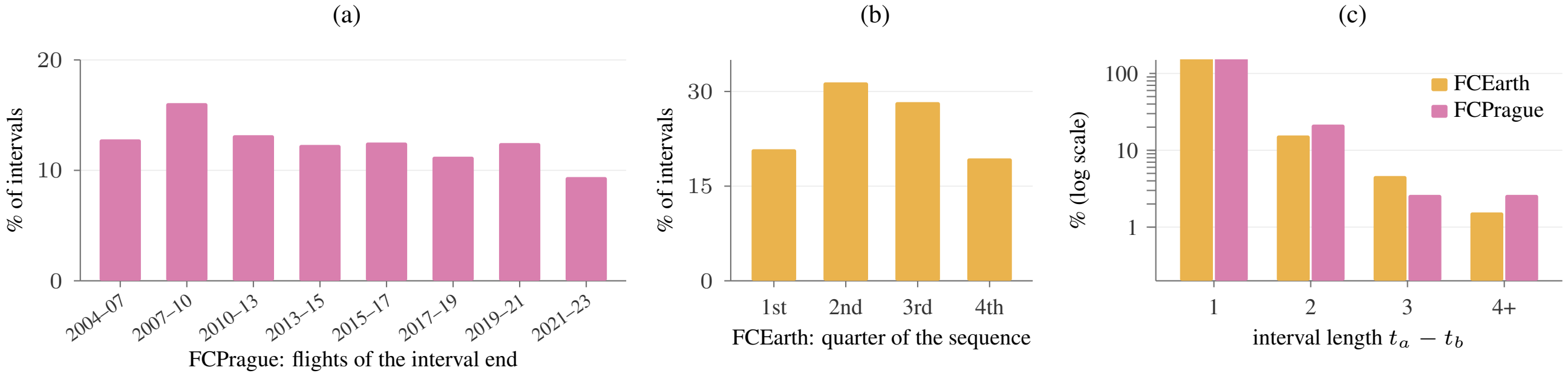
\begin{figure*}[tp]
\centering
\begin{tikzpicture}
\pgfplotsset{pos/.style={dsaxis, anchor=north west, height=0.95in, ymin=0}}
\begin{axis}[pos, at={(0.32in,0)}, width=2.35in, xmin=0.4, xmax=8.6, xtick={1,...,8}, ymax=20, ytick={0,10,20},
  xticklabels from table={csvs_datasets/pos_fcp_end.csv}{label}, table/col sep=comma,
  xticklabel style={font=\fontsize{6}{7}\selectfont, rotate=35, anchor=north east, inner sep=1pt},
  xlabel={\ourdataset: flights of the interval end}, ylabel={\% of intervals}, title={(a)}]
  \addplot[dsbar, fill=fcpcol, bar width=0.62] table[x=t, y=pct, col sep=comma] {csvs_datasets/pos_fcp_end.csv};
\end{axis}
\begin{axis}[pos, at={(3.12in,0)}, width=1.3in, xmin=-0.6, xmax=3.6, xtick={0,...,3},
  xticklabels from table={csvs_datasets/pos_fce_quarter.csv}{label}, table/col sep=comma, ymax=35, ytick={0,15,30},
  xlabel={\dataset: quarter of the sequence}, ylabel={\% of intervals}, title={(b)}]
  \addplot[dsbar, fill=fcecol, bar width=0.62] table[x=i, y=pct, col sep=comma] {csvs_datasets/pos_fce_quarter.csv};
\end{axis}
\begin{axis}[pos, at={(4.95in,0)}, width=1.75in, ymode=log, ymin=0.2, ymax=150, ytick={1,10,100}, yticklabels={1,10,100},
  xmin=-0.6, xmax=3.6, xtick={0,...,3}, xticklabels={1,2,3,4+}, xlabel={interval length $t_a-t_b$}, ylabel={\% (log scale)},
  title={(c)}, legend style={at={(0.98,0.98)}, anchor=north east}, log origin=infty]
  \addplot[ybar, bar width=0.34, bar shift=-0.18, fill=fcecol, draw=none] table[x=k, y=fce, col sep=comma] {csvs_datasets/interval_length.csv};
  \addplot[ybar, bar width=0.34, bar shift=0.18, fill=fcpcol, draw=none] table[x=k, y=fcp, col sep=comma] {csvs_datasets/interval_length.csv};
  \legend{\dataset, \ourdataset}
\end{axis}
\end{tikzpicture}
\vspace{-6pt}
\caption{\textbf{Where the intervals fall.} (a) \ourdataset: flights of the interval end $t_a$. (b) \dataset: quarter of the sequence in which the interval ends. (c) Interval length $t_a-t_b$ (log scale).}
\label{fig:interval_positions}
\vspace{-8pt}
\end{figure*}

\paragraph{Limitations.}
Fields photographed at different stages of the growing season alternate between vegetation, bare soil, and dry field. Such changes are real at the time of the flights and we keep them, but they make the vegetation and bare-soil queries frequent and repetitive in \ourdataset. All locations come from one city and one sensor; \dataset complements them in this respect.

\subsection{Change queries}
\label{sec:dataset_sup_queries}

The 32 queries cover three change types, 14 additions, 11 reductions, and 7 transitions, and four themes: urban (\eg, buildings and parking lots), natural (\eg, vegetation, water, and snow), recreational (\eg, sports facilities and swimming pools), and energy and infrastructure (\eg, solar farms and wastewater treatment). \fcpnew{Each term of the vocabulary belongs to one or more groups, \eg, \emph{forest}, \emph{field}, and \emph{garden} to \emph{vegetation}, and a query names one group, or two for a transition.} \fcpnew{\ourdataset has 42 queries: the queries of \dataset with at least five positive locations in \ourdataset, and 17 for changes common in a city, \eg, new railway, footpath, park, and rooftop solar panels, or building to construction site.} \Cref{tab:queries} lists, for every query, its positive locations, positive rate, intervals, and valid pairs on \dataset \fcpnew{and \ourdataset}. \fcpnew{From \ourdataset, we removed the queries of \dataset with fewer than five positive locations there, whose AP would rest on too few locations; they hardly occur in a city, \eg, snow or toll booths (marked in \Cref{tab:queries}).}

\paragraph{Temporal distribution of the intervals.}
\Cref{fig:interval_positions} shows where the intervals fall in the sequences and how long they are. They cover the whole extent of the sequences, so a method cannot rely on a fixed position, \eg, the first or the last pair, and most intervals are consecutive pairs, with longer ones from intermediate states.

\section{\mtcs Details}\label{sec:method_sup}
\begin{newtext}
This section complements Section~5 of the main paper: \Cref{tab:changescan_settings} lists every setting of \mtcs, \Cref{sec:steps_sup} writes the steps out, \Cref{sec:twostep_sup} shows why a transition takes two steps, \Cref{sec:window_sup} details the spatial grid and the study behind it, \Cref{sec:grid_boxes_sup} tests the grid against the boxes of \ourdataset, and \Cref{sec:query_sup} explains why a query takes under a second.
\end{newtext}

\begin{table}[tp]
\centering
\caption{\tealnew{\textbf{Settings of \mtcs}, the same for all VLMs and both datasets.}}
\label{tab:changescan_settings}
\vspace{-8pt}
\begin{adjustbox}{max width=\linewidth}
\begin{tabularx}{\suptabunscale\linewidth}{@{}l>{\raggedright\arraybackslash}X@{}}
\toprule
State embedding & mean over 10 remote-sensing prompt templates, \eg, ``an aerial photo of a $\{\cdot\}$''; each state is its nearest term in the corpus below, the state itself for most states \\
Centering & mean embedding of 1,000 remote-sensing terms \\
Positive part & $[x]_+=\max(x,0)$ \\
Score & $S=c^{1-\lambda}p^{\lambda}$ with $\lambda=0.5$; for a transition, $c$ weighs the fall of $s_b$ and the rise of $s_a$ equally ($\mu=0.5$) \\
\tealnew{Where} & \tealnew{every span; a location scores its best span} \\
\tealnew{When} & \tealnew{every step; a transition pairs a fall at step $t$ with a rise at step $t'\geq t$} \\
Step windows & additions: $B=\{t-1\}$, $A=\{t,t+1\}$, $P=\{t,\ldots,t+2\}$; reductions: $B=\{t-3,\ldots,t-1\}$, $A=\{t\}$, $P=\{t-3,\ldots,t-1\}$ \\
Step weights & $w(d)=e^{-0.7\,d}$ \\
\tealnew{Spatial grid} & \tealnew{$3\times3$ grid of non-overlapping cells; the best cell votes with the full image, $\hat S=\frac12 z(S_0)+\frac12 z(\max_r S_r)$, $z$ over the candidates of the query} \\
\bottomrule
\end{tabularx}
\end{adjustbox}
\vspace{-12pt}
\end{table}

\subsection{\tealnew{Steps}}
\label{sec:steps_sup}
\tealnew{For when, \mtcs scores the steps between consecutive images.} A step $t\in\{2,\ldots,T_l\}$ goes from image $x^{t-1}$ to image $x^{t}$. Around it, \tealnew{\mtcs} uses three windows $J$ of Equation~(6) of the main paper: a set $B$ of images before the step, a set $A$ of images from the step on, and a set $P$ of images where the present state should be visible, all clipped at the ends of the sequence. Images closer to the step weigh more, $w(d)=e^{-\gamma d}$ with $\gamma=0.7$.

\paragraph{Additions.}
The change at step $t$ is the weighted rise of the curve of $s_a$ across the step, and the presence is its weighted level after the step:
\begin{align}
c(t)&=\big[\langle\rho_{s_a}\rangle_{A}-\langle\rho_{s_a}\rangle_{B}\big]_+,\\
p(t)&=\big[\langle\rho_{s_a}\rangle_{P}\big]_+,
\end{align}
with $B=\{t-1\}$, $A=\{t,t+1\}$, and $P=\{t,t+1,t+2\}$. As for a span in the main paper, the step score is $S(t)=\sqrt{c(t)\,p(t)}$, and the candidate interval of step $t$ is $(t-1,t)$.

\paragraph{Reductions.}
A reduction mirrors an addition with the fall of the curve of $s_b$, $\langle\rho_{s_b}\rangle_{B}-\langle\rho_{s_b}\rangle_{A}$, and its presence before the step: $B=\{t-3,t-2,t-1\}$, $A=\{t\}$, and $P=\{t-3,t-2,t-1\}$. In both cases, the window on the side of the absent state is a single image, the one next to the step, so the step is anchored where the state appears or disappears.

\paragraph{Transitions.}
Let $S_b(t)$ be the score of the fall of $\rho_{s_b}$ at step $t$, by the reduction rule, and $S_a(t')$ the score of the rise of $\rho_{s_a}$ at step $t'$, by the addition rule. Every pair of steps $t\le t'$ gives the candidate interval $(t-1,t')$ with score $\frac{1}{2}\big(S_b(t)+S_a(t')\big)$, which covers all spans, 36 for nine images. The best candidate is the predicted interval. \tealnew{\Cref{tab:windows_sup} varies the windows, the weights, and $\gamma$.}

\subsection{Two steps for a transition}
\label{sec:twostep_sup}
A transition does not always happen between two consecutive images: the region may pass through an intermediate state, \eg, vegetation is cleared into a construction site before a building appears (Figure~5 of the main paper). Its interval then spans several steps. This holds for 20.1\% of the transition intervals of \dataset and 16.3\% of those of \ourdataset.

\tealnew{\mtcs} handles such intervals by design: for a transition, it finds the step where $\rho_{s_b}$ falls and the same or a later step where $\rho_{s_a}$ rises, so its interval can span any number of steps (Figure~5 of the main paper). A simpler, one-step variant would score a transition at single steps only, with the fall and the rise at the same step. None of its candidates spans more than one step, so it cannot output the interval of a change through an intermediate state at all.

\begin{table}[tp]
\centering
\caption{\tealnew{\textbf{Two steps or one for a transition}, with the grid: transition intervals whose predicted interval is exact ($=$) or within one image ($\pm1$), in \%, for intervals through an intermediate state (several steps) and for intervals of a single step; mAP$_\text{T}$ and mAP$_\text{ST}$ over all queries.}}
\label{tab:twostep_sup}
\vspace{-8pt}
\begin{adjustbox}{max width=\linewidth}
\begin{tabular}{lcccccc}
\toprule
& \multicolumn{2}{c}{Several steps} & \multicolumn{2}{c}{Single step} & & \\
\cmidrule(lr){2-3}\cmidrule(lr){4-5}
& $=$ & $\pm1$ & $=$ & $\pm1$ & mAP$_\text{T}$ & mAP$_\text{ST}$ \\
\midrule
\multicolumn{7}{l}{\textit{\dataset, GeoRSCLIP ViT-L/14}} \\
One-step variant & 0.0 & 57.8 & 60.2 & 81.7 & 84.1 & 34.5 \\
\rowcolor{oursblue}
\mtcs & 26.7 & 72.0 & 35.0 & 59.6 & 82.2 & 32.0 \\
\multicolumn{7}{l}{\textit{\dataset, MetaCLIP-2B ViT-L/14}} \\
One-step variant & 0.0 & 58.2 & 59.0 & 80.2 & 84.6 & 40.3 \\
\rowcolor{oursblue}
\mtcs & 28.4 & 76.4 & 35.4 & 62.5 & 83.0 & 38.4 \\
\midrule
\multicolumn{7}{l}{\textit{\ourdataset, GeoRSCLIP ViT-L/14}} \\
One-step variant & 0.0 & 30.7 & 30.8 & 49.5 & 65.1 & 18.8 \\
\rowcolor{oursblue}
\mtcs & 12.6 & 37.7 & 15.2 & 32.4 & 60.3 & 15.8 \\
\multicolumn{7}{l}{\textit{\ourdataset, MetaCLIP-2B ViT-L/14}} \\
One-step variant & 0.0 & 30.4 & 28.7 & 48.3 & 62.9 & 16.3 \\
\rowcolor{oursblue}
\mtcs & 10.3 & 33.7 & 10.9 & 25.7 & 56.1 & 13.3 \\
\bottomrule
\end{tabular}
\end{adjustbox}

\vspace{-12pt}
\end{table}

\begin{newtext}
\Cref{tab:twostep_sup} measures this. On intervals through an intermediate state, \mtcs localizes 26.7\% (\dataset) and 12.6\% (\ourdataset) exactly and 72.0\% and 37.7\% within one image with GeoRSCLIP, while the one-step variant localizes none of them exactly. On single-step intervals the one-step variant is more precise, since it requires both states to change at the same step; as single steps are most intervals, it scores 1.6 to 6.8 higher in mAP$_\text{T}$ and 1.9 to 3.0 in mAP$_\text{ST}$. It does so by giving up part of the task: it can never output the 20.1\% and 16.3\% of transition intervals that pass through an intermediate state. We therefore keep two steps, which cover every interval of the task.
\end{newtext}

\begin{newtext}
\subsection{Spatial grid}
\label{sec:window_sup}
\paragraph{Cells.}
Every image of a location is cut into the same $3\times3$ grid of non-overlapping cells, \eg, $171\times171$ pixels of a $512\times512$ image of \ourdataset, so that a cell shows the same ground at every time. Each cell is embedded as an image: the encoder resizes it as it resizes a full image. The full image and its nine cells give ten views of every image, all embedded once at Index time.

\paragraph{Vote.}
Both scans score every candidate on every view, with the same curves and rules. For each query, $z$ standardizes the scores of the full images, and separately the best-cell scores $\max_r S_r$, over the candidates of all locations: $z(x)=(x-\bar x)/\sigma_x$. The vote $\hat S=\frac12 z(S_0)+\frac12 z(\max_r S_r)$ then ranks the candidates and, through the best span, the locations. For a transition, the step scores are averaged into the scores of its spans before the vote.

\paragraph{Design.}
The grid is one rule for all VLMs and both datasets: a $3\times3$ grid, the best cell, and an equal vote with the full image (\Cref{tab:window_design_sup}). The best grid is $2\times2$ on \dataset and $5\times5$ on \ourdataset. Neither view suffices: the best cell is 7.8 mAP$_\text{S}$ better than the full image on \ourdataset and 15.7 worse on \dataset. Their maximum keeps the gain on \ourdataset but loses 5.4 mAP$_\text{S}$ on \dataset; the vote keeps most of both. Averaging several cells is worse on both datasets, and voting with the best cells of three grids gains 3.3 mAP$_\text{S}$ on \ourdataset but loses 11.1 on \dataset.
\end{newtext}

\begin{table}[tp]
\centering
\caption{\tealnew{\textbf{Spatial grid design} with GeoRSCLIP ViT-L/14: the full image, the best cell, the maximum of the full image and the best cell, and votes of the full image with the best cell of grids of $2\times2$ to $9\times9$, with the mean of the best $k$ cells of the $3\times3$ grid, or with the best cells of several grids. The default (shaded) is the same for all 18 VLMs and both datasets; best of each column in bold.}}
\label{tab:window_design_sup}
\vspace{-8pt}
\begin{adjustbox}{max width=\linewidth}
\begin{tabular}{l ccc ccc}
\toprule
& \multicolumn{3}{c}{\dataset, mAP} & \multicolumn{3}{c}{\ourdataset, mAP} \\
\cmidrule(lr){2-4}\cmidrule(l){5-7}
& S & T & ST & S & T & ST \\
\midrule
full image only & 52.0 & 81.2 & \textbf{33.7} & 35.1 & 53.7 & 11.5 \\
best cell only ($3{\times}3$) & 36.3 & 78.5 & 18.8 & 42.9 & 62.8 & \textbf{18.4} \\
max.\ of full image and best cell ($3{\times}3$) & 46.6 & 82.0 & 28.1 & 43.0 & 62.8 & \textbf{18.4} \\
\midrule
vote, best cell of $2{\times}2$ & \textbf{53.8} & 81.7 & 33.5 & 39.4 & 58.4 & 15.0 \\
\rowcolor{oursblue}
vote, best cell of $3{\times}3$ & 51.3 & \textbf{82.2} & 32.0 & 40.6 & 60.3 & 15.8 \\
vote, best cell of $5{\times}5$ & 47.8 & 81.8 & 28.5 & 41.1 & 61.2 & 16.1 \\
vote, best cell of $9{\times}9$ & 45.1 & 80.5 & 26.6 & 39.4 & 58.6 & 14.7 \\
\midrule
vote, mean of best 5 cells ($3{\times}3$) & 49.2 & 80.7 & 29.3 & 38.1 & 58.4 & 13.3 \\
vote, mean of all cells ($3{\times}3$) & 46.8 & 80.6 & 27.3 & 36.8 & 57.7 & 12.6 \\
\midrule
vote, best cells of $3{\times}3$, $5{\times}5$, $9{\times}9$ & 40.2 & 80.1 & 22.3 & \textbf{43.9} & \textbf{63.5} & \textbf{18.4} \\
\bottomrule
\end{tabular}%
\end{adjustbox}

\vspace{-8pt}
\end{table}

\subsection{Does the grid look at the change?}
\label{sec:grid_boxes_sup}
The grid helps most on \ourdataset (Section~6 of the main paper). Every track of \ourdataset has a box around the region that changes, drawn once for all nine images. Neither \mtcs nor the evaluation uses the boxes, so they can test the grid: is the top-scored cell the cell of the change, and does the gain come from there?

\paragraph{Setup.}
For every ground-truth interval of the 42 queries, 16,142 in total, we take the boxes of the tracks that change in this interval. The boxes are small: the median box covers 2.0\% of the image, and 92\% of the boxes have a smaller area than a cell of the $3\times3$ grid. We score the nine cells at the ground-truth interval, with the span score for where and the step score for when, and call the top-scored one the best cell.

\begin{table}[tp]
\centering
\setlength{\tabcolsep}{4pt}
\caption{\textbf{The best cell is on the change.} Ground-truth intervals of \ourdataset (\%) whose top-scored cell of the $3\times3$ grid overlaps a box of the change, or holds the center of one, against a random cell and the best fixed cell. AUC: cells that overlap a box against the other cells, ranked by their score; 0.5 is chance. Number of intervals in parentheses.}
\label{tab:grid_pointing_sup}
\vspace{-8pt}

\begin{adjustbox}{max width=\linewidth}
\begin{tabular}{@{}l ccc ccc c@{}}
\toprule
& \multicolumn{3}{c}{Overlaps a box} & \multicolumn{3}{c}{Holds a box center} & \\
\cmidrule(lr){2-4}\cmidrule(lr){5-7}
Best cell & ours & random & fixed & ours & random & fixed & AUC \\
\midrule
\multicolumn{8}{@{}l}{\textit{GeoRSCLIP ViT-L/14}} \\
\quad spans (where) & 54.0 & 25.4 & 30.2 & 41.5 & 14.0 & 15.8 & 0.69 \\
\quad steps (when) & 54.9 & 25.4 & 30.2 & 42.2 & 14.0 & 15.8 & 0.70 \\
\multicolumn{8}{@{}l}{\textit{WeMM-Emb.\ 9B}} \\
\quad spans (where) & 53.0 & 25.4 & 30.2 & 41.3 & 14.0 & 15.8 & 0.69 \\
\quad steps (when) & 53.9 & 25.4 & 30.2 & 42.2 & 14.0 & 15.8 & 0.69 \\
\midrule
\multicolumn{8}{@{}l}{\textit{GeoRSCLIP ViT-L/14, steps, by box area (share of the tile)}} \\
\quad below $1/9$ (13{,}833) & 49.7 & 20.8 & 22.6 & 40.1 & 12.8 & 15.2 & 0.69 \\
\quad $1/9$ to $1/3$ (1{,}964) & 83.6 & 47.9 & 71.7 & 56.4 & 19.5 & 23.6 & 0.74 \\
\quad $1/3$ or more (345) & 98.6 & 83.8 & 100.0 & 49.6 & 27.5 & 58.6 & 0.79 \\
\multicolumn{8}{@{}l}{\textit{GeoRSCLIP ViT-L/14, steps, by change type}} \\
\quad additions (5{,}603) & 54.6 & 25.2 & 30.0 & 42.8 & 13.9 & 15.8 & 0.70 \\
\quad reductions (5{,}567) & 49.7 & 26.8 & 31.6 & 36.9 & 14.8 & 16.8 & 0.66 \\
\quad transitions (4{,}972) & 61.0 & 24.1 & 28.8 & 47.7 & 13.1 & 15.2 & 0.75 \\
\bottomrule
\end{tabular}
\end{adjustbox}

\vspace{-12pt}
\end{table}

\begin{figure}[tp]
\centering
\input{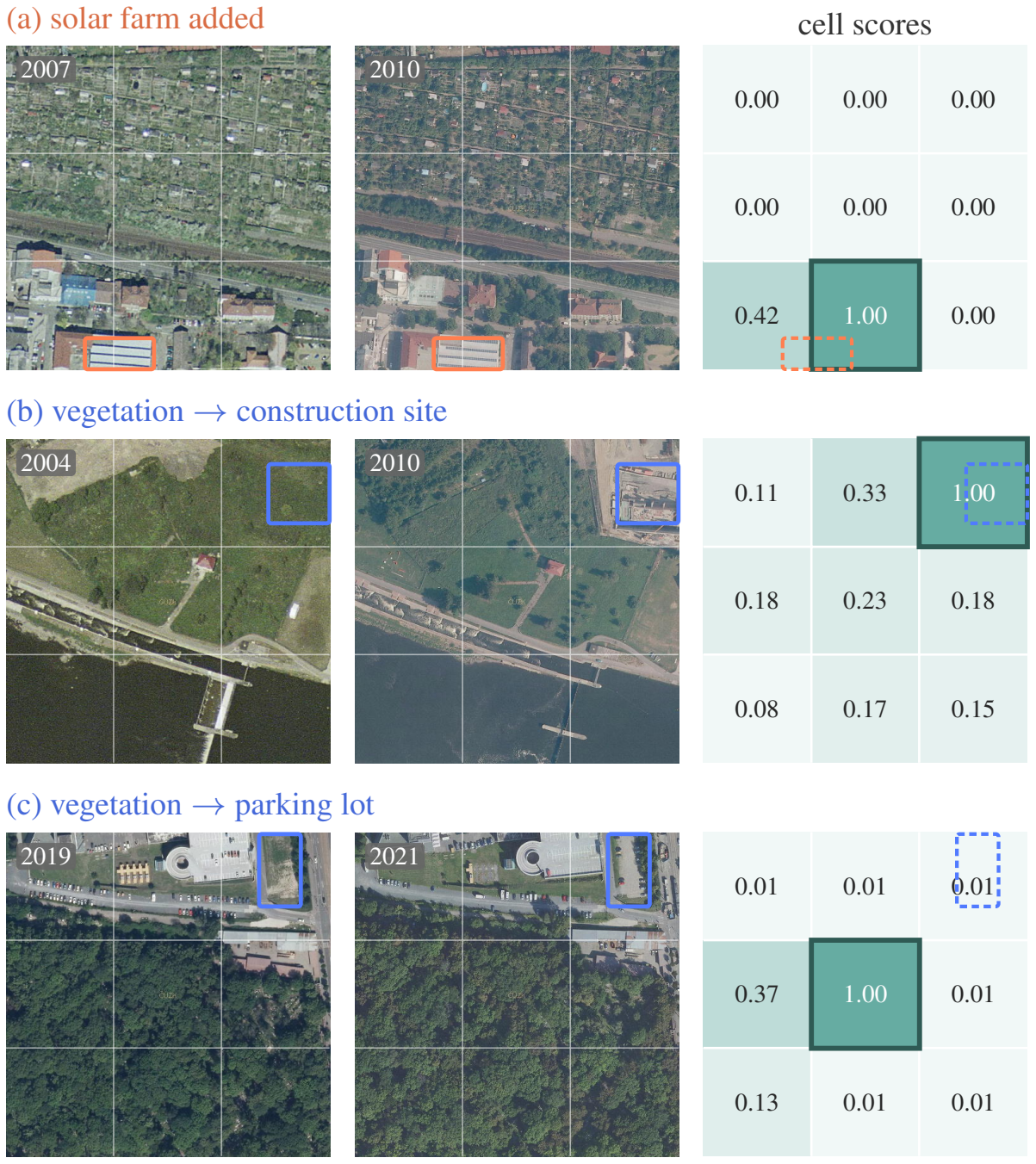}
\vspace{-4pt}
\caption{\textbf{Cell scores of three intervals of \ourdataset}, with GeoRSCLIP: the two images of the ground-truth interval, the box of the change, and the step score of each cell relative to the best cell (outlined). In (a) and (b) the best cell holds the box, and the grid moves the location from rank 1,150 to 130 and from 1,112 to 109 of 1,178 for where. In (c) the best cell misses a new parking lot, and the location falls from rank 131 to 763. Map base: Archival Orthophoto of the Czech Republic, 2004, 2007, 2010, 2019, 2021 \copyright{} \v{C}\'{U}ZK.}
\label{fig:grid_examples_sup}
\vspace{-8pt}
\end{figure}

\paragraph{The best cell is on the change.}
With GeoRSCLIP, the best cell overlaps a box of the change for 54.9\% of the intervals, against 25.4\% for a random cell and 30.2\% for the cell that overlaps boxes most often (\Cref{tab:grid_pointing_sup}). It holds the center of a box for 42.2\%, three times as often as a random cell. WeMM-Emb.\ 9B behaves alike (53.9\% and 42.2\%). This holds for each of the 42 queries, and for every box size and change type. The cell follows the change and not the scene: at steps of the same location that are more than one image away from any change of the query, the best cell overlaps the same boxes for only 29.8\%, close to chance. \Cref{fig:grid_examples_sup} shows two intervals where the best cell is on the box and one where it is not.

\begin{table}[tp]
\centering
\setlength{\tabcolsep}{4pt}
\caption{\textbf{The gain of the grid comes from the cells on the change}: mAP on \ourdataset when the vote uses a subset of the nine cells. $^\dagger$Diagnostics that choose the cells with the ground-truth boxes, not methods. Positive locations keep only the cells that overlap a box of the query, or only the other cells, and random cells of the same number control for the size of the subset; negative locations keep all nine cells (top) or as many random cells as the positive ones (bottom). Random cells: mean of three seeds.}
\label{tab:grid_oracle_sup}
\vspace{-8pt}

\begin{adjustbox}{max width=\linewidth}
\begin{tabular}{@{}l ccc ccc@{}}
\toprule
& \multicolumn{3}{c}{GeoRSCLIP ViT-L/14} & \multicolumn{3}{c}{WeMM-Emb.\ 9B} \\
\cmidrule(lr){2-4}\cmidrule(l){5-7}
The full image votes with & S & T & ST & S & T & ST \\
\midrule
full image only & 35.1 & 53.7 & 11.5 & 35.9 & 54.8 & 12.5 \\
\rowcolor{oursblue}
\mtcs: best of the nine cells & 40.6 & 60.3 & 15.8 & 40.4 & 60.3 & 15.9 \\
\midrule
\multicolumn{7}{@{}l}{\textit{Positive locations: fewer cells$^\dagger$}} \\
\quad cells on a box (3.1 on average) & 37.1 & 63.2 & 15.1 & 36.9 & 62.7 & 15.1 \\
\quad as many random cells & 29.9 & 56.0 & 10.9 & 29.0 & 56.1 & 10.8 \\
\quad cells off the boxes (6.2) & 28.2 & 53.0 & 8.1 & 27.6 & 52.9 & 8.0 \\
\quad as many random cells & 36.8 & 59.2 & 13.4 & 36.4 & 58.9 & 13.2 \\
\midrule
\multicolumn{7}{@{}l}{\textit{Negative locations: as many random cells$^\dagger$}} \\
\quad positives: cells on a box & 46.6 & 63.4 & 19.4 & 47.7 & 62.9 & 20.4 \\
\quad positives: cells off the boxes & 30.2 & 53.1 & 8.7 & 29.8 & 52.9 & 8.7 \\
\midrule
\multicolumn{7}{@{}l}{\textit{No spatial selection}} \\
\quad best of eight flips and rotations & 35.4 & 54.0 & 11.8 & -- & -- & -- \\
\bottomrule
\end{tabular}
\end{adjustbox}

\vspace{-12pt}
\end{table}

\paragraph{The gain comes from these cells.}
For where, a positive location gains from the grid when its best cell is on a box. With the full image, 33.3\% of the negative locations rank above such a location, and 24.7\% with the vote. When the best cell misses the boxes, the share only falls from 40.9\% to 38.8\%. Over the 42 queries, the gain of the grid in AP follows how often the best cell is on a box (Spearman $\rho=0.64$ for where and $0.78$ for when; $0.35$ and $0.33$ with WeMM-Emb.\ 9B).
\Cref{tab:grid_oracle_sup} tests this directly. As a diagnostic, not a method, we let the ground-truth boxes decide which of the nine cells a positive location may use in the vote: only the cells that overlap a box of the query, 3.1 on average, or only the other 6.2. Each subset is compared with as many random cells, which separates where the cells are from how many there are. With the cells on a box, GeoRSCLIP reaches 37.1 mAP$_\text{S}$, against 29.9 with as many random cells; with the cells off the boxes, it reaches 28.2, against 36.8 with as many random cells and 35.1 for the full image alone. Fewer cells, however, mean fewer chances of a high score, so a positive location with a subset is at a disadvantage against the negative locations, which keep all nine. When the negative locations get as many random cells, this disadvantage disappears: the cells on a box reach 46.6 mAP$_\text{S}$ and 19.4 mAP$_\text{ST}$, above \mtcs (40.6 and 15.8), and the cells off the boxes 30.2 and 8.7, below the full image (35.1 and 11.5). When needs no such control, since it ranks the intervals within one location: the cells on a box are better than all nine (63.2 against 60.3 mAP$_\text{T}$), and the cells off the boxes do no better than the full image (53.0 against 53.7). WeMM-Emb.\ 9B gives the same picture.
A stronger test-time augmentation does not explain the gain either: the best of eight flips and rotations of the full image, which has as many views but no spatial selection, reaches 35.4 mAP$_\text{S}$, against 35.1 for the full image and 40.6 for the nine cells.

\paragraph{Changes far smaller than a cell gain little.}
We split the positive locations of each query by the area of their boxes and evaluate each part against all negative locations. The grid adds 5.2 mAP$_\text{S}$ when the boxes cover between $1/81$ and $1/9$ of the image, and 6.9 when they cover up to $1/3$, but only 0.4 when they cover less than $1/81$, \ie, less than a ninth of a cell. For these changes, the best cell overlaps a box for 34.2\% of the intervals, against 55.2\% for the next size. The grid finds changes of about the size of a cell. Smaller ones are diluted within the cell as they are within the image.

\begin{newtext}
\subsection{Query time}
\label{sec:query_sup}
A query of \mtcs is a few tensor operations over the Index, which holds the normalized embeddings of all views of all images. The curves of all views of all locations are one matrix product per state; the weighted means of the steps (Equation~(6) of the main paper) are linear in the curve, so they are one matrix product per sequence length; the spans and steps of all views are scored at once; and the vote and the three rankings follow. On one GPU (one GCD of an AMD MI250X), with GeoRSCLIP ViT-L/14, a query takes 10.5\,ms on \dataset and 9.0\,ms on \ourdataset with the grid, and 10.1 and 8.7\,ms on full images (medians over the queries; the slowest takes 118\,ms), of which 8.0\,ms embed the text. With an MLLM embedder, encoding the text dominates the query: 0.2\,s for WeMM-Emb.\ 9B and 0.09\,s for Qwen3-VL-Emb.\ 8B. The grid costs ten encoder passes per image, once, at Index time.
\end{newtext}

\FloatBarrier
\section{Baseline Details}\label{sec:baselines_sup}
\begin{newtext}
This section complements Section~6 of the main paper. \Cref{sec:baselines_setup_sup} describes how every baseline is run and scored, \Cref{sec:baselines_fair_sup} what the comparison controls, \Cref{sec:baselines_cost_sup} how costs are timed, \Cref{sec:baselines_variants_sup} gives every variant of each family, and \Cref{sec:baselines_prompts_sup} the prompts and settings. All numbers follow the protocol of the main paper: where from all spans, when and both from the steps of an addition or a reduction and the spans of a transition, all on \dataset unless stated.

\subsection{Setup}
\label{sec:baselines_setup_sup}
All baselines run with their authors' code and default settings, see the same images, and get the same queries with the same names of their states. None is tuned on \dataset or \ourdataset, and only Text-ITSR is trained. They were made for other tasks, so each needs a rule that scores a candidate from its outputs. We took the most direct rule we found and fixed it before any evaluation.
\end{newtext}

\begin{newtext}
\paragraph{Change-point detection.}
The detectors run on the full-image curves of \mtcs and score the steps with their own statistic; for a transition, they detect a fall of $\rho_{s_b}$ and a rise of $\rho_{s_a}$ separately and score every ordered pair of steps by the mean of the two, as \mtcs does. CUSUM~\cite{page1954continuous} accumulates one-sided deviations from the mean of the curve, $C_t=\max(0,\,C_{t-1}+\rho_s(t)-\bar\rho_s-\kappa)$ for a rise (and the mirror image for a fall), where $\bar\rho_s$ is the mean of the curve and the slack $\kappa$ is 0.1 of its standard deviation, and scores step $t$ by $C_{t-1}$ times the difference between the means of the curve after and before the step. BOCPD~\cite{adams2007bayesian} models the curve with a Student-$t$ predictive distribution and a constant hazard of expected run length $\max(3,\lfloor T_l/2\rfloor)$, and scores a step by its posterior change-point probability. Linear segmentation~\cite{truong2020selective} fits two segments to the curve, constant (default) or linear, at every breakpoint and scores a step by the reduction of the residual sum of squares.

\end{newtext}

\begin{table*}[tp]
\centering
\caption{\tealnew{\textbf{Change-point detection} on \dataset, on the full-image curves of \mtcs with three VLMs, against \mtcs on the same VLM. Linear segmentation: piecewise-constant (default) or two-piece linear fit. Best of each VLM in bold.}}
\label{tab:cpd_sup}
\vspace{-8pt}
\begin{adjustbox}{max width=\linewidth}
\begin{tabular}{l ccc ccc ccc}
\toprule
& \multicolumn{3}{c}{GeoRSCLIP ViT-L/14} & \multicolumn{3}{c}{SkyCLIP ViT-L/14} & \multicolumn{3}{c}{MetaCLIP-2B ViT-L/14} \\
\cmidrule(lr){2-4}\cmidrule(lr){5-7}\cmidrule(l){8-10}
& mAP$_\text{S}$ & mAP$_\text{T}$ & mAP$_\text{ST}$ & mAP$_\text{S}$ & mAP$_\text{T}$ & mAP$_\text{ST}$ & mAP$_\text{S}$ & mAP$_\text{T}$ & mAP$_\text{ST}$ \\
\midrule
CUSUM & 35.0 & 58.7 & 8.9 & 33.2 & 59.0 & 8.3 & 32.8 & 56.9 & 8.2 \\
BOCPD & 5.0 & 64.1 & 1.3 & 5.2 & 63.9 & 1.4 & 5.2 & 63.2 & 1.4 \\
linear segmentation, constant (default) & 11.4 & 77.9 & 6.7 & 10.5 & 76.2 & 5.9 & 11.1 & 77.8 & 6.4 \\
linear segmentation, linear & 7.7 & 73.6 & 3.4 & 7.6 & 72.5 & 3.3 & 7.6 & 72.2 & 3.3 \\
\rowcolor{oursblue}
\mtcs (ours) & \textbf{51.3} & \textbf{82.2} & \textbf{32.0} & \textbf{55.6} & \textbf{81.1} & \textbf{36.4} & \textbf{56.9} & \textbf{83.0} & \textbf{38.4} \\
\bottomrule
\end{tabular}%
\end{adjustbox}

\vspace{-7pt}
\end{table*}

\paragraph{Post-classification comparison.}
As in post-classification comparison~\cite{singh1989digital}, each image is classified zero-shot over a set of classes, either the states of the queries (19 on \dataset, 22 on \ourdataset) or the 1,000 terms of our corpus, by a softmax of its cosine similarities scaled by 100, as in CLIP. A candidate is scored by how the labels of the queried states change between its two images: $P_a(s)(1-P_b(s))$ for an addition of $s$, $P_b(s)(1-P_a(s))$ for a reduction, and $P_b(s_b)P_a(s_a)$ for a transition, where $P_b$ and $P_a$ are the label probabilities of the images before and after; with top-1 labels, only the candidates whose most likely labels change as the query says are kept.

\begin{table*}[tp]
\centering
\caption{\tealnew{\textbf{Post-classification comparison} on \dataset: each image is classified zero-shot, with its top-1 label or its label probabilities, over the 19 states of the queries or the 1,000 terms of our corpus, against \mtcs on the same VLM. Best of each VLM in bold.}}
\label{tab:pcc_sup}
\vspace{-8pt}
\begin{adjustbox}{max width=\linewidth}
\begin{tabular}{l ccc ccc ccc}
\toprule
& \multicolumn{3}{c}{GeoRSCLIP ViT-L/14} & \multicolumn{3}{c}{WeMM-Emb.\ 9B} & \multicolumn{3}{c}{Qwen3-VL-Emb.\ 8B} \\
\cmidrule(lr){2-4}\cmidrule(lr){5-7}\cmidrule(l){8-10}
& mAP$_\text{S}$ & mAP$_\text{T}$ & mAP$_\text{ST}$ & mAP$_\text{S}$ & mAP$_\text{T}$ & mAP$_\text{ST}$ & mAP$_\text{S}$ & mAP$_\text{T}$ & mAP$_\text{ST}$ \\
\midrule
top-1 label, query states & 38.2 & 71.6 & 23.3 & 39.5 & 71.7 & 23.2 & 32.7 & 70.5 & 19.0 \\
probabilities, query states & 46.7 & 79.4 & 27.9 & 45.5 & 76.3 & 26.4 & 37.5 & 73.9 & 20.9 \\
probabilities, 1,000 corpus terms & 38.6 & 75.6 & 18.3 & 42.3 & 73.7 & 21.3 & 37.1 & 72.0 & 18.6 \\
\rowcolor{oursblue}
\mtcs (ours) & \textbf{51.3} & \textbf{82.2} & \textbf{32.0} & \textbf{56.3} & \textbf{83.3} & \textbf{36.3} & \textbf{49.0} & \textbf{79.7} & \textbf{29.3} \\
\bottomrule
\end{tabular}%
\end{adjustbox}

\vspace{-12pt}
\end{table*}

\begin{newtext}

\paragraph{Trained methods.}
Text-ITSR~\cite{hoxha2025self} trains a head on a frozen VLM to match image pairs with change captions: concatenation, difference, or early fusion of the two image embeddings, or its transformer fusion (TFF), the variant of Table~2 of the main paper. We train it on the change-captioning sets LEVIR-CC~\cite{liu2022remote}, SECOND-CC~\cite{karaca2025robust}, and DUBAI-CCD~\cite{hoxha2022change}, and on pairs with annotated events from the training splits of QFabric~\cite{verma2021qfabric} and fMoW~\cite{christie2018functional}, for 20 epochs with AdamW (learning rate $10^{-4}$, weight decay $5\cdot10^{-4}$, batch size 256, cosine schedule), on frozen GeoRSCLIP ViT-L/14 or CLIP ViT-L/14, and evaluate it after the last epoch; training takes 1.5 to 4 hours on one GPU.

\end{newtext}

\begin{table}[tp]
\centering
\caption{\tealnew{\textbf{Trained methods} on \dataset: Text-ITSR with four fusions on frozen GeoRSCLIP ViT-L/14 and TFF on CLIP ViT-L/14, trained for 20 epochs and evaluated after the last, against the training-free \mtcs on the same VLM. TFF trains 82.1M parameters in 3.9 GPU-hours, the other fusions about 1M in under 3. Best of each VLM in bold.}}
\label{tab:trained_sup}
\vspace{-8pt}
\begin{adjustbox}{max width=\linewidth}
\begin{tabular}{l ccc}
\toprule
Method & mAP$_\text{S}$ & mAP$_\text{T}$ & mAP$_\text{ST}$ \\
\midrule
\multicolumn{4}{l}{\textit{GeoRSCLIP ViT-L/14}} \\
Text-ITSR, concatenation & 46.4 & 76.5 & 26.0 \\
Text-ITSR, difference & 38.2 & 77.4 & 23.0 \\
Text-ITSR, early fusion & 32.0 & 69.1 & 11.6 \\
Text-ITSR, TFF & \textbf{52.0} & 79.3 & 31.8 \\
\rowcolor{oursblue}
\mtcs (ours) & 51.3 & \textbf{82.2} & \textbf{32.0} \\
\midrule
\multicolumn{4}{l}{\textit{CLIP ViT-L/14}} \\
Text-ITSR, TFF & \textbf{48.9} & \textbf{78.5} & \textbf{28.9} \\
\rowcolor{oursblue}
\mtcs (ours) & 42.6 & 77.7 & 24.6 \\
\bottomrule
\end{tabular}
\end{adjustbox}

\vspace{-12pt}
\end{table}

\paragraph{Open-vocabulary segmentation and change detection.}
Four segmenters label every image: SegEarth-OV~\cite{li2025segearth}, ClearCLIP~\cite{lan2024clearclip}, and SCLIP~\cite{wang2024sclip}, built on CLIP ViT-B/16, assign every pixel the most likely of the states of the query and \emph{background}, the word of their own configurations, with no probability threshold, as by default. SAM~3~\cite{carion2026sam3} returns the masks of each state, prompted with its name. A candidate $(t_b,t_a)$ is scored by the gain in area of $s_a$ for an addition, the loss in area of $s_b$ for a reduction, and the fraction of the pixels labeled $s_b$ at $t_b$ and $s_a$ at $t_a$ for a transition. Three change detectors find the regions that change between two images and name them with the same vocabulary: AnyChange~\cite{zheng2024segment}, whose class-agnostic change masks we name with SegEarth-OV, as DynamicEarth does, and the two pipelines of DynamicEarth~\cite{dynamicearth2025}, mask--compare--identify (M-C-I: SAM~\cite{kirillov2023segment}, DINOv2~\cite{oquab2024dinov2}, SegEarth-OV) and identify--mask--compare (I-M-C: Grounding DINO~\cite{liu2024grounding}, SAM~2.1~\cite{ravi2025sam2}, DINO~\cite{caron2021emerging}). A candidate is scored by the area of the change masks whose name goes from background to $s_a$, from $s_b$ to background, or from $s_b$ to $s_a$, as the query says. None of these methods localizes a change in time, and the change detectors give no direction, so these rules are ours. Every image is processed once and its outputs are reused by all candidates. A few operations of the official code do not build on our AMD GPUs; we replaced them with the same computation in PyTorch and checked on real image pairs that the change detectors give the outputs of the official code.

\begin{table*}[tp]
\centering
\caption{\tealnew{\textbf{Open-vocabulary segmentation and change detection} on \dataset: the states of each query, or one joint vocabulary of all 19 states (one joint prompt for I-M-C), against \mtcs on CLIP ViT-B/16, the CLIP of the first three segmenters and of the naming step of the change detectors. Best of each group in bold.}}
\label{tab:ovcd_sup}
\vspace{-8pt}
\begin{adjustbox}{max width=\linewidth}
\begin{tabular}{l l ccc}
\toprule
Method & Model & mAP$_\text{S}$ & mAP$_\text{T}$ & mAP$_\text{ST}$ \\
\midrule
\emph{Segment, compare:} SegEarth-OV~\cite{li2025segearth} & CLIP B/16, SimFeatUp & 30.7 & 74.0 & 15.5 \\
\emph{Segment, compare:} SegEarth-OV, joint vocabulary & CLIP B/16, SimFeatUp & 27.2 & 71.8 & 13.3 \\
\emph{Segment, compare:} ClearCLIP~\cite{lan2024clearclip} & CLIP B/16 & 17.4 & 73.5 & 8.2 \\
\emph{Segment, compare:} ClearCLIP, joint vocabulary & CLIP B/16 & 20.1 & 68.9 & 9.3 \\
\emph{Segment, compare:} SCLIP~\cite{wang2024sclip} & CLIP B/16 & 22.6 & 72.8 & 12.4 \\
\emph{Segment, compare:} SCLIP, joint vocabulary & CLIP B/16 & 27.5 & 73.4 & 14.5 \\
\emph{Detect changes:} AnyChange~\cite{zheng2024segment} & SAM-H, CLIP B/16 & 32.5 & \textbf{77.8} & 16.6 \\
\emph{Detect changes:} DynamicEarth M-C-I~\cite{dynamicearth2025} & SAM-H, DINOv2-B, CLIP B/16 & 31.6 & 77.2 & 16.2 \\
\rowcolor{oursblue}
\mtcs (ours) & CLIP B/16 & \textbf{35.9} & 77.2 & \textbf{17.9} \\
\midrule
\multicolumn{5}{l}{\textit{Methods with other models}} \\
\emph{Segment, compare:} SAM 3~\cite{carion2026sam3} & SAM 3 & \textbf{25.1} & 69.5 & \textbf{10.9} \\
\emph{Detect changes:} DynamicEarth I-M-C~\cite{dynamicearth2025} & GDINO-L, SAM 2.1-L, DINO-B & 12.3 & 65.8 & 4.6 \\
\emph{Detect changes:} DynamicEarth I-M-C, joint prompt & GDINO-L, SAM 2.1-L, DINO-B & 12.2 & \textbf{70.9} & 5.6 \\
\bottomrule
\end{tabular}%
\end{adjustbox}

\vspace{-12pt}
\end{table*}

\paragraph{MLLMs used directly.}
Pair embedders (Qwen3-VL-Emb.~\cite{li2026qwen3vlembedding} and WeMM-Emb.~\cite{zhou2026wemm}) embed the two images of a pair as one input and score the pair by its similarity to the query, embedded with one wording or as the mean of five paraphrases. Pair rerankers (Qwen3-VL-Reranker, 2B and 8B) are asked whether a pair shows the query and score it by the probability of \emph{yes}. Captioners describe the change between the two images of every pair zero-shot, and the captions are ranked by their similarity to the query with the text encoder of GeoRSCLIP ViT-L/14. \tealnew{Generative MLLMs, TEOChat~\cite{irvin2024teochat}, Qwen3-VL 8B~\cite{bai2025qwen3vl}, and InternVL3 8B~\cite{zhu2025internvl3}, choose the interval of a location among listed options, all its spans for where and its steps (spans for a transition) for when; each option is scored by the probability of its label, and the location by the reranker score of its chosen span.}

\begin{table*}[tp]
\centering
\caption{\tealnew{\textbf{MLLM baselines} on \dataset, grouped by model with \mtcs on the same embedder last: pair embeddings with one query wording or the mean of five paraphrases; pair rerankers; captions by Qwen3-VL 8B (all captioners in \Cref{tab:captions_sup}); temporal choice by a generative MLLM, with the location scored by an 8B or 2B reranker; and \mtcs. Best of each group in bold.}}
\label{tab:mllm_sup}
\vspace{-8pt}
\begin{adjustbox}{max width=\linewidth}
\begin{tabular}{l l ccc}
\toprule
Method & Model & mAP$_\text{S}$ & mAP$_\text{T}$ & mAP$_\text{ST}$ \\
\midrule
\emph{Pair embedding:} one wording & Qwen3-VL-Emb.\ 2B & 34.5 & 68.8 & 12.3 \\
\emph{Pair embedding:} five paraphrases & Qwen3-VL-Emb.\ 2B & 36.8 & 69.7 & 13.8 \\
\emph{Pair reranker} & Qwen3-VL-Reranker 2B & 39.0 & 68.6 & 14.3 \\
\rowcolor{oursblue}
\mtcs (ours) & Qwen3-VL-Emb.\ 2B & \textbf{50.6} & \textbf{82.0} & \textbf{30.7} \\
\midrule
\emph{Pair embedding:} one wording & Qwen3-VL-Emb.\ 8B & 32.0 & 70.3 & 12.9 \\
\emph{Pair embedding:} five paraphrases & Qwen3-VL-Emb.\ 8B & 34.1 & 70.6 & 13.9 \\
\emph{Pair reranker} & Qwen3-VL-Reranker 8B & 36.1 & 73.1 & 18.0 \\
\emph{Captions:} five paraphrases & Qwen3-VL 8B & 29.8 & 66.9 & 10.7 \\
\emph{Temporal choice:} 8B reranker & Qwen3-VL 8B & 31.5 & 78.0 & 10.0 \\
\emph{Temporal choice:} 2B reranker & Qwen3-VL 8B & 34.3 & 78.0 & 10.0 \\
\rowcolor{oursblue}
\mtcs (ours) & Qwen3-VL-Emb.\ 8B & \textbf{49.0} & \textbf{79.7} & \textbf{29.3} \\
\midrule
\emph{Pair embedding:} one wording & WeMM-Emb.\ 2B & 35.1 & 67.2 & 12.7 \\
\emph{Pair embedding:} five paraphrases & WeMM-Emb.\ 2B & 37.2 & 67.5 & 13.8 \\
\rowcolor{oursblue}
\mtcs (ours) & WeMM-Emb.\ 2B & \textbf{55.0} & \textbf{81.3} & \textbf{34.9} \\
\midrule
\emph{Pair embedding:} one wording & WeMM-Emb.\ 9B & 43.0 & 74.0 & 20.5 \\
\emph{Pair embedding:} five paraphrases & WeMM-Emb.\ 9B & 47.5 & 76.9 & 25.5 \\
\rowcolor{oursblue}
\mtcs (ours) & WeMM-Emb.\ 9B & \textbf{56.3} & \textbf{83.3} & \textbf{36.3} \\
\midrule
\multicolumn{5}{l}{\textit{MLLMs without an embedding model for \mtcs}} \\
\emph{Temporal choice:} 8B reranker & TEOChat~\cite{irvin2024teochat} & 25.1 & 60.7 & 3.1 \\
\emph{Temporal choice:} 2B reranker & TEOChat & 27.5 & 60.7 & 3.1 \\
\emph{Temporal choice:} 8B reranker & InternVL3 8B~\cite{zhu2025internvl3} & 32.1 & \textbf{75.2} & \textbf{7.7} \\
\emph{Temporal choice:} 2B reranker & InternVL3 8B & \textbf{33.8} & \textbf{75.2} & \textbf{7.7} \\
\bottomrule
\end{tabular}%
\end{adjustbox}

\vspace{-12pt}
\end{table*}

\begin{table*}[tp]
\centering
\caption{\tealnew{\textbf{Captions and text retrieval} on \dataset: every span is captioned zero-shot by an MLLM (active parameters), and the captions are ranked by their similarity to the query (text encoder of GeoRSCLIP ViT-L/14), with one wording of the query or the mean of five paraphrases. Best in bold.}}
\label{tab:captions_sup}
\vspace{-8pt}
\begin{adjustbox}{max width=\linewidth}
\begin{tabular}{l c ccc ccc}
\toprule
& & \multicolumn{3}{c}{One wording} & \multicolumn{3}{c}{Five paraphrases} \\
\cmidrule(lr){3-5}\cmidrule(l){6-8}
Captioner & Par. & mAP$_\text{S}$ & mAP$_\text{T}$ & mAP$_\text{ST}$ & mAP$_\text{S}$ & mAP$_\text{T}$ & mAP$_\text{ST}$ \\
\midrule
TEOChat~\cite{irvin2024teochat} & 7B & 18.6 & 60.9 & 4.3 & 20.1 & 62.4 & 5.0 \\
RSCCM~\cite{chen2025rscclargescaleremotesensing} & 7B & 18.2 & 61.8 & 4.9 & 19.8 & 61.8 & 5.7 \\
xGen-MM (phi-3 mini) & 4B & 8.5 & 61.8 & 2.8 & 8.4 & 61.8 & 2.8 \\
Phi-4-Multimodal~\cite{microsoft2025phi4minitechnicalreportcompact} & 6B & 21.1 & 63.3 & 7.0 & 21.5 & 63.1 & 7.3 \\
Pixtral~\cite{agrawal2024pixtral} & 12B & 22.0 & 62.4 & 6.3 & 21.8 & 62.7 & 6.5 \\
Kimi-VL~\cite{kimiteam2025kimivltechnicalreport} & 3B & 21.3 & 63.4 & 7.9 & 22.7 & 63.9 & 8.4 \\
Qwen2.5-VL~\cite{bai2025qwen25vltechnicalreport} & 7B & 27.5 & \textbf{66.7} & \textbf{10.4} & 28.9 & \textbf{67.2} & 11.4 \\
Qwen3-VL & 8B & 26.5 & 66.6 & 9.0 & 29.8 & 66.9 & 10.7 \\
InternVL3~\cite{zhu2025internvl3} & 8B & \textbf{29.9} & 66.5 & \textbf{10.4} & \textbf{31.7} & \textbf{67.2} & \textbf{11.8} \\
\bottomrule
\end{tabular}%
\end{adjustbox}

\vspace{-12pt}
\end{table*}

\begin{newtext}

\subsection{What the comparison controls}
\label{sec:baselines_fair_sup}
\paragraph{Candidates.}
Every method scores the candidate intervals of Section~3 of the main paper: all spans for where, and the steps of an addition or a reduction and the spans of a transition for when (\Cref{sec:eval_sup_cand}). Methods that score image pairs score each candidate pair directly; the change-point detectors and \mtcs score steps. \Cref{tab:other_candidates_sup} gives the alternative, every span for when as well. Every method but the change-point detectors, \mtcs included, then localizes much worse in time, by 16.0 to 30.4 mAP$_\text{T}$, since a span of several steps is never the interval of an addition or a reduction. The change-point detectors score steps by design and keep their numbers, so linear segmentation becomes the best method in when with GeoRSCLIP. The steps thus help every method but the change-point detectors.

\end{newtext}

\begin{table*}[tp]
\centering
\caption{\tealnew{\textbf{Every span for when as well}, for the methods of Table~2 of the main paper: when and both rank all spans of a location also for additions and reductions; mAP$_\text{S}$ is unchanged. \mtcs ranks its spans for when. Grouped by model as Table~2; best of each group in bold. $^\dagger$Scores steps by design, so its row is that of Table~2.}}
\label{tab:other_candidates_sup}
\vspace{-8pt}
\begin{adjustbox}{max width=\linewidth}
\begin{tabular}{l l c c c c c c}
\toprule
& & \multicolumn{3}{c}{\dataset} & \multicolumn{3}{c}{\ourdataset} \\
\cmidrule(lr){3-5}\cmidrule(l){6-8}
Method & Model & mAP$_\text{S}$ & mAP$_\text{T}$ & mAP$_\text{ST}$ & mAP$_\text{S}$ & mAP$_\text{T}$ & mAP$_\text{ST}$ \\
\midrule
Random & -- & 8.3 & 46.1 & 1.6 & 19.8 & 24.2 & 2.1 \\
\midrule
\emph{Change points:} CUSUM$^\dagger$ & GeoRSCLIP L/14 & 35.0 & 58.7 & 8.9 & 28.7 & 41.4 & 5.3 \\
\emph{Change points:} BOCPD$^\dagger$ & GeoRSCLIP L/14 & 5.0 & 64.1 & 1.3 & 16.4 & 40.5 & 3.3 \\
\emph{Change points:} linear segmentation$^\dagger$ & GeoRSCLIP L/14 & 11.4 & \textbf{77.9} & 6.7 & 21.9 & \textbf{48.9} & \textbf{6.1} \\
\emph{Classify, compare:} top-1 label, query states & GeoRSCLIP L/14 & 38.2 & 51.7 & 10.0 & 25.3 & 24.8 & 2.7 \\
\emph{Classify, compare:} probabilities, query states & GeoRSCLIP L/14 & 46.7 & 58.8 & 11.6 & 32.2 & 29.4 & 2.6 \\
\emph{Classify, compare:} probabilities, 1,000 corpus terms & GeoRSCLIP L/14 & 38.6 & 58.5 & 9.0 & 32.6 & 29.7 & 2.6 \\
\emph{Trained:} Text-ITSR TFF & GeoRSCLIP L/14 & \textbf{52.0} & 55.9 & 13.0 & 34.3 & 30.0 & 4.2 \\
\rowcolor{oursblue}
\mtcs (ours) & GeoRSCLIP L/14 & 51.3 & 58.3 & \textbf{13.3} & \textbf{40.6} & 29.9 & 4.3 \\
\midrule
\emph{Segment, compare:} SegEarth-OV & CLIP B/16 & 30.7 & 55.9 & 7.0 & 29.7 & \textbf{31.3} & 3.2 \\
\emph{Segment, compare:} ClearCLIP & CLIP B/16 & 17.4 & 54.9 & 3.6 & 26.3 & 29.3 & 2.5 \\
\emph{Segment, compare:} SCLIP & CLIP B/16 & 22.6 & 55.4 & 5.3 & 23.3 & 27.1 & 2.1 \\
\emph{Segment, compare:} SAM 3 & SAM 3 & 25.1 & 50.4 & 4.5 & 31.7 & 27.9 & 2.8 \\
\emph{Detect changes:} AnyChange & SAM-H, CLIP B/16 & 32.5 & 54.3 & 6.8 & 32.6 & 25.8 & 3.1 \\
\emph{Detect changes:} DynamicEarth M-C-I & SAM-H, DINOv2-B, CLIP B/16 & 31.6 & 55.7 & 7.3 & 35.0 & 26.6 & 3.4 \\
\emph{Detect changes:} DynamicEarth I-M-C & GDINO-L, SAM 2.1-L, DINO-B & 12.3 & 45.6 & 2.2 & 25.4 & 22.8 & 2.2 \\
\rowcolor{oursblue}
\mtcs (ours) & CLIP B/16 & \textbf{35.9} & \textbf{56.5} & \textbf{7.8} & \textbf{35.3} & 28.3 & \textbf{3.6} \\
\midrule
\emph{MLLM:} pair embedding & WeMM-Emb.\ 9B & 47.5 & 56.8 & 12.9 & 39.7 & \textbf{31.9} & 4.1 \\
\rowcolor{oursblue}
\mtcs (ours) & WeMM-Emb.\ 9B & \textbf{56.3} & \textbf{58.5} & \textbf{14.6} & \textbf{40.4} & 30.8 & \textbf{4.4} \\
\midrule
\emph{MLLM:} pair reranker & Qwen3-VL-Reranker 8B & 36.1 & 57.1 & 8.4 & 37.1 & \textbf{35.4} & \textbf{4.8} \\
\emph{MLLM:} captions, text retrieval & Qwen3-VL 8B & 29.8 & 49.8 & 6.2 & 31.1 & 29.2 & 3.5 \\
\emph{MLLM:} temporal choice, pair reranker & Qwen3-VL 8B & 31.5 & 55.4 & 5.9 & 33.4 & 32.0 & 3.1 \\
\rowcolor{oursblue}
\mtcs (ours) & Qwen3-VL-Emb.\ 8B & \textbf{49.0} & \textbf{57.6} & \textbf{12.8} & \textbf{39.5} & 29.7 & 4.2 \\
\bottomrule
\end{tabular}%
\end{adjustbox}

\vspace{-12pt}
\end{table*}

\begin{newtext}

\paragraph{Models.}
Most baselines share their model with one \mtcs row of Table~2 of the main paper; the segmenters and change detectors run with their published models. The three segmenters built on CLIP ViT-B/16 meet \mtcs on that same CLIP: \mtcs is better than all three in where, when, and both on both datasets, by at least 5.2 mAP$_\text{S}$, 1.9 mAP$_\text{T}$, and 2.4 mAP$_\text{ST}$. The change detectors add SAM, and DynamicEarth M-C-I also DINOv2, to this CLIP: AnyChange is better than \mtcs in when on both datasets (77.8 against 77.2 and 55.2 against 54.4 mAP$_\text{T}$), and DynamicEarth M-C-I in when and both on \ourdataset (56.5 against 54.4 mAP$_\text{T}$, 12.0 against 11.4 mAP$_\text{ST}$), at 81 and 85 times its Index time.
\end{newtext}

\begin{newtext}
\subsection{Cost}
\label{sec:baselines_cost_sup}
We time every method on \ourdataset (1,178 locations, 10,602 images) on one GPU with seven CPU cores. \emph{Index} is the processing of the archive that does not depend on the query, with model loading excluded, timed in full when it takes under an hour and otherwise extrapolated from six full locations. \emph{Query} is the median over the queries of the time to answer one query with the models loaded and the Index outputs in memory: encoding the text, scoring every candidate of every location, and ranking. For \mtcs, the Index embeds every image and its nine cells, and the Query is the vectorized scan of \Cref{sec:query_sup}. The reranker scores all 42,408 spans of \ourdataset for every query (2.3\,h); the temporal choice runs the generative MLLM over the spans of every location for where (0.29\,h) and over its candidates for when (0.28\,h), and the reranker on the spans (2.3\,h). Segmenters and change detectors fix their vocabulary at Index time. A query then takes them 0.01 to 0.04\,s, except that a transition takes the segmenters 6.0 to 6.5\,s, since they compare label maps pixel by pixel. A query with a state outside the vocabulary, however, needs part of the Index again: the whole pass for SegEarth-OV, ClearCLIP, and SCLIP, one more prompt for SAM~3 and DynamicEarth I-M-C, and the identification step for AnyChange and DynamicEarth M-C-I. Text-ITSR is also trained, for 3.9 GPU-hours.

\subsection{Variants of each family}
\label{sec:baselines_variants_sup}
\begin{table*}[tp]
\centering
\caption{\textbf{Prompts and settings} of the baselines and of \mtcs, word for word in italics. [date]: the acquisition date of the image, the year on \ourdataset; [query]: the query as in \Cref{tab:queries}; $\{\cdot\}$: the name of a state; one state: an addition or a reduction. Frames are numbered from 0. CUSUM, BOCPD: notation of \Cref{sec:baselines_setup_sup}.}
\label{tab:prompts_sup}
\vspace{-8pt}
\begin{adjustbox}{max width=\linewidth}
\begin{tabularx}{\suptabunscale\linewidth}{@{}>{\raggedright\arraybackslash}p{5.0cm}>{\raggedright\arraybackslash}X@{}}
\toprule
\multicolumn{2}{@{}l}{\textbf{MLLM baselines}} \\
Pair reranker, instruction & \emph{Given a textual change query and two satellite images in chronological order, estimate whether the change described by the query occurs from the first image to the second image. Use visual evidence and respect the direction of change.} \\
\quad query and document & the query; the two images, earlier first, followed by \emph{Image 1 is the earlier observation. Image 2 is the later observation.} \\
\addlinespace
Pair embedding, pair instruction & \emph{Represent the visual and semantic changes between these two satellite images. The first image is earlier and the second image is later.} \\
\quad query instruction & \emph{Retrieve ordered satellite-image pairs that exhibit the described change.} \\
\addlinespace
Captions, prompt & \emph{You are a remote sensing change detection analyst. Compare the two satellite images captured at different times and describe the observed differences. Do not describe each image separately, only describe the changes between them. If the images appear identical or differ only in illumination, color tone, or other radiometric variations, state ``No significant change observed.'' If changes exist, output answer in a news style with one sentence using precise phrases separated by commas.} \\
\quad prompt of TEOChat & \emph{The following sequence contains two chronological satellite images. Compare frame 1 and frame 2 and describe the changes from frame 1 to frame 2.} \\
\quad decoding & five captions per span, sampled at temperature 0.7, at most 128 tokens each (one caption for RSCCM, Pixtral, and Kimi-VL); a span is the normalized mean of its caption embeddings \\
\addlinespace
Temporal choice, prompt & \emph{These frames show the same satellite site from earliest to latest. Dates identify observations, not the exact time of a change. Select exactly one listed earlier-to-later pair, even when the queried change is unclear or absent. Reply with only its option label.} Then, one per line: \emph{Frame 0: acquired} [date] for every image; \emph{Change query:} [query]; the question; \emph{Options:}; the options; \emph{Answer with only one option label.} \\
\quad question, where & \emph{Which pair gives the clearest before-versus-after visual evidence for the queried change? The frames need not be adjacent.} \\
\quad question, when, one state & \emph{Which adjacent pair best marks the first observed appearance or reduction of the queried feature? If none is clear, choose the most plausible adjacent boundary.} \\
\quad question, when, transition & \emph{Which pair has the latest clear source-state observation before the first clear target-state observation? If unclear, choose the most plausible source-to-target boundary.} \\
\quad options & one line per candidate, \eg, \emph{A: Frame 0 before Frame 1}; labels A to Z, then AA, AB, and so on; the candidates are shuffled with a seed fixed by the query and the location; decoding is greedy and restricted to the labels \\
\midrule
\multicolumn{2}{@{}l}{\textbf{Five wordings of a query}} \\
Wordings of \emph{new building added} & the query itself and four paraphrases: \emph{A building appeared in the later image}; \emph{A new building was constructed}; \emph{The area gained a building}; \emph{A new building footprint became visible} \\
\midrule
\multicolumn{2}{@{}l}{\textbf{State embeddings of \mtcs and of the classification}} \\
Ten templates & \emph{an aerial photo of a $\{\cdot\}$.}; \emph{a satellite image of a $\{\cdot\}$.}; \emph{aerial view of the $\{\cdot\}$.}; \emph{an overhead photo of a $\{\cdot\}$.}; \emph{a top-down image showing a $\{\cdot\}$.}; \emph{a high-resolution satellite photo of a $\{\cdot\}$.}; \emph{an orthophoto depicting a $\{\cdot\}$.}; \emph{aerial landscape of the $\{\cdot\}$.}; \emph{a vertical aerial view of the $\{\cdot\}$.}; \emph{an image captured from above showing a $\{\cdot\}$.} \\
\addlinespace
Embedder instruction, image & \emph{Represent the visible land cover, objects, and infrastructure in this satellite image for text-to-image retrieval.} \\
\quad text & \emph{Retrieve satellite images depicting the described visible land cover, object, or infrastructure.} \\
\midrule
\multicolumn{2}{@{}l}{\textbf{Settings}} \\
CUSUM & $\bar\rho_s$ is the mean of the curve and $\kappa=0.1$ of its standard deviation; step $t$ is scored by $C_{t-1}$ times the mean of the curve from image $t$ on minus its mean before (reversed for a fall) \\
BOCPD & Student-$t$ prior with $\alpha=0.5$, $\kappa=0.05$, the mean of the curve as $\mu$, and half its variance as $\beta$; expected run length $\max(3,\lfloor T_l/2\rfloor)$ \\
Linear segmentation & every step is a breakpoint; a segment has at least one image \\
Classification & class embeddings are the normalized means over the ten templates, without centering \\
\bottomrule
\end{tabularx}
\end{adjustbox}

\vspace{-12pt}
\end{table*}

Table~2 of the main paper reports one variant per method: the states of each query for the segmenters and change detectors, five paraphrases for the pair embedder and the captions, the 8B reranker, and Qwen3-VL 8B, the model of the other MLLM baselines, for captions and temporal choice. These settings were fixed in advance and are not the best variants on \dataset: the 2B reranker, InternVL3 captions, and a joint vocabulary for ClearCLIP and SCLIP are better in where, by up to 4.9 mAP$_\text{S}$, and none of them reaches \mtcs on the same model. \Cref{tab:mllm_sup,tab:captions_sup,tab:ovcd_sup,tab:pcc_sup,tab:cpd_sup,tab:trained_sup} give every variant we ran, on \dataset, each family against \mtcs on the same model. On \dataset, Text-ITSR, which is trained, is the only baseline that beats \mtcs on the same model in where or both.

\paragraph{Change points.}
On the curves of \mtcs, linear segmentation is the best detector in when, with 76.2 to 77.9 mAP$_\text{T}$, and CUSUM in where, with 32.8 to 35.0 mAP$_\text{S}$; a linear fit is worse than a constant one with every VLM (\Cref{tab:cpd_sup}). No detector exceeds 8.9 mAP$_\text{ST}$, against 32.0 to 38.4 for \mtcs on the same VLM.

\paragraph{Post-classification comparison.}
Probabilities are better than top-1 labels with all three VLMs, by 4.8 to 8.5 mAP$_\text{S}$, and the states of the queries are better than the 1,000 corpus terms, by 0.4 to 8.1 (\Cref{tab:pcc_sup}). \mtcs beats every variant on the same VLM, by at least 4.6 mAP$_\text{S}$, 2.8 mAP$_\text{T}$, and 4.1 mAP$_\text{ST}$.

\paragraph{Trained methods.}
TFF is the best fusion of Text-ITSR (\Cref{tab:trained_sup}). With GeoRSCLIP, it is level with \mtcs on \dataset: 0.7 mAP$_\text{S}$ ahead in where and behind in when and in where and when ($-$2.9 mAP$_\text{T}$, $-$0.2 mAP$_\text{ST}$). With CLIP ViT-L/14, which has seen less remote-sensing data, training helps more: it is ahead in all three, by 6.3 mAP$_\text{S}$, 0.8 mAP$_\text{T}$, and 4.3 mAP$_\text{ST}$. Both comparisons are on \dataset, two of whose sources provide the training events; on \ourdataset, TFF with GeoRSCLIP falls 4.1 mAP$_\text{ST}$ behind \mtcs (Table~2 of the main paper).

\paragraph{Segmenters and change detectors.}
A joint vocabulary of all 19 states, instead of the states of each query, helps ClearCLIP and SCLIP in where ($+$2.7 and $+$4.9 mAP$_\text{S}$) and hurts SegEarth-OV ($-$3.5); a joint prompt helps DynamicEarth I-M-C in when ($+$5.1 mAP$_\text{T}$) (\Cref{tab:ovcd_sup}). No variant reaches \mtcs on the same CLIP in where or both.

\paragraph{MLLMs.}
Five paraphrases help every pair embedder, by 2.1 to 4.5 mAP$_\text{S}$ (\Cref{tab:mllm_sup}). The 2B reranker is better than the 8B one in where (39.0 against 36.1 mAP$_\text{S}$) and worse in when (68.6 against 73.1 mAP$_\text{T}$). Temporal choice localizes well in when, 78.0 mAP$_\text{T}$ with Qwen3-VL 8B, but the probabilities of its choices rank poorly across locations: 10.0 mAP$_\text{ST}$. On the same embedder, \mtcs beats every MLLM baseline in all three tasks, by at least 8.8 mAP$_\text{S}$, 1.7 mAP$_\text{T}$, and 10.8 mAP$_\text{ST}$.

\paragraph{Captions.}
InternVL3 8B is the best captioner, with 31.7 mAP$_\text{S}$ from five paraphrases; Qwen3-VL 8B, the model of Table~2 of the main paper, is 1.9 lower (\Cref{tab:captions_sup}). Paraphrases help 7 of the 9 captioners, and no captioner reaches 12 mAP$_\text{ST}$.

\end{newtext}

\subsection{Prompts and settings}
\label{sec:baselines_prompts_sup}
\Cref{tab:prompts_sup} gives, word for word, every text that a model receives besides the query and the names of its states, and the settings that \Cref{sec:baselines_setup_sup} leaves open.

\paragraph{Queries and paraphrases.}
The rerankers and the temporal choice receive the query as worded in \Cref{tab:queries}. The segmenters, the change detectors, the classification, and \mtcs receive the names of its states. The pair embedders and the caption retrieval also run with five wordings of the query, its own and four paraphrases, the same for every method. A candidate is then scored by the mean of its five cosine similarities, not by their maximum. The paraphrases were written with an LLM and reviewed by the authors; \Cref{tab:prompts_sup} shows those of one query.

\paragraph{States and corpus.}
\mtcs embeds a state with the ten templates of \Cref{tab:prompts_sup}: its embedding is the mean of the ten, minus the mean over the corpus, normalized. The corpus is a fixed list of 1,000 terms of land cover, land use, settlements, and infrastructure, \eg, \emph{wetland}, \emph{ski resort}, and \emph{gravel road}. The MLLM embedders take an instruction with every input; \mtcs gives them one for images and one for texts, the same for all queries.

\FloatBarrier
\section{More Results of \mtcs}\label{sec:results_sup}
\begin{newtext}
This section complements Section~6 of the main paper with \mtcs on every VLM (\Cref{sec:vlms_sup}) and per query (\Cref{sec:per_query_sup}), its ablations (\Cref{sec:ablations_sup,sec:windows_sup}), the choices of its score (\Cref{sec:score_sup}), its text side (\Cref{sec:text_sup}), chain queries, which name three states (\Cref{sec:chains_sup}), and retrieval-augmented \mtcs (\Cref{sec:memory_sup}). \mtcs includes the grid unless a table says \emph{full image}: the studies of the score and, on the text side, of the centering corpus, the wording, and the contexts use full images.

\subsection{All VLMs}
\label{sec:vlms_sup}
\mtcs runs on 18 frozen VLMs, 14 CLIP-style and 4 MLLM embedders (\Cref{tab:vlms_sup}): CLIP~\cite{radford2021learningtransferablevisualmodels}, SigLIP~\cite{siglip}, SigLIP2~\cite{siglip2}, and MetaCLIP-2B~\cite{xu2023demystifying}, trained on web images; RemoteCLIP~\cite{liu2023remoteclip}, GeoRSCLIP~\cite{zhang2024rs5m}, LAION-RS-CLIP, and SkyCLIP~\cite{wang2024skyscript}, trained on remote-sensing images; and the MLLM embedders Qwen3-VL-Emb.\ (2B, 8B) and WeMM-Emb.\ (2B, 9B), which embed one image or one text. Every image and its cells are embedded once, and \mtcs uses the same settings with every VLM (\Cref{tab:changescan_settings}). On \dataset, MetaCLIP-2B ViT-L/14 is the best in where and both (56.9 mAP$_\text{S}$, 38.4 mAP$_\text{ST}$) and WeMM-Emb.\ 9B in when (83.3 mAP$_\text{T}$); on \ourdataset, WeMM-Emb.\ 2B is the best in where (41.1), GeoRSCLIP ViT-L/14 and WeMM-Emb.\ 9B tie in when (60.3), and WeMM-Emb.\ 9B is the best in both (15.9). Within each CLIP-style family, the larger model is better in where and both on both datasets; the MLLM embedders do not gain from size consistently. The grid helps all 18 VLMs on \ourdataset, by 3.8 to 6.6 mAP$_\text{S}$ and 2.3 to 4.3 mAP$_\text{ST}$. On \dataset, whose locations hold fewer changes, it is neutral on average ($+$0.5 mAP$_\text{S}$, $-$0.5 mAP$_\text{ST}$) and changes mAP$_\text{S}$ by $-$3.1 to $+$5.5 and mAP$_\text{ST}$ by $-$2.7 to $+$4.2.
\end{newtext}

\begin{table*}[tp]
\centering
\caption{\tealnew{\textbf{\mtcs with 18 frozen VLMs}, the data of Figure~7 of the main paper: mAP$_\text{S}$, mAP$_\text{T}$, and mAP$_\text{ST}$ with the grid, and the change of mAP$_\text{S}$ and mAP$_\text{ST}$ brought by the grid ($\Delta$, against the full image). Best in \textbf{bold}, second \underline{underlined}.}}
\label{tab:vlms_sup}
\vspace{-8pt}
\begin{adjustbox}{max width=\linewidth}
\begin{tabular}{l l ccc cc ccc cc}
\toprule
& & \multicolumn{5}{c}{\dataset} & \multicolumn{5}{c}{\ourdataset} \\
\cmidrule(lr){3-7}\cmidrule(l){8-12}
Model & Arch. & mAP$_\text{S}$ & mAP$_\text{T}$ & mAP$_\text{ST}$ & $\Delta$S & $\Delta$ST & mAP$_\text{S}$ & mAP$_\text{T}$ & mAP$_\text{ST}$ & $\Delta$S & $\Delta$ST \\
\midrule
CLIP & ViT-B/16 & 35.9 & 77.2 & 17.9 & $-$1.9 & $-$2.7 & 35.3 & 54.4 & 11.4 & $+$5.1 & $+$2.8 \\
 & ViT-L/14 & 42.6 & 77.7 & 24.6 & $-$3.1 & $-$1.9 & 37.6 & 55.5 & 12.6 & $+$6.1 & $+$3.6 \\
SigLIP & ViT-B/16 & 42.4 & 78.0 & 22.0 & $-$1.1 & $-$1.2 & 35.2 & 54.6 & 11.7 & $+$5.6 & $+$3.0 \\
 & ViT-L/16-256 & 44.8 & 79.7 & 25.3 & $-$0.5 & $-$1.9 & 36.9 & 56.2 & 12.8 & $+$6.0 & $+$3.8 \\
SigLIP2 & ViT-B/16 & 46.1 & 79.0 & 26.3 & $-$0.5 & $-$0.8 & 37.5 & 57.2 & 13.0 & $+$5.5 & $+$3.6 \\
 & ViT-L/16-256 & 51.1 & 81.2 & 29.8 & $+$0.2 & $-$0.7 & 38.8 & 56.8 & 14.1 & $+$5.2 & $+$4.2 \\
 & ViT-L/16-512 & 50.5 & 81.1 & 30.4 & $-$0.3 & $-$1.5 & 39.1 & 57.9 & 14.4 & $+$5.2 & $+$3.6 \\
MetaCLIP-2B & ViT-B/16 & 48.4 & 79.9 & 28.0 & $+$2.0 & $+$0.4 & 36.8 & 55.3 & 12.8 & $+$6.1 & $+$4.0 \\
 & ViT-L/14 & \textbf{56.9} & \underline{83.0} & \textbf{38.4} & $+$5.5 & $+$4.2 & 37.8 & 56.1 & 13.3 & $+$5.7 & $+$3.8 \\
\midrule
RemoteCLIP & ViT-L/14 & 49.1 & 80.0 & 30.0 & $+$2.4 & $+$0.7 & 36.4 & 52.7 & 12.2 & $+$6.6 & $+$3.4 \\
GeoRSCLIP & ViT-B/32 & 48.0 & 81.5 & 29.2 & $-$0.1 & $-$1.0 & 37.4 & 57.5 & 13.4 & $+$5.3 & $+$3.8 \\
 & ViT-L/14 & 51.3 & 82.2 & 32.0 & $-$0.7 & $-$1.7 & \underline{40.6} & \textbf{60.3} & \underline{15.8} & $+$5.5 & $+$4.3 \\
LAION-RS-CLIP & ViT-L/14 & 52.0 & 80.8 & 32.2 & $+$0.2 & $-$1.2 & 39.4 & 57.4 & 14.1 & $+$6.3 & $+$4.0 \\
SkyCLIP & ViT-L/14 & 55.6 & 81.1 & \underline{36.4} & $+$3.2 & $+$2.0 & 38.9 & 56.8 & 13.8 & $+$6.3 & $+$4.1 \\
\midrule
Qwen3-VL-Emb. & 2B & 50.6 & 82.0 & 30.7 & 0.0 & $-$0.8 & 38.6 & 58.0 & 14.6 & $+$3.9 & $+$3.1 \\
 & 8B & 49.0 & 79.7 & 29.3 & $-$0.1 & $-$0.8 & 39.5 & 57.6 & 13.8 & $+$3.8 & $+$2.3 \\
WeMM-Emb. & 2B & 55.0 & 81.3 & 34.9 & $+$2.0 & $-$0.5 & \textbf{41.1} & \underline{59.0} & 15.4 & $+$4.9 & $+$3.6 \\
 & 9B & \underline{56.3} & \textbf{83.3} & 36.3 & $+$1.5 & $+$0.5 & 40.4 & \textbf{60.3} & \textbf{15.9} & $+$4.5 & $+$3.4 \\
\bottomrule
\end{tabular}%
\end{adjustbox}

\vspace{-12pt}
\end{table*}

\begin{newtext}
\begin{newtext}
\subsection{Results per query}
\label{sec:per_query_sup}
\Cref{fig:per_query_sup} breaks the three mAPs of \mtcs with WeMM-Emb.\ 9B down by query, next to the chance level $c$ of each query, the mean AP of 20 random rankings of its candidates (\Cref{sec:eval_sup_chance}). In where, $c$ is close to the positive rate and ranges from 0.3\% to 37.1\% on \dataset and from 1.1\% to 74.2\% on \ourdataset. We therefore also report the \emph{gain over chance} $g=(\text{AP}-c)/(1-c)$, the part of the room above chance that \mtcs covers (\Cref{tab:per_query_sup}).

\paragraph{Distinct states are found best, water and roads worst.}
On \dataset, where is best for new solar farms (91.8 AP$_\text{S}$), receding snow (86.7), and new wastewater treatment facilities (85.3), and worst for new water (21.7), new race tracks (23.8), and removed football fields (26.5). All six have a chance level below 6\%, and AP$_\text{S}$ does not follow frequency (Spearman 0.18 with $c$). On \ourdataset it does (0.69): the three queries with the highest AP$_\text{S}$, new construction sites (85.7), reduced bare soil (84.1), and reduced vegetation (83.3), are the three most frequent ones, with chance levels of 59.9, 73.1, and 74.2. By gain, the best are new construction sites (64.4), construction site to building (55.7), and new sport facilities (48.7), and the worst new footpaths (2.8), removed swimming pools (4.4), and new parks (4.7).

\paragraph{Hard queries are hard with every VLM, and partly on both datasets.}
On the 25 shared queries, the gain on \dataset and the gain on \ourdataset have a rank correlation of 0.42 in where, 0.67 in when, and 0.58 in both (\Cref{fig:per_query_sup}b). The agreement is weakest in where, and with GeoRSCLIP ViT-L/14 it is 0.15 there. New and drained water, removed roads, and removed buildings are in the lower third of where on both datasets; new sport facilities, football fields, and construction sites in the upper third. New solar farms and new swimming pools disagree most, with a gain of 91.6 and 70.5 on \dataset against 20.0 and 14.2 on \ourdataset, where a pool covers 0.2\% of a tile (median box). \ourdataset is harder for nearly every shared query: its gain is lower for 22, 25, and 23 of the 25 in where, when, and both. Across the 18 VLMs of \Cref{tab:vlms_sup}, the ranking of the queries hardly changes: the mean pairwise rank correlation of AP$_\text{S}$ is 0.86 on \dataset and 0.95 on \ourdataset.

\paragraph{Against the best baseline, \mtcs wins on reductions and transitions.}
On \dataset, \mtcs has a higher AP than the trained Text-ITSR for 18, 20, and 21 of the 32 queries in where, when, and both (\Cref{tab:per_query_sup}): for 5, 7, and 7 of the 7 transitions and 7, 8, and 8 of the 11 reductions, but for 6, 5, and 6 of the 14 additions. Figure~6 of the main paper shows the same for the means by change type. On \ourdataset, it beats the pair reranker for 29, 36, and 35 of the 42 queries, and for most queries of every type.
\end{newtext}

\begin{figure*}[tp]
\centering
\pgfplotsset{
  pqaxis/.style={dsaxis, width=0.56in, height=3.92in, anchor=south west,
    xmin=0, xmax=100, xtick={0,50,100}, xticklabel style={font=\fontsize{5.5}{6}\selectfont},
    ymin=-0.7, ymax=48.7, y dir=reverse, ytick={0,...,48}, yticklabels=\empty, ytick style={draw=none},
    ymajorgrids, xmajorgrids, grid style={black!7, line width=0.25pt}, table/col sep=comma,
    unbounded coords=discard, clip=false},
  pqstem/.style={forget plot, black!38, line width=0.45pt, mark=none, rounded corners=0pt},   %
  pqtick/.style={forget plot, only marks, mark=|, mark size=1.45pt, black!62, mark options={line width=0.55pt}},   %
  pqdot/.style={forget plot, only marks, mark=*, mark size=1.3pt, scatter, scatter src=explicit symbolic,
    scatter/classes={0={fill=appleorange, draw=white, line width=0.25pt}, 1={fill=applepurple, draw=white, line width=0.25pt},
      2={fill=appleblue, draw=white, line width=0.25pt}}},
  pqsc/.style={dsaxis, width=0.95in, height=0.95in, anchor=north west, xmin=0, xmax=100, ymin=0, ymax=100,
    xtick={0,50,100}, ytick={0,50,100}, xmajorgrids, tick label style={font=\fontsize{5.5}{6}\selectfont},
    label style={font=\fontsize{6}{6.5}\selectfont}, table/col sep=comma, clip=false},
}
\newcommand{\pqcol}[4]{%
\begin{axis}[pqaxis, at={(#1,0)}, #4]
  \fill[black!4] (axis cs:0,21.5) rectangle (axis cs:100,34.5);   %
  \addplot[pqstem, quiver={u=\thisrow{#2_c}-\thisrow{#2}, v=0}] table[x=#2, y=rank] {csvs_supp/per_query_rows.csv};
  \addplot[pqtick] table[x=#2_c, y=rank] {csvs_supp/per_query_rows.csv};
  \addplot[pqdot] table[x=#2, y=rank, meta=k] {csvs_supp/per_query_rows.csv};
\end{axis}
\node[anchor=base, font=\fontsize{6}{6.5}\selectfont, inner sep=0pt] at ([xshift=0.28in, yshift=4pt]#1,3.92in) {#3};}
\begin{tikzpicture}
\pqcol{0in}{fce_S}{\textcolor{fcetext}{\dataset}}{xticklabels={0,50,}, yticklabels from table={csvs_supp/per_query_rows.csv}{label},
  yticklabel style={font=\fontsize{5.6}{6}\selectfont, inner sep=1.5pt}}
\pqcol{0.61in}{fcp_S}{\textcolor{fcptext}{\ourdataset}}{}
\pqcol{1.30in}{fce_T}{\textcolor{fcetext}{\dataset}}{xticklabels={0,50,}}
\pqcol{1.91in}{fcp_T}{\textcolor{fcptext}{\ourdataset}}{}
\pqcol{2.60in}{fce_ST}{\textcolor{fcetext}{\dataset}}{xticklabels={0,50,}}
\pqcol{3.21in}{fcp_ST}{\textcolor{fcptext}{\ourdataset}}{}
\foreach \x/\t in {0.585in/{where, AP$_\text{S}$}, 1.885in/{when, AP$_\text{T}$}, 3.185in/{where and when, AP$_\text{ST}$}}
  \node[anchor=south, font=\scriptsize, inner sep=0pt] at ([yshift=12pt]\x,3.92in) {\t};
\node[anchor=south, font=\footnotesize, inner sep=0pt] at ([yshift=24pt]1.885in,3.92in) {(a) Every query, from chance to \mtcs};
\node[rotate=90, anchor=south, font=\scriptsize\bfseries, text=addcol, inner sep=0pt] at (-1.27in,3.01in) {additions};
\node[rotate=90, anchor=south, font=\scriptsize\bfseries, text=redcol, inner sep=0pt] at (-1.27in,1.63in) {reductions};
\node[rotate=90, anchor=south, font=\scriptsize\bfseries, text=tracol, inner sep=0pt] at (-1.27in,0.56in) {transitions};
\begin{scope}[shift={(-1.05in,-0.17in)}, font=\fontsize{6}{6.5}\selectfont]
  \draw[black!38, line width=0.45pt] (0,0) -- (0.3in,0);
  \draw[black!62, line width=0.55pt] (0,-1.45pt) -- (0,1.45pt);
  \fill[black!70, draw=white, line width=0.25pt] (0.3in,0) circle (1.2pt);
  \node[anchor=north, inner sep=2pt] at (0,-1pt) {chance};
  \node[anchor=north, inner sep=2pt] at (0.3in,-1pt) {AP};
\end{scope}
\begin{axis}[pqsc, at={(4.27in,3.92in)}]
  \draw[black!30, line width=0.4pt, densely dashed] (axis cs:0,0) -- (axis cs:100,100);
  \addplot[pqdot] table[x=fce_S, y=fcp_S, meta=k] {csvs_supp/per_query_shared.csv};
  \node[anchor=south, font=\fontsize{5}{5.5}\selectfont, inner sep=1.6pt, text=addcol] at (axis cs:89,20) {solar farm};
  \node[anchor=north, font=\fontsize{5}{5.5}\selectfont, inner sep=1.8pt, text=addcol] at (axis cs:72,14.2) {swimming pool};
  \node[anchor=south, font=\fontsize{6}{6.5}\selectfont, inner sep=0pt] at ([yshift=3pt]axis description cs:0.5,1) {where, $r_s{=}0.42$};
\end{axis}
\begin{axis}[pqsc, at={(4.27in,2.485in)}, ylabel={gain on \ourdataset (\%)}]
  \draw[black!30, line width=0.4pt, densely dashed] (axis cs:0,0) -- (axis cs:100,100);
  \addplot[pqdot] table[x=fce_T, y=fcp_T, meta=k] {csvs_supp/per_query_shared.csv};
  \node[anchor=south, font=\fontsize{6}{6.5}\selectfont, inner sep=0pt] at ([yshift=3pt]axis description cs:0.5,1) {when, $r_s{=}0.67$};
\end{axis}
\begin{axis}[pqsc, at={(4.27in,1.05in)}, xlabel={gain on \dataset (\%)}]
  \draw[black!30, line width=0.4pt, densely dashed] (axis cs:0,0) -- (axis cs:100,100);
  \addplot[pqdot] table[x=fce_ST, y=fcp_ST, meta=k] {csvs_supp/per_query_shared.csv};
  \node[anchor=south, font=\fontsize{6}{6.5}\selectfont, inner sep=0pt] at ([yshift=3pt]axis description cs:0.5,1) {where and when, $r_s{=}0.58$};
\end{axis}
\node[anchor=south, font=\footnotesize, inner sep=0pt] at ([yshift=24pt]4.745in,3.92in) {(b) Shared queries};
\end{tikzpicture}
\vspace{-6pt}
\caption{\tealnew{\textbf{\mtcs per query.} (a) AP of \mtcs with WeMM-Emb.\ 9B (dot) and of a random ranking (tick) for every query, colored by change type. A row is empty where the dataset does not evaluate the query. (b) Gain over chance on \dataset against \ourdataset for the 25 shared queries, with Spearman's rank correlation $r_s$.}}
\label{fig:per_query_sup}
\vspace{-8pt}
\end{figure*}
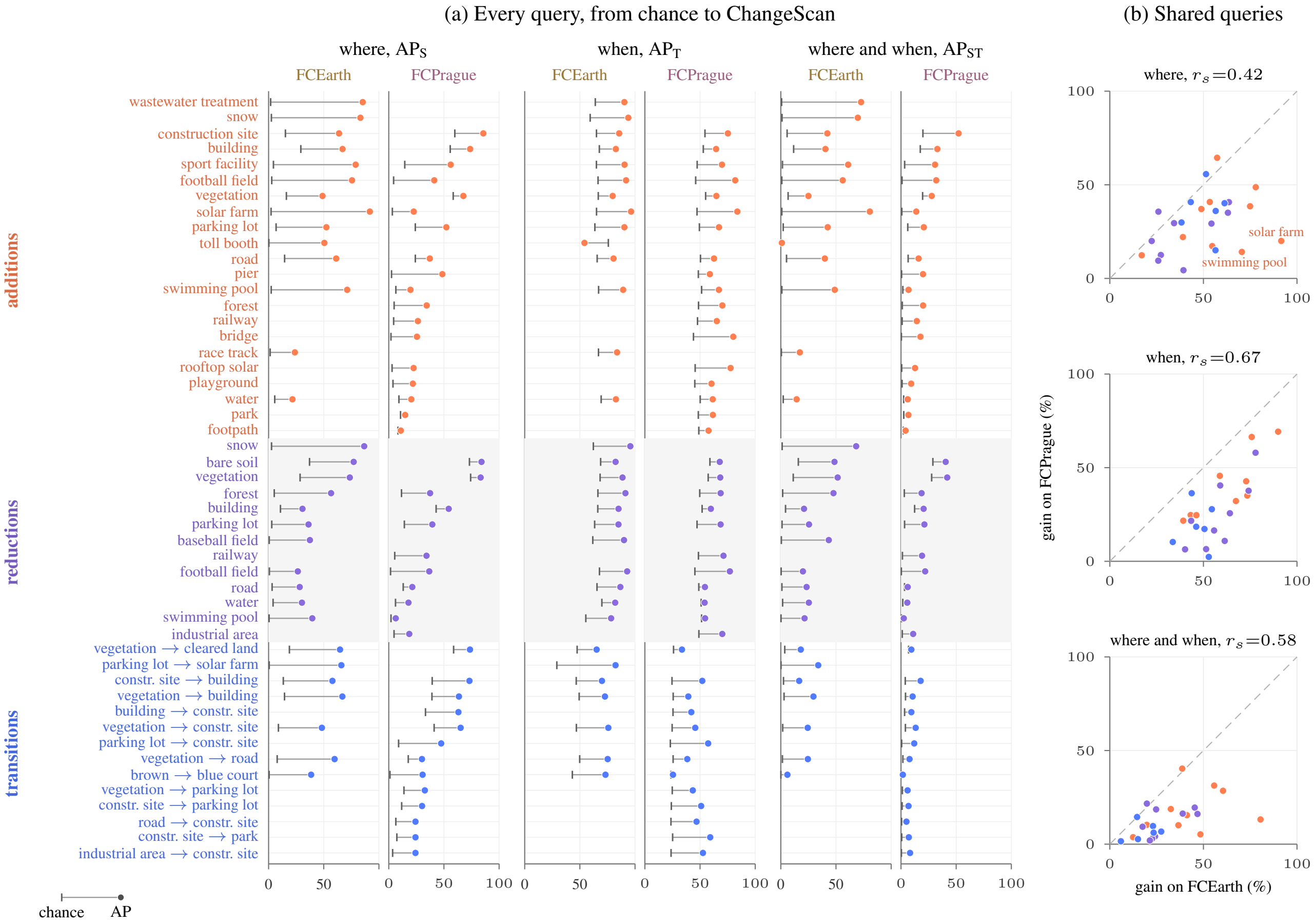

\begin{table*}[tp]
\centering
\caption{\tealnew{\textbf{Gain over chance and wins by group of queries}, for \mtcs with WeMM-Emb.\ 9B. Mean gain over chance $g=(\text{AP}-c)/(1-c)$ in \% for where (S), when (T), and both (ST), and number of the $n$ queries where \mtcs has a higher AP than the best baseline of the dataset. The six thematic groups follow the state that the query adds, removes, or ends in.}}
\label{tab:per_query_sup}
\vspace{-8pt}
\begin{adjustbox}{max width=\linewidth}
\begin{tabular}{l r ccc ccc r ccc ccc}
\toprule
& \multicolumn{7}{c}{\dataset, wins against Text-ITSR} & \multicolumn{7}{c}{\ourdataset, wins against the pair reranker} \\
\cmidrule(lr){2-8}\cmidrule(l){9-15}
& & \multicolumn{3}{c}{gain over chance} & \multicolumn{3}{c}{wins} & & \multicolumn{3}{c}{gain over chance} & \multicolumn{3}{c}{wins} \\
\cmidrule(lr){3-5}\cmidrule(lr){6-8}\cmidrule(lr){10-12}\cmidrule(l){13-15}
Queries & $n$ & S & T & ST & S & T & ST & $n$ & S & T & ST & S & T & ST \\
\midrule
\textcolor{addcol}{Additions} & 14 & 59.0 & 52.1 & 41.9 & 6 & 5 & 6 & 18 & 27.1 & 37.5 & 15.2 & 10 & 14 & 13 \\
\textcolor{redcol}{Reductions} & 11 & 43.6 & 62.7 & 33.9 & 7 & 8 & 8 & 11 & 23.8 & 28.1 & 12.6 & 8 & 10 & 11 \\
\textcolor{tracol}{Transitions} & 7 & 53.3 & 50.9 & 20.5 & 5 & 7 & 7 & 13 & 31.2 & 27.2 & 6.8 & 11 & 12 & 11 \\
\midrule
Vegetation, ground & 7 & 63.7 & 61.2 & 43.3 & 4 & 4 & 3 & 8 & 27.1 & 28.8 & 11.9 & 4 & 5 & 7 \\
Buildings, construction & 6 & 48.2 & 50.8 & 25.6 & 3 & 4 & 4 & 10 & 38.9 & 30.4 & 12.9 & 8 & 9 & 9 \\
Transport & 6 & 45.1 & 33.0 & 24.9 & 4 & 4 & 4 & 11 & 21.1 & 31.6 & 10.4 & 9 & 10 & 10 \\
Water & 2 & 22.2 & 41.9 & 18.3 & 0 & 1 & 1 & 3 & 24.1 & 16.5 & 9.1 & 3 & 3 & 2 \\
Sport, leisure & 8 & 48.3 & 65.4 & 34.0 & 5 & 5 & 6 & 7 & 27.2 & 33.7 & 14.1 & 4 & 6 & 6 \\
Energy, industry & 3 & 80.8 & 79.4 & 62.3 & 2 & 2 & 3 & 3 & 18.2 & 56.6 & 11.8 & 1 & 3 & 1 \\
\midrule
Shared by both datasets & 25 & 49.9 & 56.8 & 31.9 & 15 & 16 & 17 & 25 & 30.0 & 28.9 & 13.2 & 16 & 22 & 20 \\
Of one dataset only & 7 & 61.4 & 51.0 & 43.5 & 3 & 4 & 4 & 17 & 23.8 & 36.3 & 10.1 & 13 & 14 & 15 \\
\midrule
All & 32 & 52.5 & 55.5 & 34.4 & 18 & 20 & 21 & 42 & 27.5 & 31.8 & 11.9 & 29 & 36 & 35 \\
\bottomrule
\end{tabular}%
\end{adjustbox}

\vspace{-12pt}
\end{table*}

\subsection{Ablations with GeoRSCLIP}
\label{sec:ablations_sup}
\Cref{tab:ablation_georsclip_sup} repeats the main ablations of Table~3 of the main paper with GeoRSCLIP ViT-L/14 on both datasets, and adds one: one step for a transition (\Cref{sec:twostep_sup}). The combinations of the terms are in \Cref{tab:score_sup} and the window in time in \Cref{tab:windows_sup}. Text centering matters most: without it, mAP$_\text{S}$ drops by 12.0 on \dataset and 8.3 on \ourdataset. Each task needs its own candidates: steps lose 5.1 and 1.5 mAP$_\text{S}$ in where, and spans lose 23.9 and 30.4 mAP$_\text{T}$ in when. The grid and presence help most on \ourdataset, by 5.5 and 4.5 mAP$_\text{S}$; on \dataset, the grid costs GeoRSCLIP 0.7 mAP$_\text{S}$ and 1.7 mAP$_\text{ST}$, and presence adds 0.9 mAP$_\text{S}$ but costs 1.5 mAP$_\text{ST}$. One step for a transition is better in when and in where and when on both datasets; \Cref{sec:twostep_sup} explains why we keep two. With the first and the last image only, \mtcs falls below chance in when.
\end{newtext}

\begin{table}[tp]
\centering
\caption{\tealnew{\textbf{Ablations with GeoRSCLIP ViT-L/14}, the main ablations of Table~3 of the main paper: \mtcs without the grid, text centering, or presence; with steps instead of spans for where, spans instead of steps for when, or one step for a transition; and on the first and the last image only.}}
\label{tab:ablation_georsclip_sup}
\vspace{-8pt}
\begin{adjustbox}{max width=\linewidth}
\begin{tabular}{l ccc ccc}
\toprule
& \multicolumn{3}{c}{\dataset, mAP} & \multicolumn{3}{c}{\ourdataset, mAP} \\
\cmidrule(lr){2-4}\cmidrule(l){5-7}
& S & T & ST & S & T & ST \\
\midrule
\rowcolor{oursblue}
\mtcs & 51.3 & 82.2 & 32.0 & 40.6 & 60.3 & 15.8 \\
\quad without the grid & 52.0 & 81.2 & 33.7 & 35.1 & 53.7 & 11.5 \\
\quad without centering & 39.3 & 80.2 & 22.5 & 32.3 & 53.8 & 10.6 \\
\quad without presence & 50.4 & 82.7 & 33.5 & 36.1 & 61.1 & 15.0 \\
\quad steps for where & 46.2 & 82.2 & 32.0 & 39.1 & 60.3 & 15.8 \\
\quad spans for when & 51.3 & 58.3 & 13.3 & 40.6 & 29.9 & 4.3 \\
\quad one step for a transition & 51.3 & 84.1 & 34.5 & 40.6 & 65.1 & 18.8 \\
\quad first and last image only & 41.7 & 34.0 & 1.5 & 35.3 & 17.4 & 1.6 \\
\bottomrule
\end{tabular}%
\end{adjustbox}

\vspace{-12pt}
\end{table}

\begin{newtext}
\subsection{Windows of the steps}
\label{sec:windows_sup}
The windows and weights of the steps (\Cref{sec:steps_sup}) affect only when, since where is scored from the spans. With the grid, they move mAP$_\text{ST}$ by up to 9.7 on \dataset and 3.3 on \ourdataset (\Cref{tab:windows_sup}), and uniform weights over three images are always the worst. Our default, set before these experiments, is within 1.2 mAP$_\text{ST}$ of the best of the 15 settings with every VLM on both datasets, and one image per side, which needs no weights, is within 0.7. Sharper weights help on \dataset: mAP$_\text{ST}$ rises with $\gamma$ for all three VLMs, by up to 1.2 from 0.7 to 1.5, and changes by less than 0.5 on \ourdataset. We keep $\gamma=0.7$, not tuned on either dataset.
\end{newtext}

\begin{table*}[tp]
\centering
\caption{\tealnew{\textbf{Windows and weights of the steps}, with the grid, on both datasets: mAP$_\text{T}$ and mAP$_\text{ST}$; mAP$_\text{S}$ comes from the spans and does not change. Top: symmetric windows $\ell_p{=}\ell_b{=}\ell_a$ with uniform, linear, or exponential weights ($\gamma=0.7$). Middle: asymmetric windows $(\ell_p,\ell_b,\ell_a)$ without and with state-aware anchoring, which sets $\ell_b{=}1$ for additions and $\ell_a{=}1$ for reductions. Bottom: the decay $\gamma$ of $w(d)=e^{-\gamma d}$, and the default without the grid. The default (shaded) was set before these experiments. Best of each column with the grid in bold.}}
\label{tab:windows_sup}
\vspace{-8pt}
\begin{adjustbox}{max width=\linewidth}
\begin{tabular}{l l cc cc cc cc cc cc}
\toprule
 & & \multicolumn{4}{c}{GeoRSCLIP ViT-L/14} & \multicolumn{4}{c}{SkyCLIP ViT-L/14} & \multicolumn{4}{c}{MetaCLIP-2B ViT-L/14} \\
\cmidrule(lr){3-6}\cmidrule(lr){7-10}\cmidrule(l){11-14}
 & & \multicolumn{2}{c}{\dataset} & \multicolumn{2}{c}{\ourdataset} & \multicolumn{2}{c}{\dataset} & \multicolumn{2}{c}{\ourdataset} & \multicolumn{2}{c}{\dataset} & \multicolumn{2}{c}{\ourdataset} \\
\cmidrule(lr){3-4}\cmidrule(lr){5-6}\cmidrule(lr){7-8}\cmidrule(lr){9-10}\cmidrule(lr){11-12}\cmidrule(l){13-14}
$\ell_p{=}\ell_b{=}\ell_a$ & $w$ & mAP$_\text{T}$ & mAP$_\text{ST}$ & mAP$_\text{T}$ & mAP$_\text{ST}$ & mAP$_\text{T}$ & mAP$_\text{ST}$ & mAP$_\text{T}$ & mAP$_\text{ST}$ & mAP$_\text{T}$ & mAP$_\text{ST}$ & mAP$_\text{T}$ & mAP$_\text{ST}$ \\
\midrule
1 & -- & 81.7 & 32.7 & 60.2 & 16.0 & 81.5 & 36.9 & 56.7 & 13.6 & 82.7 & \textbf{39.5} & \textbf{56.8} & 13.3 \\
\midrule
2 & uniform & 80.9 & 28.8 & 59.0 & 14.6 & 79.7 & 33.8 & 55.0 & 12.9 & 80.6 & 34.1 & 54.8 & 12.6 \\
 & linear & 81.1 & 32.2 & 60.4 & \textbf{16.2} & 80.9 & 37.1 & 56.4 & 13.9 & 82.8 & 39.1 & 56.4 & \textbf{13.5} \\
 & exponential & 81.2 & 32.5 & 60.4 & 15.7 & 81.7 & 37.0 & 56.4 & 13.7 & 82.5 & 38.1 & 56.3 & 13.4 \\
\midrule
3 & uniform & 80.4 & 25.5 & 57.1 & 12.9 & 79.2 & 29.4 & 54.0 & 11.6 & 80.1 & 29.8 & 52.8 & 11.6 \\
 & linear & 81.1 & 30.5 & 59.8 & 15.0 & 81.5 & 35.4 & 56.3 & 13.4 & 82.3 & 36.8 & 55.8 & 13.1 \\
 & exponential & 81.7 & 30.8 & 60.0 & 15.1 & \textbf{81.8} & 35.4 & 56.6 & 13.4 & 82.7 & 36.9 & 55.9 & 13.2 \\
\midrule
$(\ell_p,\ell_b,\ell_a)$ & state-aware &  &  &  &  &  &  &  &  &  &  &  &  \\
\midrule
(3,2,3) & \xmark & 81.7 & 30.9 & 60.0 & 15.3 & \textbf{81.8} & 35.9 & 56.4 & 13.6 & 82.4 & 37.3 & 56.0 & 13.4 \\
 & \cmark & 81.6 & 31.6 & 60.3 & 15.7 & 80.9 & 36.4 & \textbf{56.8} & 13.9 & 83.0 & 38.3 & 56.2 & 13.3 \\
(3,3,2) & \xmark & 81.5 & 31.8 & 60.1 & 15.4 & 81.6 & 36.1 & 56.5 & 13.5 & 82.3 & 37.5 & 55.9 & 13.3 \\
\rowcolor{oursblue}
 & \cmark & 82.2 & 32.0 & 60.3 & 15.8 & 81.1 & 36.4 & \textbf{56.8} & 13.8 & 83.0 & 38.4 & 56.1 & 13.3 \\
\midrule
$\gamma$, (3,3,2) & state-aware &  &  &  &  &  &  &  &  &  &  &  &  \\
\midrule
0.3 & \cmark & \textbf{82.3} & 30.2 & 59.8 & 15.4 & 80.2 & 34.8 & 56.3 & 13.6 & 82.3 & 36.3 & 55.4 & 13.1 \\
0.5 & \cmark & 82.2 & 31.2 & 60.1 & 15.7 & 80.7 & 35.7 & 56.6 & 13.7 & 82.6 & 37.4 & 55.6 & 13.2 \\
\rowcolor{oursblue}
0.7 & \cmark & 82.2 & 32.0 & 60.3 & 15.8 & 81.1 & 36.4 & \textbf{56.8} & 13.8 & 83.0 & 38.4 & 56.1 & 13.3 \\
1.0 & \cmark & 81.9 & 32.6 & 60.4 & 16.0 & 81.3 & 37.3 & 56.7 & 13.9 & \textbf{83.6} & 39.2 & 56.3 & 13.4 \\
1.5 & \cmark & 82.1 & \textbf{33.1} & \textbf{60.5} & 16.1 & 81.5 & \textbf{37.6} & \textbf{56.8} & \textbf{14.0} & 83.1 & \textbf{39.5} & \textbf{56.8} & \textbf{13.5} \\
\midrule
\multicolumn{2}{l}{default, full image only} & 81.2 & 33.7 & 53.7 & 11.5 & 79.7 & 34.4 & 50.8 & 9.7 & 79.1 & 34.2 & 49.1 & 9.5 \\
\bottomrule
\end{tabular}%
\end{adjustbox}

\vspace{-12pt}
\end{table*}

\subsection{Scoring a candidate}
\label{sec:score_sup}
\begin{newtext}
These studies run on full images and report where, mAP$_\text{S}$ of the spans, which the choices of the score affect most (\Cref{tab:score_sup}).
\end{newtext}
The score must require both terms: the maximum of change and presence, or presence only, which retrieves the images that show the final state, loses 13 to 20 mAP$_\text{S}$ with every VLM. Among the means that require both, the geometric mean is the best or within 0.2 of the best in all three cases (the harmonic mean is slightly better with GeoRSCLIP and slightly worse with both MLLM embedders), while the minimum loses up to 1.9 and the arithmetic mean, the sum of Table~3 of the main paper, up to 3.2. The activation matters most for GeoRSCLIP: softplus with $\beta=5$ is 3.2 mAP$_\text{S}$ below the positive part with it, and up to 0.3 below with the MLLM embedders; a sharper softplus ($\beta=20$) and GELU come close to the positive part, and sigmoid and softplus with $\beta=1$ are the worst. The positive part is the best or within 0.2 of the best in all three cases, has no parameter, and is our default. \tealnew{Across the 14 CLIP models, it gives a higher mAP$_\text{S}$ than softplus with all of them, by 1.9 on average, and sigmoid stays close to softplus (\Cref{tab:signal_sup}).}

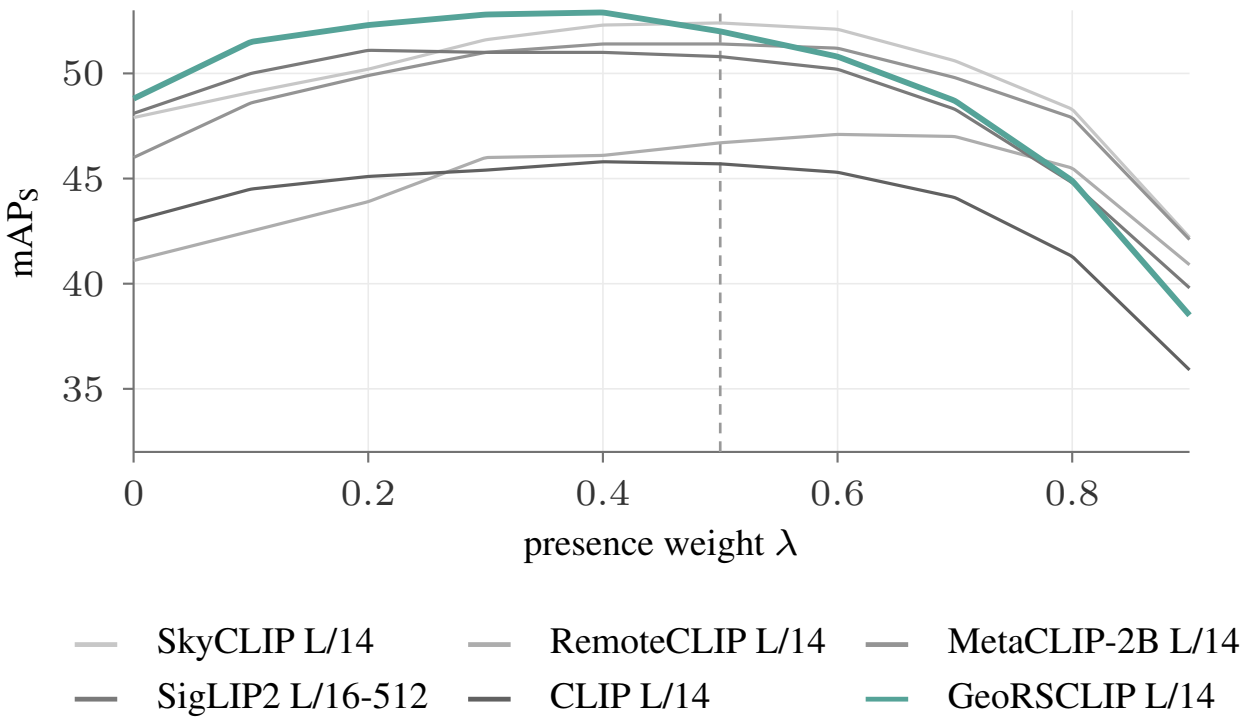
\begin{figure}[tp]
\centering
\begin{tikzpicture}
\begin{axis}[dsaxis, width=2.75in, height=1.15in, xmin=0, xmax=0.9, ymin=32, ymax=53, ytick={35,40,45,50},
  xtick={0,0.2,0.4,0.6,0.8}, xmajorgrids, clip=false, xlabel={presence weight $\lambda$}, ylabel={mAP$_\text{S}$},
  legend style={at={(0.5,-0.36)}, anchor=north, legend columns=3, column sep=5pt, row sep=0pt}, legend image code/.code={\draw[#1, line width=0.9pt] (0pt,0pt) -- (8pt,0pt);}]
  \draw[black!40, line width=0.5pt, dash pattern=on 2pt off 1.5pt] (axis cs:0.5,32) -- (axis cs:0.5,53);
  \addplot[black!22, line width=0.6pt, mark=none] coordinates {(0.0,47.9) (0.1,49.1) (0.2,50.2) (0.3,51.6) (0.4,52.3) (0.5,52.4) (0.6,52.1) (0.7,50.6) (0.8,48.3) (0.9,42.2)};
  \addlegendentry{SkyCLIP L/14}
  \addplot[black!32, line width=0.6pt, mark=none] coordinates {(0.0,41.1) (0.1,42.5) (0.2,43.9) (0.3,46.0) (0.4,46.1) (0.5,46.7) (0.6,47.1) (0.7,47.0) (0.8,45.5) (0.9,40.9)};
  \addlegendentry{RemoteCLIP L/14}
  \addplot[black!42, line width=0.6pt, mark=none] coordinates {(0.0,46.0) (0.1,48.6) (0.2,49.9) (0.3,51.0) (0.4,51.4) (0.5,51.4) (0.6,51.2) (0.7,49.8) (0.8,47.9) (0.9,42.1)};
  \addlegendentry{MetaCLIP-2B L/14}
  \addplot[black!52, line width=0.6pt, mark=none] coordinates {(0.0,48.1) (0.1,50.0) (0.2,51.1) (0.3,51.0) (0.4,51.0) (0.5,50.8) (0.6,50.2) (0.7,48.3) (0.8,44.8) (0.9,39.8)};
  \addlegendentry{SigLIP2 L/16-512}
  \addplot[black!62, line width=0.6pt, mark=none] coordinates {(0.0,43.0) (0.1,44.5) (0.2,45.1) (0.3,45.4) (0.4,45.8) (0.5,45.7) (0.6,45.3) (0.7,44.1) (0.8,41.3) (0.9,35.9)};
  \addlegendentry{CLIP L/14}
  \addplot[appleteal, line width=1.1pt, mark=none] coordinates {(0.0,48.8) (0.1,51.5) (0.2,52.3) (0.3,52.8) (0.4,52.9) (0.5,52.0) (0.6,50.8) (0.7,48.7) (0.8,44.9) (0.9,38.5)};
  \addlegendentry{GeoRSCLIP L/14}
\end{axis}
\end{tikzpicture}
\vspace{-20pt}
\caption{\textbf{Presence weight} $\lambda$ of the span score \tealnew{on full images}, on \dataset; $\lambda{=}0$ uses the change term only. Dashed: our default, 0.5, not tuned on either dataset.}
\label{fig:presence_sup}
\vspace{-8pt}
\end{figure}

\paragraph{Weights.}
The presence weight $\lambda$ trades the change of a curve against the state it ends in (\Cref{fig:presence_sup}): our default of 0.5, not tuned on either dataset, is within 0.9 mAP$_\text{S}$ of the best weight with each of the six VLMs.

\begin{table}[tp]
\centering
\caption{\tealnew{\textbf{Scoring a candidate}, on full images: how the change term $c$ and the presence term $p$ are combined, and their activation; mAP$_\text{S}$ of the spans on \dataset.}}
\label{tab:score_sup}
\vspace{-8pt}
\begin{adjustbox}{max width=\linewidth}
\begin{tabular}{l ccc}
\toprule
& GeoRSCLIP L/14 & WeMM-Emb.\ 9B & Qwen3-VL-Emb.\ 8B \\
\midrule
\multicolumn{4}{l}{\textit{Combination of change $c$ and presence $p$}} \\
\rowcolor{oursblue}
geometric mean $\sqrt{cp}$ & 52.0 & 54.8 & 49.1 \\
arithmetic mean & 48.8 & 54.1 & 48.0 \\
harmonic mean & 52.2 & 54.5 & 48.6 \\
minimum & 51.2 & 52.9 & 47.6 \\
maximum & 35.6 & 40.2 & 35.9 \\
change only & 48.8 & 49.8 & 45.9 \\
presence only & 32.3 & 37.9 & 35.1 \\
\midrule
\multicolumn{4}{l}{\textit{Activation of both terms}} \\
\rowcolor{oursblue}
$[\cdot]_+$ & 52.0 & 54.8 & 49.1 \\
softplus, $\beta{=}1$ & 47.9 & 54.2 & 48.4 \\
softplus, $\beta{=}5$ & 48.8 & 54.5 & 49.1 \\
softplus, $\beta{=}20$ & 51.2 & 54.7 & 49.3 \\
sigmoid & 47.6 & 54.3 & 48.5 \\
GELU & 51.9 & 54.8 & 49.2 \\
\bottomrule
\end{tabular}%
\end{adjustbox}

\vspace{-12pt}
\end{table}

\begin{table*}[tp]
\centering
\caption{\tealnew{\textbf{Signal and activation}, on full images: mAP$_\text{S}$ of the spans on \dataset with the 14 CLIP models. Default: text centering and the positive part $[\cdot]_+$, the best with every model. Each other column changes one of the two: raw similarities or intra-sequence normalization ($z$-score) instead of text centering, sigmoid or softplus ($\beta{=}5$) instead of the positive part.}}
\label{tab:signal_sup}
\vspace{-8pt}
\begin{adjustbox}{max width=\linewidth}
\begin{tabular}{l l cc cc c}
\toprule
& & \multicolumn{2}{c}{Signal} & \multicolumn{2}{c}{Activation} & \\
\cmidrule(lr){3-4}\cmidrule(lr){5-6}
Model & Arch. & raw & intra-seq.\ norm. & sigmoid & softplus, $\beta{=}5$ & Default \\
\midrule
CLIP & ViT-B/16 & 27.0 & 37.3 & 36.4 & 36.7 & \textbf{37.8} \\
 & ViT-L/14 & 33.7 & 43.9 & 43.5 & 43.7 & \textbf{45.7} \\
SigLIP & ViT-B/16 & 34.4 & 39.0 & 41.2 & 41.6 & \textbf{43.5} \\
 & ViT-L/16-256 & 35.2 & 43.1 & 43.8 & 44.0 & \textbf{45.3} \\
SigLIP2 & ViT-B/16 & 35.6 & 40.7 & 45.3 & 45.6 & \textbf{46.6} \\
 & ViT-L/16-256 & 35.6 & 48.0 & 48.2 & 48.6 & \textbf{50.9} \\
 & ViT-L/16-512 & 38.7 & 47.5 & 48.1 & 48.4 & \textbf{50.8} \\
MetaCLIP-2B & ViT-B/16 & 34.3 & 44.4 & 43.5 & 43.9 & \textbf{46.4} \\
 & ViT-L/14 & 39.8 & 48.8 & 49.5 & 49.8 & \textbf{51.4} \\
\midrule
RemoteCLIP & ViT-L/14 & 20.6 & 44.3 & 46.0 & 46.0 & \textbf{46.7} \\
GeoRSCLIP & ViT-B/32 & 31.1 & 45.5 & 45.7 & 46.1 & \textbf{48.1} \\
 & ViT-L/14 & 36.3 & 48.4 & 47.6 & 48.8 & \textbf{52.0} \\
LAION-RS-CLIP & ViT-L/14 & 42.5 & 47.7 & 49.1 & 49.4 & \textbf{51.8} \\
SkyCLIP & ViT-L/14 & 41.8 & 49.2 & 50.0 & 50.2 & \textbf{52.4} \\
\bottomrule
\end{tabular}
\end{adjustbox}

\vspace{-8pt}
\end{table*}

\subsection{Text side}
\label{sec:text_sup}
\begin{table}[tp]
\centering
\caption{\textbf{What centering needs, and how states are worded}, on \dataset, on full images: the terms whose mean centering removes (Equation~(2) of the main paper), and each state written as its name, as a synonym, or with more words that keep its meaning (mean $\pm$ std over three rewrites). $^\dagger$Needs all queries in advance.}
\label{tab:robust_sup}
\vspace{-8pt}
\providecommand{\tealnew}[1]{\textcolor{appleteal}{#1}} %
\begin{adjustbox}{max width=\linewidth}
\begin{tabular}{l cc cc}
\toprule
& \multicolumn{2}{c}{GeoRSCLIP ViT-L/14} & \multicolumn{2}{c}{WeMM-Emb.\ 9B} \\
\cmidrule(lr){2-3}\cmidrule(l){4-5}
& mAP$_\text{S}$ & mAP$_\text{ST}$ & mAP$_\text{S}$ & mAP$_\text{ST}$ \\
\midrule
\multicolumn{5}{l}{\textit{Centering with the mean of}} \\
no terms (no centering) & 36.3 & \fcpnew{20.3} & 42.9 & \fcpnew{24.7} \\
10 remote-sensing terms & 50.8 & \fcpnew{32.3} & 53.9 & \fcpnew{34.7} \\
100 remote-sensing terms & 51.9 & \fcpnew{33.6} & 54.5 & \fcpnew{35.5} \\
\rowcolor{oursblue}
1,000 remote-sensing terms & 52.0 & \fcpnew{33.7} & 54.8 & \fcpnew{35.8} \\
1,000 ImageNet classes & 53.2 & \fcpnew{33.7} & 54.1 & \fcpnew{35.0} \\
the 19 states of the 32 queries$^\dagger$ & 53.0 & \fcpnew{32.8} & 55.4 & \fcpnew{35.8} \\
\midrule
\multicolumn{5}{l}{\textit{Each state written as}} \\
\rowcolor{oursblue}
its name & 52.0 & \fcpnew{33.7} & 54.8 & \fcpnew{35.8} \\
a synonym & 48.3\,$\pm$\,0.7 & \fcpnew{30.5\,$\pm$\,0.2} & 53.5\,$\pm$\,0.7 & \fcpnew{34.9\,$\pm$\,0.7} \\
a phrase (4--8 words) & 50.0\,$\pm$\,1.4 & \fcpnew{30.8\,$\pm$\,1.7} & 52.7\,$\pm$\,1.9 & \fcpnew{33.9\,$\pm$\,1.9} \\
a description (15--25 words) & 45.2\,$\pm$\,0.9 & \fcpnew{27.6\,$\pm$\,1.7} & 52.2\,$\pm$\,1.3 & \fcpnew{33.4\,$\pm$\,1.2} \\
\bottomrule
\end{tabular}%
\end{adjustbox}

\vspace{-6pt}
\end{table}

\paragraph{Centering corpus.}
Centering removes a direction shared by all text, so the corpus hardly matters (\Cref{tab:robust_sup}). With WeMM-Emb.\ 9B, every corpus we tried gives 53.9 to 55.4 mAP$_\text{S}$, against 42.9 without centering; with GeoRSCLIP, 50.8 to 53.2 against 36.3. The mean of 10 random remote-sensing terms already brings most of the gain. ImageNet classes help GeoRSCLIP more than our corpus does, but not WeMM-Emb.\ 9B, and we keep our corpus.

\paragraph{Wording.}
Users word the same state in many ways, and \mtcs keeps most of its accuracy when every state is rewritten without changing what it means (\Cref{tab:robust_sup}): with WeMM-Emb.\ 9B, rewording costs 1.3 to 2.6 mAP$_\text{S}$, and the average of the three synonyms of each state is as good as its name (54.8 for both). GeoRSCLIP, a CLIP model, is more sensitive: synonyms cost it 3.6 mAP$_\text{S}$ and descriptions 6.8. With the grid, rewording costs GeoRSCLIP 2.9 to 6.0 mAP$_\text{S}$ on \dataset and 0.8 to 2.2 on \ourdataset. More words help neither model: the best query names each state briefly.

\paragraph{Rewrites.}
For \Cref{tab:robust_sup}, every state of the queries of both datasets is rewritten in three ways, three times each, without changing what it means: a synonym of one to three words that avoids the original words where a true synonym exists (\emph{solar park}, \emph{photovoltaic farm}, \emph{photovoltaic plant} for \emph{solar farm}); a phrase of four to eight words that keeps the name (\emph{solar farm with rows of panels}); and a description of 15 to 25 words that keeps the name and describes what every instance looks like from above. Rewrites may not narrow the state (\emph{residential building} for \emph{building}), widen it (\emph{infrastructure} for \emph{road}), or name a related but different thing (\emph{solar power station} for \emph{rooftop solar}, \emph{fish pond} for \emph{swimming pool}). An open MLLM, Qwen3-VL 8B, given these rules, still drifted (\emph{gridiron field} for \emph{football field}, \emph{clay court} for \emph{brown court}), so the rewrites were written with Claude Opus 5.5 (Anthropic) under the same rules and checked by an author; we release them with the code. Each rewrite replaces the state in the same prompt templates, and its embedding is centered with the same corpus mean.

\begin{table}[tp]
\centering
\caption{\textbf{Finer and coarser terms.} Pairs of queries that differ in one state, one finer than the other, \eg, \emph{forest reduced} and \emph{vegetation reduced} (12 pairs on \ourdataset, 5 on \dataset): mAP$_\text{S}$ of each ground truth when the query names the state with the finer or the coarser term. GeoRSCLIP ViT-L/14.}
\label{tab:term_level_sup}
\vspace{-8pt}
\begin{adjustbox}{max width=\linewidth}
\begin{tabular}{@{}l cc cc@{}}
\toprule
& \multicolumn{2}{c}{\ourdataset} & \multicolumn{2}{c}{\dataset} \\
\cmidrule(lr){2-3}\cmidrule(l){4-5}
Ground truth of the & finer term & coarser term & finer term & coarser term \\
\midrule
finer state & \textbf{26.0} & 18.3 & \textbf{55.6} & 25.9 \\
coarser state & 52.4 & \textbf{53.7} & 48.5 & \textbf{49.6} \\
\bottomrule
\end{tabular}
\end{adjustbox}

\vspace{-6pt}
\end{table}

\paragraph{Finer and coarser terms.}
Both datasets have queries whose states are nested, \eg, \emph{forest} within \emph{vegetation}, each with its own ground truth. \mtcs tells the two levels apart (\Cref{tab:term_level_sup}): the finer ground truth is found better with the finer term in all 17 pairs, by 7.7 mAP$_\text{S}$ on average on \ourdataset and by 29.7 on \dataset. The coarser ground truth is found about as well with either term, since the finer state is often most of the coarser one.

\begin{table}[tp]
\centering
\caption{\tealnew{\textbf{Contextualized states}, on full images: each state as the mean embedding of its bare name and of its name in generic or specific contexts, with the corpus mean or a contextualized one for centering; mAP$_\text{S}$ of the spans on \dataset.}}
\label{tab:context_sup}
\vspace{-8pt}
\begin{adjustbox}{max width=\linewidth}
\begin{tabular}{l ccc}
\toprule
& GeoRSCLIP L/14 & WeMM-Emb.\ 9B & Qwen3-VL-Emb.\ 8B \\
\midrule
\rowcolor{oursblue}
each state as its name (default) & 52.0 & 54.8 & 49.1 \\
+ 20 generic contexts & 50.2 & 54.3 & 47.7 \\
\quad and contextualized centering & 51.4 & 54.9 & 48.1 \\
+ 12 specific contexts & 49.6 & 54.5 & 49.0 \\
+ both & 49.8 & 54.8 & 48.9 \\
\quad and contextualized centering & 51.7 & 55.3 & 49.5 \\
\bottomrule
\end{tabular}%
\end{adjustbox}

\vspace{-12pt}
\end{table}

\paragraph{Contextualized states.}
BASIC~\cite{psomas2025instance} represents a text query by the mean of its embeddings in many contexts. We represented each state likewise, by the mean embedding of its bare name and of its name followed by contexts, before centering (\Cref{tab:context_sup}): 20 generic contexts that name no state (\emph{viewed from above}, \emph{on a cloudy day}, \emph{at the edge of the image}), 12 contexts specific to each state (\emph{construction site with excavators and dump trucks}, \emph{construction site surrounded by piles of dirt}), or both. Generic contexts add a direction shared by all states that the corpus mean does not remove, and they hurt every VLM; a contextualized centering mean, taken over 100 corpus terms in the same generic contexts, recovers most of the loss with GeoRSCLIP and WeMM-Emb.\ 9B, but only a third with Qwen3-VL-Emb.\ 8B. Specific contexts hurt GeoRSCLIP and change the MLLM embedders by less than half a point. \tealnew{The best variant, both kinds of contexts with contextualized centering, adds 0.4 to 0.5 mAP$_\text{S}$ with the MLLM embedders and costs GeoRSCLIP 0.3, while every state needs 33 texts instead of one:} embedding the contextualized states of both datasets and the centering texts took 20 minutes with Qwen3-VL-Emb.\ 8B and 77 with WeMM-Emb.\ 9B on one GPU. We keep one text per state. The contexts were written with Claude Opus 5.5 (Anthropic); we release them with the code.

\subsection{Chain queries}
\label{sec:chains_sup}
A transition names two states, and the region may pass through a third one that the query does not name (Section~3 of the main paper). A \emph{chain query} names it: $q=(s_1,s_2,s_3)$ asks for a region that shows $s_1$, then $s_2$, then $s_3$, \eg, \emph{vegetation to construction site to building}. Chain queries take the task one step further, and both datasets already hold their ground truth. We ask whether \mtcs can answer them as it is, and how much harder they are.

\begin{figure}[tp]
\centering
\input{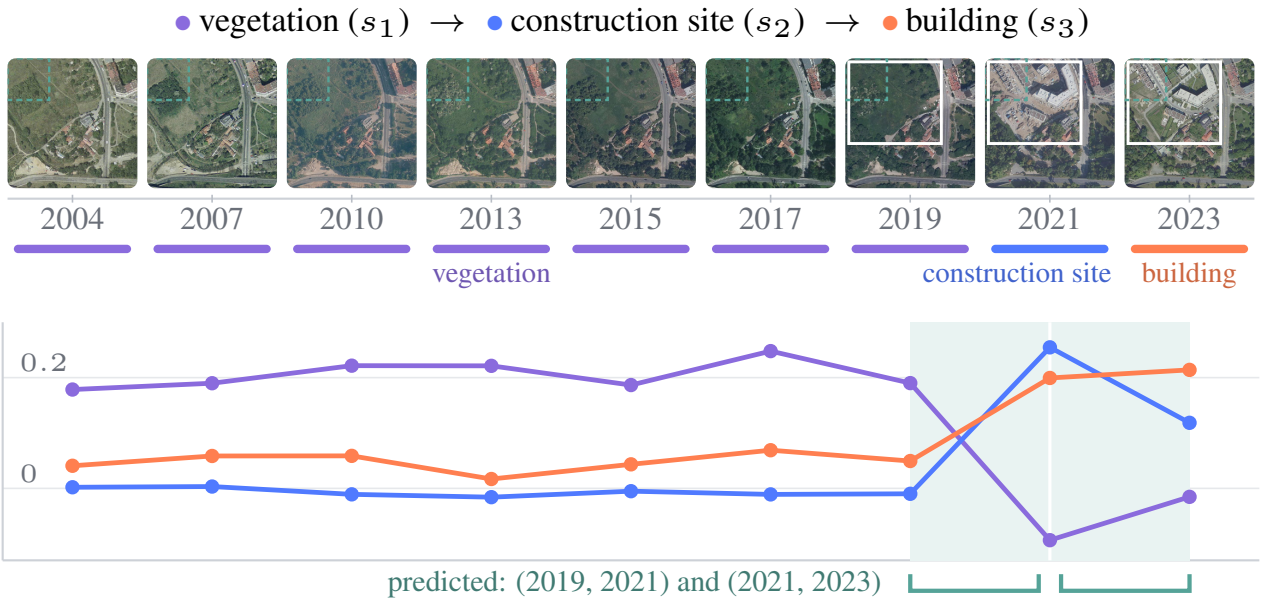}
\vspace{-16pt}
\caption{\textbf{A chain query on \ourdataset:} \emph{vegetation $\rightarrow$ construction site $\rightarrow$ building}. The region (white box) is a meadow until 2019, a construction site in 2021, and a residential block in 2023. The curves are the similarities of the three states in the grid cell with the highest score (dashed), with GeoRSCLIP ViT-L/14. \mtcs pairs the change into the construction site with the change out of it, and predicts both intervals exactly. Map base: Archival Orthophoto of the Czech Republic, 2004--2023 \copyright\ \v{C}\'UZK.}
\label{fig:chain_sup}
\vspace{-8pt}
\end{figure}

\begin{table*}[tp]
\centering
\caption{\textbf{Chain queries} $(s_1,s_2,s_3)$: mAP (\%) of where (S), when (T), and both (ST), over the chains with three different states ($A{\rightarrow}B{\rightarrow}C$) and over those that return to the first state or to a state that overlaps it (number of chains in parentheses). Chance: random scores, 20 runs. The first four methods of each VLM are transition queries of the main paper or their unordered pair; \emph{ends only} does not exist for a return.}
\label{tab:chains_sup}
\vspace{-8pt}
\begin{adjustbox}{max width=\linewidth}
\begin{tabular}{@{}l ccc ccc c ccc ccc@{}}
\toprule
& \multicolumn{6}{c}{\ourdataset} & & \multicolumn{6}{c}{\dataset} \\
\cmidrule(lr){2-7}\cmidrule(l){9-14}
& \multicolumn{3}{c}{$A{\rightarrow}B{\rightarrow}C$ (78)} & \multicolumn{3}{c}{returns (71)} & & \multicolumn{3}{c}{$A{\rightarrow}B{\rightarrow}C$ (35)} & \multicolumn{3}{c}{returns (18)} \\
\cmidrule(lr){2-4}\cmidrule(lr){5-7}\cmidrule(lr){9-11}\cmidrule(l){12-14}
& S & T & ST & S & T & ST & & S & T & ST & S & T & ST \\
\midrule
Chance & 2.8 & 13.4 & 0.12 & 3.9 & 12.5 & 0.15 &  & 1.6 & 47.8 & 0.18 & 1.8 & 42.2 & 0.21 \\
\midrule
\multicolumn{14}{@{}l}{\textit{GeoRSCLIP ViT-L/14}} \\
First change only, $(s_1,s_2)$ & 8.0 & 19.1 & 0.6 & 10.8 & 17.1 & 0.9 &  & 11.7 & 61.1 & 1.6 & 11.2 & 49.9 & 1.6 \\
Second change only, $(s_2,s_3)$ & 7.5 & 25.0 & 0.8 & 9.5 & 23.7 & 1.0 &  & 14.1 & 56.5 & 2.4 & 12.7 & 53.7 & 2.3 \\
Ends only, $(s_1,s_3)$ & 9.1 & 32.2 & 1.9 & -- & -- & -- &  & 23.0 & 66.6 & 9.4 & -- & -- & -- \\
Both changes, any order & 9.1 & 18.2 & 0.6 & 13.0 & 15.5 & 1.0 &  & 23.9 & 41.1 & 4.0 & 16.9 & 38.4 & 2.4 \\
\rowcolor{oursblue}
\mtcs, chain & 10.0 & 31.0 & 1.4 & 13.5 & 29.5 & 1.8 &  & 24.8 & 71.0 & 8.4 & 22.4 & 65.7 & 6.6 \\
\quad one step per change & -- & 42.8 & 2.8 & -- & 44.4 & 3.7 &  & -- & 77.9 & 13.3 & -- & 73.7 & 11.3 \\
\quad full image only & 7.9 & 24.9 & 0.9 & 11.4 & 23.9 & 1.4 &  & 24.8 & 71.2 & 8.8 & 21.7 & 66.5 & 7.3 \\
\midrule
\multicolumn{14}{@{}l}{\textit{WeMM-Emb.\ 9B}} \\
First change only, $(s_1,s_2)$ & 8.6 & 19.1 & 0.8 & 11.3 & 17.4 & 0.8 &  & 14.1 & 62.2 & 3.2 & 13.6 & 51.7 & 1.4 \\
Second change only, $(s_2,s_3)$ & 7.6 & 25.0 & 0.5 & 10.1 & 24.7 & 1.3 &  & 14.9 & 59.3 & 3.4 & 13.2 & 55.3 & 3.4 \\
Ends only, $(s_1,s_3)$ & 9.4 & 30.6 & 1.8 & -- & -- & -- &  & 24.7 & 68.6 & 11.8 & -- & -- & -- \\
Both changes, any order & 10.1 & 19.3 & 0.7 & 13.5 & 20.5 & 1.4 &  & 28.7 & 46.5 & 6.9 & 24.4 & 38.6 & 2.6 \\
\rowcolor{oursblue}
\mtcs, chain & 10.5 & 31.4 & 1.4 & 14.0 & 32.2 & 2.3 &  & 29.6 & 72.7 & 11.4 & 29.0 & 65.7 & 8.9 \\
\quad one step per change & -- & 43.0 & 2.9 & -- & 46.7 & 4.7 &  & -- & 77.7 & 16.8 & -- & 73.1 & 11.9 \\
\quad full image only & 8.4 & 26.3 & 1.1 & 11.3 & 26.5 & 1.8 &  & 26.4 & 70.3 & 11.7 & 25.7 & 64.6 & 8.0 \\
\bottomrule
\end{tabular}
\end{adjustbox}

\vspace{-12pt}
\end{table*}

\paragraph{Both datasets already support chain queries.}
The ground truth needs no new annotation: a track records the state of its region in every image, so it answers a query of any number of states. A track answers a chain if an interval of the transition $(s_1,s_2)$ is followed by an interval of $(s_2,s_3)$ and the region shows $s_2$ in every image between them. The answer in time is this pair of intervals, and a candidate pair is correct if each of its four images is within $\delta$ of the ground truth. The states are those of the queries of each dataset, so no vocabulary is added, and the three tasks and their metrics are unchanged. As for the queries of \ourdataset, we keep the chains with at least five positive locations: 149 on \ourdataset and 53 on \dataset. Of these, 78 and 35 have three different states, and the rest return, \eg, \emph{vegetation to cleared land to vegetation}. Nine images give 210 candidate pairs of intervals, against 36 candidates for a transition.

\paragraph{\mtcs on a chain.}
The scores of the main paper are unchanged. A candidate pair of intervals, the second starting no earlier than the first ends, is scored for \emph{where} by the geometric mean of the span scores of its two transitions, and for \emph{when} by the mean of their step scores. The grid vote is applied to the pair, so both changes must show in the same cell or on the full image (\Cref{fig:chain_sup}).

\paragraph{Chains are found far above chance, yet far below a single transition.}
Over all chains, \mtcs with GeoRSCLIP reaches 11.7 mAP$_\text{S}$, 30.3 mAP$_\text{T}$, and 1.6 mAP$_\text{ST}$ on \ourdataset, against 3.3, 13.0, and 0.1 by chance, and 24.0, 69.2, and 7.8 on \dataset, against 1.7, 45.9, and 0.2. With WeMM-Emb.\ 9B it reaches 12.2, 31.8, and 1.8 on \ourdataset and 29.4, 70.3, and 10.6 on \dataset (\Cref{tab:chains_sup} splits the chains by pattern). However, the two transitions of a chain, asked as separate queries, reach 38.4 and 36.2 mAP$_\text{S}$ on \ourdataset and 39.9 and 42.9 on \dataset with GeoRSCLIP. A chain is rarer than each of its transitions and has six times more candidates, and both make it harder.

\paragraph{The order matters most for when.}
Each change alone finds a chain poorly. Scoring both without their order loses little in \emph{where} (10.9 against 11.7 mAP$_\text{S}$ on \ourdataset with GeoRSCLIP) but almost half of \emph{when} (16.9 against 30.3 mAP$_\text{T}$), and the same holds with WeMM-Emb.\ 9B.

\paragraph{The intermediate state adds less than the order.}
The transition $(s_1,s_3)$ ignores $s_2$. On the chains with three different states, it is 0.9 to 4.9 mAP$_\text{S}$ below the chain over the two datasets and VLMs, but 0.3 to 1.0 mAP$_\text{ST}$ above it. In two thirds of the chains of the ground truth, the intermediate state lasts a single image, so the two ends already fix the answer. Naming it helps when it is distinctive, \eg, 48.2 against 38.9 mAP$_\text{S}$ for \emph{vegetation to construction site to building} on \ourdataset with GeoRSCLIP. A return has no such transition, and only a chain query can ask for it.

\paragraph{One step per change.}
As for a transition (\Cref{tab:twostep_sup}), a variant that lets each change take a single step is more precise, 43.6 against 30.3 mAP$_\text{T}$ on \ourdataset with GeoRSCLIP, since 82\% of the chains consist of two single steps there; it cannot output the others.

\paragraph{Chains remain open.}
A location may show both transitions without the chain, in the wrong order or in two different regions. With GeoRSCLIP, \mtcs ranks a positive location above such a location in only 56.0\% of the pairs on \ourdataset and 65.3\% on \dataset, where 50\% is chance (55.1\% and 68.8\% with WeMM-Emb.\ 9B). Its curves measure how much an image or a cell looks like a state, not which region changed, so two regions can fake a chain. Its top candidate is the exact pair of intervals at 12.5\% of the positive locations of \ourdataset and 36.8\% of those of \dataset. The task thus goes beyond a single change. Both datasets evaluate chain queries as they are, and \mtcs gives a first reference; closing the gap calls for curves of regions rather than of cells, which we leave to future work.

\subsection{Retrieval-augmented \mtcs}
\label{sec:memory_sup}
\mtcs reads every state from text alone. Yet an archive rarely comes alone: other datasets hold labeled changes, a user may label part of the archive, and the same region is imaged far more often than any benchmark holds. Can \mtcs leverage such an external memory, without any training? We let the memory vote, in three ways. Each retrieves from the memory, turns what it finds into a second score for every candidate, and combines it with the score of \mtcs as the grid combines its views (Equation~(7) of the main paper): after a z-score over the candidates of the query. We report two weightings. The \emph{two-way} vote gives \mtcs and the memory equal weights,
\begin{equation}
\hat{S}_{\text{mem}}=\tfrac{1}{2}\,z\big(\hat{S}\big)+\tfrac{1}{2}\,z\big(\hat{S}'\big),
\label{eq:memory_vote_sup}
\end{equation}
where $\hat{S}$ is the score of \mtcs with the grid and $\hat{S}'$ the score that the memory gives, computed on the same views and merged in the same way. The \emph{three-way} vote gives one equal vote to each of the full image, the cells, and the memory,
\begin{equation}
\hat{S}_{\text{mem}}=\tfrac{1}{3}\,z\big(S_0\big)+\tfrac{1}{3}\,z\big(\max_r S_r\big)+\tfrac{1}{3}\,z\big(\hat{S}'\big),
\label{eq:memory_vote3_sup}
\end{equation}
with $S_0$ and $S_r$ the scores of \mtcs on the full image and on cell $r$, as in Equation~(7). We fixed the methods, the memories, and every constant, including both weightings, before running them.

\paragraph{Memories.}
\emph{Another dataset}: the labeled tracks of \ourdataset when testing on \dataset, and vice versa; states are matched by name, so a query whose states the other dataset never shows gets no help. \emph{Labels of the same archive}: a random part of the test dataset is labeled and serves as memory, and \mtcs is evaluated on the rest; on \ourdataset we label blocks of $4{\times}4$ tiles, so that no test tile has a labeled tile next to it. \emph{Unlabeled sequences of the same region}: 35,588 sequences (321,117 images) of the Czech orthophoto collection from which \ourdataset was drawn, none within four tiles of a location of \ourdataset; no label of them is read.

\paragraph{Prototypes: what a state looks like.}
Text says what a state is; labeled images show what it looks like in this imagery. Let $\mathcal{M}_s$ be the memory images that show state $s$: the grid cell on the box of a track on \ourdataset, and the full image on \dataset, which has no boxes. The \emph{prototype} of $s$ is their mean embedding, centered by the mean $\bar{\mathbf{f}}$ of all memory images,
\begin{equation}
\mathbf{p}_s=\operatorname{norm}\Big(\tfrac{1}{|\mathcal{M}_s|}\textstyle\sum_{m\in\mathcal{M}_s}\mathbf{f}_m-\bar{\mathbf{f}}\Big),
\label{eq:prototype_sup}
\end{equation}
the image-side counterpart of a centered text embedding. Replacing $\mathbf{g}_s-\bar{\mathbf{g}}$ by $\mathbf{p}_s$ in Equation~(2) of the main paper gives a second curve per state, $\rho^{\text{img}}_s(t)=\cos\big(\mathbf{f}^t-\bar{\mathbf{f}},\,\mathbf{p}_s\big)$. \mtcs runs unchanged on these curves, with spans, steps, and the grid, and its score is $\hat{S}'$ in \Cref{eq:memory_vote_sup,eq:memory_vote3_sup}.

\paragraph{Neighbor vote: which past changes look alike.}
Prototypes describe states; the neighbor vote compares changes directly. A candidate interval from $t_b$ to $t_a$ on a view is described by the direction in which its embedding moves,
\begin{equation}
\mathbf{d}=\operatorname{norm}\big(\mathbf{f}^{t_a}-\mathbf{f}^{t_b}\big),
\label{eq:change_descriptor_sup}
\end{equation}
so that an addition and a reduction point in opposite directions. The memory holds this descriptor for every annotated change, labeled with the queries it answers, together with 5,000 random intervals without any change. The candidate retrieves its $k{=}10$ nearest memory entries $\mathcal{N}(\mathbf{d})$, which vote for query $q$ with their cosine similarity $w_j=\big[\cos(\mathbf{d},\mathbf{d}_j)\big]_+$,
\begin{equation}
V_q(\mathbf{d})=\frac{\sum_{j\in\mathcal{N}(\mathbf{d})}w_j\,\mathbf{1}[\,j\text{ answers }q\,]}{\sum_{j\in\mathcal{N}(\mathbf{d})}w_j}.
\label{eq:neighbor_vote_sup}
\end{equation}
A candidate that resembles changes of the query gets a high vote; one that resembles other changes, or no change at all, gets a low one. The vote is computed on every view, merged over the views as in the grid, and serves as $\hat{S}'$.

\paragraph{Calibration: how much a place varies anyway.}
Unlabeled sequences carry no states, but they show how much the similarity to a state varies where nothing changes, with seasons, light, and sensors. Calibration measures every change against this variation. For each location, we retrieve the ten memory sequences that look most alike, by the cosine of their mean image embeddings, and take $\sigma_s$, the standard deviation of the steps $\rho_s(t)-\rho_s(t{-}1)$ of the curve of $s$ over them. The change term (Equation~(3) of the main paper) is then divided by $\sigma_s+\epsilon_s$, where $\epsilon_s$, the median of $\sigma_s$ over the memory, keeps the division stable. Calibration modifies the score of \mtcs instead of adding one.

\paragraph{Protocol.}
A query keeps the score of \mtcs when the memory holds fewer than five images (prototypes) or annotated changes (neighbor vote) of its states, so the vocabulary stays open. We test differences with a paired bootstrap over queries (1,000 resamples).

\begin{table}[tp]
\centering
\caption{\textbf{\mtcs with a memory that holds no label of the test dataset}, mAP (\%). \emph{Other dataset}: the labeled tracks of \ourdataset for \dataset and vice versa. \emph{Unlabeled}: 35,588 sequences of the Czech orthophoto collection away from \ourdataset; calibration is compared with \mtcs on the full image, and with the grid for GeoRSCLIP only. Two-way / three-way: the vote of \Cref{eq:memory_vote_sup} / \Cref{eq:memory_vote3_sup}. Bold / italic: the 95\% bootstrap interval of the difference to \mtcs, over queries, is above / below zero.}
\label{tab:memory_sup}
\vspace{-8pt}
\begin{adjustbox}{max width=\linewidth}
\begin{tabular}{@{}l ccc ccc@{}}
\toprule
& \multicolumn{3}{c}{\dataset, mAP} & \multicolumn{3}{c}{\ourdataset, mAP} \\
\cmidrule(lr){2-4}\cmidrule(l){5-7}
& S & T & ST & S & T & ST \\
\midrule
\multicolumn{7}{@{}l}{\textit{GeoRSCLIP ViT-L/14}} \\
\rowcolor{oursblue}
\mtcs & 51.3 & 82.2 & 32.0 & 40.6 & 60.3 & 15.8 \\
\multicolumn{7}{@{}l}{\quad\textit{other dataset}} \\
\qquad + prototypes, two-way & 51.9 & 81.8 & 30.6 & 40.2 & \textit{59.0} & 15.3 \\
\qquad + prototypes, three-way & 52.4 & 82.2 & 31.6 & 40.8 & 59.8 & 15.8 \\
\qquad + neighbor vote, two-way & 51.4 & 81.9 & 32.1 & 40.3 & 60.8 & \textbf{16.6} \\
\qquad + neighbor vote, three-way & 52.3 & 82.7 & 33.0 & 40.9 & \textbf{61.2} & \textbf{16.7} \\
\quad + calibration, unlabeled & 50.9 & 82.1 & 31.7 & \textit{40.2} & 60.3 & 15.8 \\
\mtcs, full image & 52.0 & 81.2 & 33.7 & 35.1 & 53.7 & 11.5 \\
\quad + calibration, unlabeled & 51.9 & 81.2 & 33.9 & \textit{34.2} & 53.7 & 11.5 \\
\midrule
\multicolumn{7}{@{}l}{\textit{WeMM-Emb.\ 9B}} \\
\rowcolor{oursblue}
\mtcs & 56.3 & 83.3 & 36.3 & 40.4 & 60.3 & 15.9 \\
\multicolumn{7}{@{}l}{\quad\textit{other dataset}} \\
\qquad + prototypes, two-way & 57.9 & 83.2 & 35.9 & 41.0 & 60.2 & 15.7 \\
\qquad + prototypes, three-way & \textbf{58.4} & 83.7 & 37.2 & \textbf{41.1} & 60.5 & 15.9 \\
\qquad + neighbor vote, two-way & 56.1 & 82.6 & 36.0 & 40.1 & 60.4 & \textbf{16.8} \\
\qquad + neighbor vote, three-way & 57.6 & 83.1 & 37.5 & 40.7 & 60.9 & \textbf{17.1} \\
\mtcs, full image & 54.8 & 81.0 & 35.8 & 35.9 & 54.8 & 12.5 \\
\quad + calibration, unlabeled & \textit{51.8} & 81.1 & \textit{33.6} & 35.8 & 54.8 & 12.5 \\
\bottomrule
\end{tabular}
\end{adjustbox}

\vspace{-12pt}
\end{table}

\begin{figure}[tp]
\centering
\begin{tikzpicture}
\pgfplotsset{
  fracax/.style={
    width=0.34\linewidth, height=2.4cm, scale only axis,
    axis lines*=left, axis line style={black!55, line width=0.4pt}, tick style={black!55, line width=0.4pt},
    major tick length=2pt, tick align=outside, tick label style={font=\scriptsize, text=black!80},
    label style={font=\scriptsize}, title style={font=\footnotesize, yshift=-2pt},
    xmin=5, xmax=55, xtick={10,25,50}, xticklabels={10\%,25\%,50\%},
    ymajorgrids, grid style={black!8, line width=0.3pt},
    extra y ticks={0}, extra y tick style={grid=major, grid style={black!45, line width=0.4pt}, tick label style={opacity=0}},
  },
  fracline/.style={line width=0.9pt, mark=*, mark size=1.3pt, mark options={solid, draw=white, line width=0.25pt},
    error bars/.cd, y dir=both, y explicit, error bar style={line width=0.5pt, solid}, error mark options={rotate=90, mark size=1.5pt, line width=0.5pt}},
}
\begin{groupplot}[group style={group size=2 by 2, horizontal sep=0.85cm, vertical sep=0.75cm, xlabels at=edge bottom, xticklabels at=edge bottom}, fracax, xlabel={labeled fraction}]
\nextgroupplot[title={\dataset, two-way}, ylabel={$\Delta$ mAP$_\text{ST}$}, ymin=0, ymax=9]
\addplot+[appleteal, xshift=-1.2pt, fracline] table[x=f, y=i1geo, y error=i1geosd, col sep=comma]{csvs_supp/memory_frac_fce.csv};
\addplot+[appleteal, dashed, xshift=-0.4pt, fracline] table[x=f, y=i1wemm, y error=i1wemmsd, col sep=comma]{csvs_supp/memory_frac_fce.csv};
\addplot+[appleblue, xshift=0.4pt, fracline] table[x=f, y=i2geo, y error=i2geosd, col sep=comma]{csvs_supp/memory_frac_fce.csv};
\addplot+[appleblue, dashed, xshift=1.2pt, fracline] table[x=f, y=i2wemm, y error=i2wemmsd, col sep=comma]{csvs_supp/memory_frac_fce.csv};
\nextgroupplot[title={\ourdataset, two-way}, ymin=-0.6, ymax=3]
\addplot+[appleteal, xshift=-1.2pt, fracline] table[x=f, y=i1geo, y error=i1geosd, col sep=comma]{csvs_supp/memory_frac_fcp.csv};
\addplot+[appleteal, dashed, xshift=-0.4pt, fracline] table[x=f, y=i1wemm, y error=i1wemmsd, col sep=comma]{csvs_supp/memory_frac_fcp.csv};
\addplot+[appleblue, xshift=0.4pt, fracline] table[x=f, y=i2geo, y error=i2geosd, col sep=comma]{csvs_supp/memory_frac_fcp.csv};
\addplot+[appleblue, dashed, xshift=1.2pt, fracline] table[x=f, y=i2wemm, y error=i2wemmsd, col sep=comma]{csvs_supp/memory_frac_fcp.csv};
\nextgroupplot[title={\dataset, three-way}, ylabel={$\Delta$ mAP$_\text{ST}$}, ymin=0, ymax=9]
\addplot+[appleteal, xshift=-1.2pt, fracline] table[x=f, y=i1geo, y error=i1geosd, col sep=comma]{csvs_supp/memory_frac_fce_thirds.csv};
\addplot+[appleteal, dashed, xshift=-0.4pt, fracline] table[x=f, y=i1wemm, y error=i1wemmsd, col sep=comma]{csvs_supp/memory_frac_fce_thirds.csv};
\addplot+[appleblue, xshift=0.4pt, fracline] table[x=f, y=i2geo, y error=i2geosd, col sep=comma]{csvs_supp/memory_frac_fce_thirds.csv};
\addplot+[appleblue, dashed, xshift=1.2pt, fracline] table[x=f, y=i2wemm, y error=i2wemmsd, col sep=comma]{csvs_supp/memory_frac_fce_thirds.csv};
\nextgroupplot[title={\ourdataset, three-way}, ymin=-0.6, ymax=3,
  legend style={font=\scriptsize, draw=none, fill=none, at={(-0.16,-0.42)}, anchor=north, row sep=-1pt, column sep=6pt}, legend columns=2,
  legend cell align=left]
\addplot+[appleteal, xshift=-1.2pt, fracline] table[x=f, y=i1geo, y error=i1geosd, col sep=comma]{csvs_supp/memory_frac_fcp_thirds.csv};
\addlegendentry{prototypes, GeoRSCLIP}
\addplot+[appleteal, dashed, xshift=-0.4pt, fracline] table[x=f, y=i1wemm, y error=i1wemmsd, col sep=comma]{csvs_supp/memory_frac_fcp_thirds.csv};
\addlegendentry{prototypes, WeMM}
\addplot+[appleblue, xshift=0.4pt, fracline] table[x=f, y=i2geo, y error=i2geosd, col sep=comma]{csvs_supp/memory_frac_fcp_thirds.csv};
\addlegendentry{neighbor vote, GeoRSCLIP}
\addplot+[appleblue, dashed, xshift=1.2pt, fracline] table[x=f, y=i2wemm, y error=i2wemmsd, col sep=comma]{csvs_supp/memory_frac_fcp_thirds.csv};
\addlegendentry{neighbor vote, WeMM}
\end{groupplot}
\end{tikzpicture}
\vspace{-6pt}
\caption{\textbf{Gain of \mtcs from labels of its own archive} against the labeled fraction: $\Delta$mAP$_\text{ST}$ on the unlabeled locations, over \mtcs on the same locations; mean and standard deviation over five random draws, with the two-way (top) and the three-way vote (bottom). \ourdataset is labeled in blocks of $4{\times}4$ tiles. Solid: GeoRSCLIP ViT-L/14; dashed: WeMM-Emb.\ 9B.}
\label{fig:memory_frac_sup}
\vspace{-8pt}
\end{figure}
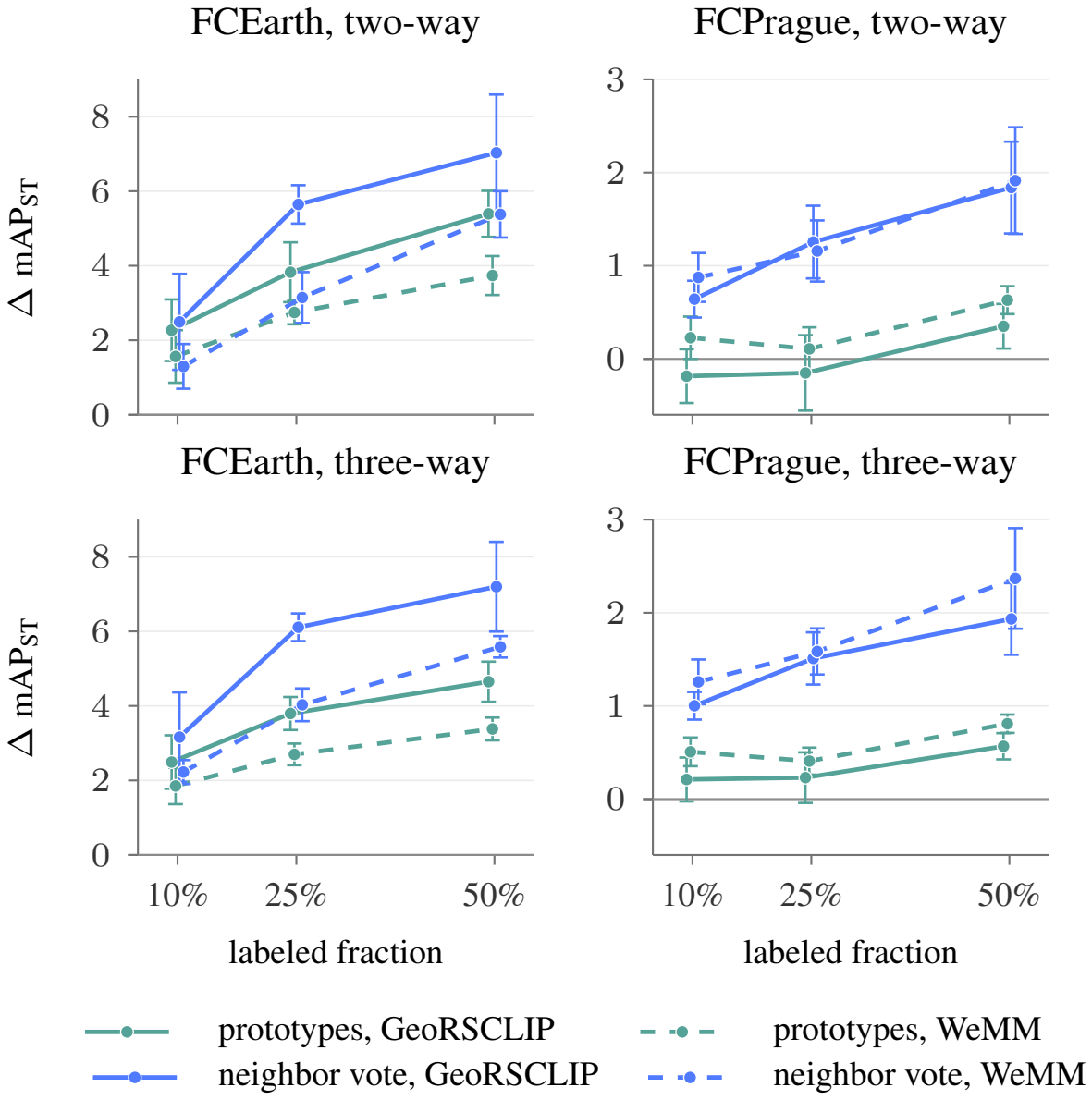

\paragraph{Labels of another dataset help little.}
With the other dataset as memory and the two-way vote, \mtcs changes by $-0.4$ to $+1.6$ mAP$_\text{S}$, and no difference is significant (\Cref{tab:memory_sup}). The three-way vote, which leaves the text two thirds of the weight, does better: $+0.1$ to $+2.1$ mAP$_\text{S}$, significant for prototypes with WeMM-Emb.\ 9B on both datasets, and no significant loss anywhere. On \ourdataset, the neighbor vote adds to where and when together with both weightings, $+0.8$ to $+0.9$ mAP$_\text{ST}$ with GeoRSCLIP and $+0.9$ to $+1.2$ with WeMM-Emb.\ 9B. More than a quarter of the queries of \ourdataset (11 to 13 of 42) name a state that \dataset never shows, \eg, \emph{pier} or \emph{rooftop solar}, and keep their score. Across domains, labeled images add little to what the text already gives.

\paragraph{A few labels of the same archive go a long way.}
We label a random 10, 25, or 50\% of the archive, five times each, and score the rest (\Cref{fig:memory_frac_sup}). With only 10\% of \dataset labeled, the neighbor vote adds 2.5 mAP$_\text{ST}$ with GeoRSCLIP and 1.3 with WeMM-Emb.\ 9B with the two-way vote, and 3.2 and 2.2 with the three-way vote; with 50\%, the gains reach 7.0 and 5.4, and 7.2 and 5.6. Prototypes add 2.3 to 5.4 mAP$_\text{ST}$ with GeoRSCLIP and 1.6 to 3.7 with WeMM-Emb.\ 9B, about as much with either vote. The gain grows with the labeled fraction, and no draw loses significantly in mAP$_\text{S}$ or mAP$_\text{ST}$. On \ourdataset, the neighbor vote grows from $+0.6$ to $+1.3$ mAP$_\text{ST}$ at 10\% to $+1.8$ to $+2.4$ at 50\%, mostly through when, while prototypes stay between $-0.2$ and $+0.8$. This setting is no longer zero-shot: it measures what a user gains by labeling part of an archive, with \mtcs as the starting point that needs no labels.

\paragraph{Unlabeled sequences of the same region do not help.}
On \ourdataset, calibration costs GeoRSCLIP 0.8 mAP$_\text{S}$ on the full image and 0.4 with the grid, and leaves WeMM-Emb.\ 9B unchanged ($-0.1$). When does not move: the division rescales all steps of a location alike, so it keeps their order for an addition or a reduction. Where loses, likely because a place that varies much is also a place where changes happen. On \dataset, whose satellite images the Czech orthophotos do not resemble, calibration costs WeMM-Emb.\ 9B 3.0 mAP$_\text{S}$ and GeoRSCLIP nothing.

\paragraph{Other variants.}
More neighbors help the vote: with $k{=}5$, 10, and 20, mAP$_\text{ST}$ grows with $k$ in all eight settings of the other dataset and of the two halves below. Splitting each dataset into two halves, each scored with the other as memory, agrees with the draws at 50\%. Calibration is worst with five place neighbors.

\paragraph{The text remains the vocabulary.}
Without labels of the test archive, a memory adds little: with either vote, the other dataset adds at most 2.1 mAP$_\text{S}$ and 1.2 mAP$_\text{ST}$, and unlabeled sequences add nothing. Labels of the same archive do help, up to $+7.2$ mAP$_\text{ST}$ on \dataset with half of it labeled and $+3.2$ with a tenth, and \mtcs leverages them without training, through the same z-score vote as its grid.

\FloatBarrier
\section{Qualitative Results}\label{sec:qual_sup}
\definecolor{fcsaxis}{HTML}{CDD1D7}\definecolor{fcstick}{HTML}{B9BEC6}\definecolor{fcsyear}{HTML}{6A6F78}\definecolor{fcspanel}{HTML}{D5D9DF}
\colorlet{sqaddition}{appleorange}\colorlet{sqreduction}{applepurple}\colorlet{sqtransition}{appleblue}
\tikzset{
  sqdisc/.style={circle, draw=white, line width=0.45pt, text=white, inner sep=0pt, minimum size=7.6pt},
  sqtxt/.style={inner sep=0pt, text=fcsyear!85!black, font=\fontsize{6}{7}\selectfont},
}
\newcommand{\sqrank}[4]{\node[sqdisc, fill=#3, font=\fontsize{5.4}{6}\selectfont\bfseries] at (#1,#2) {#4};}
\newcommand{\sqok}[2]{\node[sqdisc, fill=appleteal, font=\fontsize{4.6}{5}\selectfont] at (#1,#2) {\ding{51}};}
\newcommand{\sqnear}[2]{\node[sqdisc, fill=white, draw=appleteal, line width=0.7pt, text=appleteal!85!black, font=\fontsize{4.6}{5}\selectfont, minimum size=7.2pt] at (#1,#2) {\ding{51}};}
\newcommand{\sqno}[2]{\node[sqdisc, fill=fcsyear, font=\fontsize{4.6}{5}\selectfont] at (#1,#2) {\ding{55}};}
\newcommand{\sqokmark}{\tikz[baseline=-2.2pt]{\node[sqdisc, fill=appleteal, font=\fontsize{4.6}{5}\selectfont] {\ding{51}};}}
\newcommand{\sqnearmark}{\tikz[baseline=-2.2pt]{\node[sqdisc, fill=white, draw=appleteal, line width=0.7pt, text=appleteal!85!black, font=\fontsize{4.6}{5}\selectfont, minimum size=7.2pt] {\ding{51}};}}
\newcommand{\sqnomark}{\tikz[baseline=-2.2pt]{\node[sqdisc, fill=fcsyear, font=\fontsize{4.6}{5}\selectfont] {\ding{55}};}}
\newcommand{\sqyear}[3]{\node[anchor=south west, font=\fontsize{5}{5.4}\selectfont, text=white, fill=black!62, fill opacity=0.82, text opacity=1,
  rounded corners=1pt, inner xsep=1.3pt, inner ysep=1pt] at ([xshift=1.6pt,yshift=1.6pt]#1,#2) {#3};}
\newcommand{\sqbox}[5]{\draw[white, line width=1.15pt, rounded corners=0.8pt] (#2,#3) rectangle (#4,#5);
  \draw[#1, line width=0.6pt, rounded corners=0.8pt] (#2,#3) rectangle (#4,#5);}
\newcommand{\sqpill}[5]{%
  \node[anchor=west, inner xsep=5pt, inner ysep=2.6pt, rounded corners=6.3pt, draw=fcspanel, line width=0.5pt, fill=white,
        font=\fontsize{7.6}{9}\selectfont] (sqp) at (#1,#2) {\hspace{9pt}``#4''};
  \draw[#3, line width=0.9pt] ([xshift=8.2pt,yshift=0.9pt]sqp.west) circle (2.5pt);
  \draw[#3, line width=1.1pt, line cap=round] ([xshift=6.5pt,yshift=-0.9pt]sqp.west) -- ++(-1.9pt,-2.0pt);
  \node[anchor=west, inner xsep=2.6pt, inner ysep=1.2pt, rounded corners=2.4pt, fill=#3!18, text=#3!70!black,
        font=\fontsize{3.9}{4.2}\selectfont\bfseries] (sqb) at ([xshift=4pt]sqp.east) {#5};}
\newcommand{\sqaxis}[3]{\draw[fcsaxis, line width=0.4pt] (#1,#3) -- (#2,#3);
  \foreach \k in {0,...,8} {\draw[fcstick, line width=0.3pt] ({#1+(#2-#1)*\k/8},#3) ++(0,-0.9pt) -- ++(0,1.8pt);}}
\newcommand{\sqgt}[4]{\draw[#1, line width=1.0pt, line cap=round] (#2,#4) -- (#3,#4); \fill[#1] (#2,#4) circle (1.05pt) (#3,#4) circle (1.05pt);}
\newcommand{\sqpred}[4]{\draw[#1, line width=0.7pt, line join=round] ([yshift=-2.2pt]#2,#4) -- ([yshift=-4.4pt]#2,#4) -- ([yshift=-4.4pt]#3,#4) -- ([yshift=-2.2pt]#3,#4);}

\providecommand{\cuzk}[1]{Map base: Archival Orthophoto of the Czech Republic, #1 \copyright\ \v{C}\'UZK.}
We show what \mtcs retrieves on \ourdataset with WeMM-Emb.\ 9B, the model of the main results, for four queries: one addition shared with \dataset (\emph{football field added}), one addition that only \ourdataset has (\emph{railway or tram track added}), one reduction (\emph{building reduced}), and one transition that often passes through another state, such as a construction site (\emph{vegetation to building}; 44\% of its 715 intervals are not consecutive). The answers are not selected: every figure shows the highest-ranked ones, correct or not, and we state the rule behind every single example.

\begin{figure*}[tp]
\centering
\input{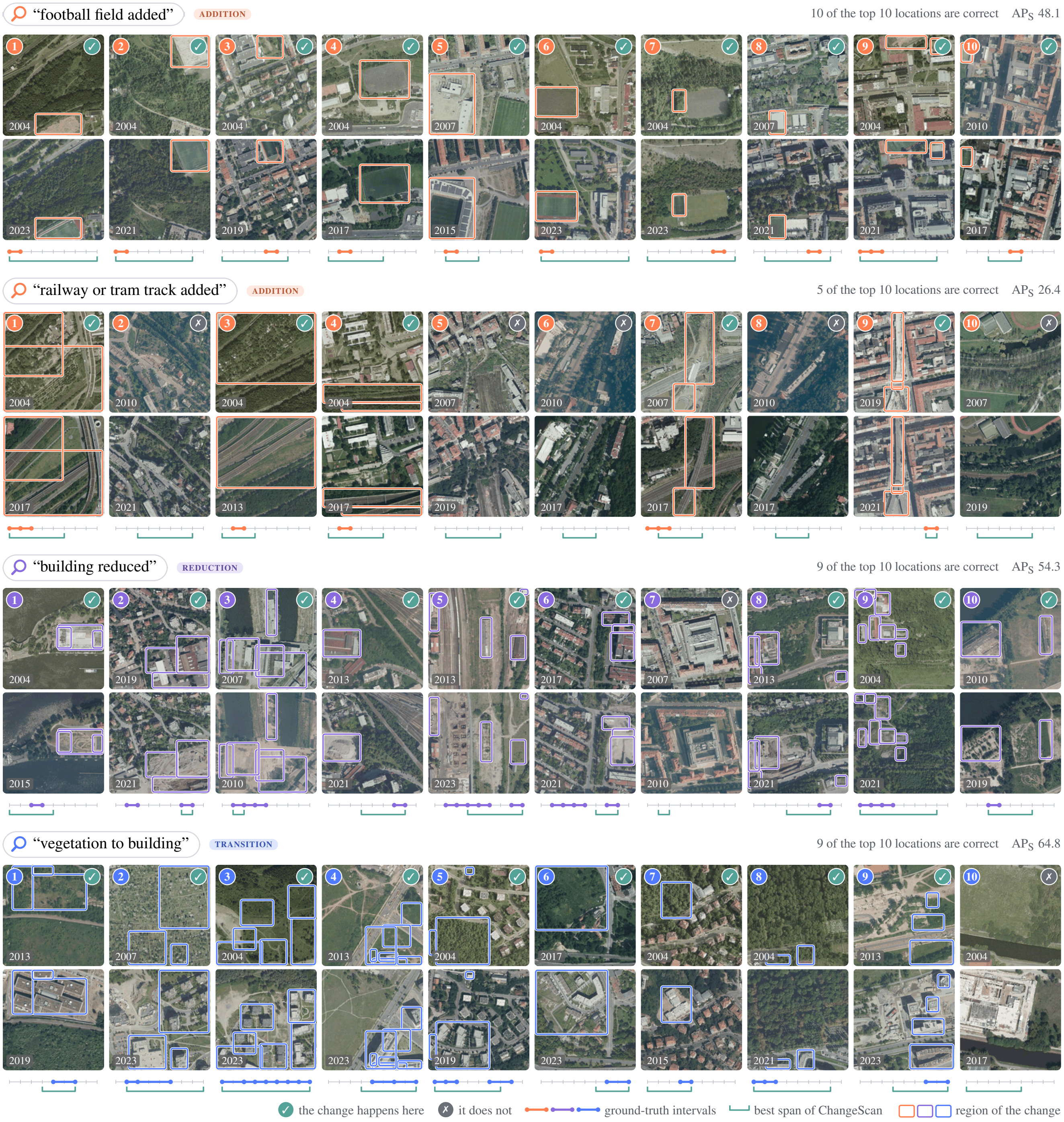}
\vspace{-4pt}
\caption{\textbf{Where.} The ten highest-ranked of the 1,178 locations of \ourdataset for four queries, by \mtcs with WeMM-Emb.\ 9B. Each location is shown by the two images of its best span, the earlier one on top, and the nine flights are the ticks below. \cuzk{2004--2023}}
\label{fig:qual_where}
\end{figure*}

\paragraph{Where.}
\Cref{fig:qual_where} shows the ten highest-ranked locations of each query. Of the forty, 33 are correct, between five and ten per query; the median over the 42 queries is 5.5 of ten. The best span is rarely the ground-truth interval: it is one in 3 of the 33 correct locations, and in the other 30 it is a wider pair that contains one, \eg from 2004 to 2023 for a field laid in 2007. Any pair that spans the change shows it, which is why \emph{where} scans spans. The errors are informative. One of the five errors of the railway query is a rail yard that is removed, not added.

\begin{figure*}[tp]
\centering
\input{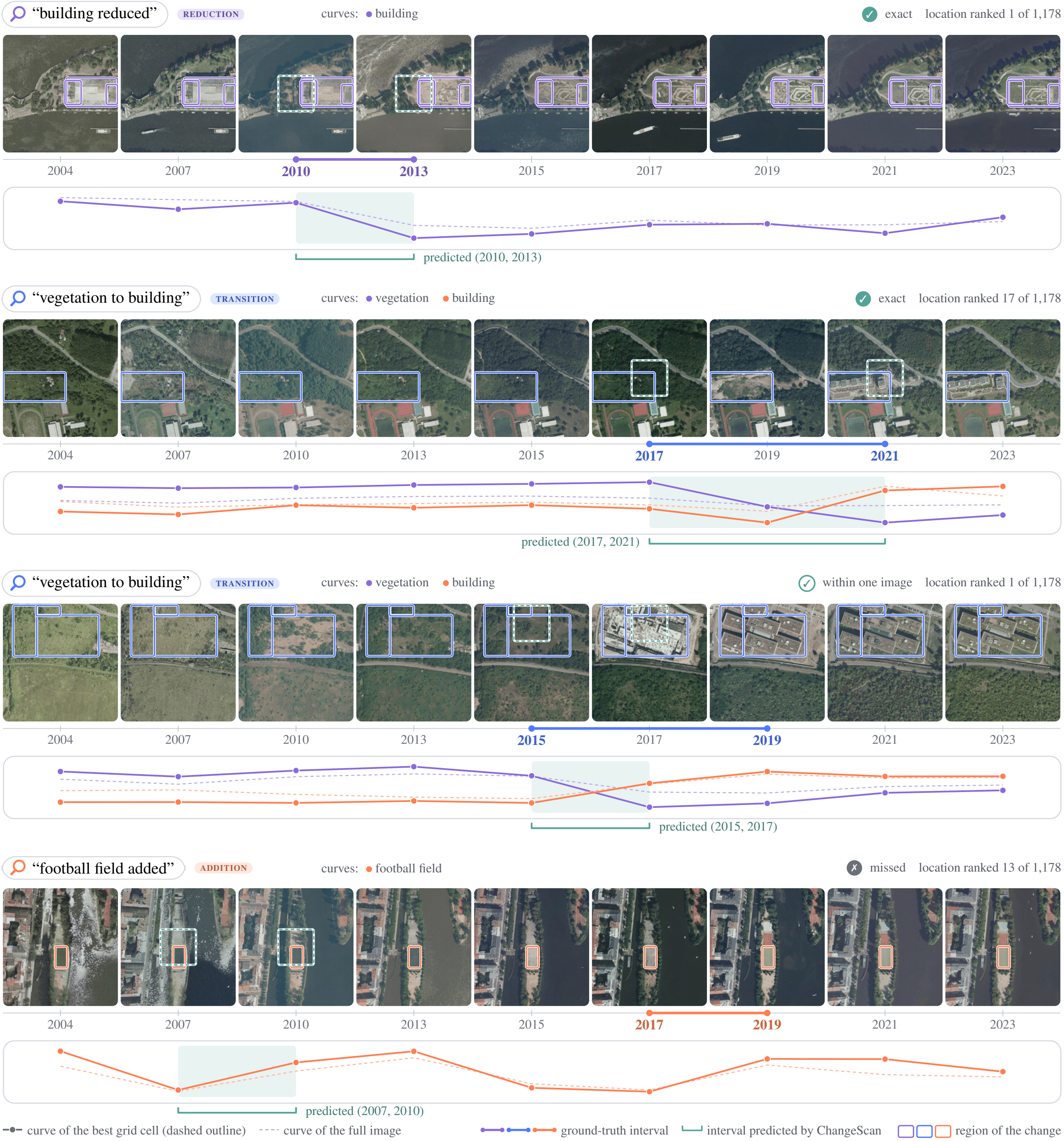}
\vspace{-4pt}
\caption{\textbf{When.} Four positive locations with their nine flights, the ground-truth interval, and the interval that \mtcs predicts, two exact and two not. Below, the similarity curves of the query states, each panel on its own scale. \cuzk{2004--2023}}
\label{fig:qual_when}
\end{figure*}

\paragraph{When.}
\Cref{fig:qual_when} follows four positive locations through their nine flights. In the first two, the predicted interval is exact, and the curves show why: the curve of \emph{building} falls at the step where the buildings on the river bank are demolished, and for the transition, the curve of \emph{vegetation} falls in 2019, when the ground is cleared, while the curve of \emph{building} rises only in 2021. The step that ends one state and the step that starts the other are found separately, so the interval need not be consecutive. The other two locations are failures. In the third, the building is still under construction in 2017 but already looks like one, and \mtcs ends the interval one flight early. In the fourth, a pitch that exists from 2004 is dug up in 2015 and relaid in 2019. The predicted interval is (2007, 2010), where the curve recovers from a dip in a single flight, and the true one is only its second choice.

\begin{figure*}[tp]
\centering
\input{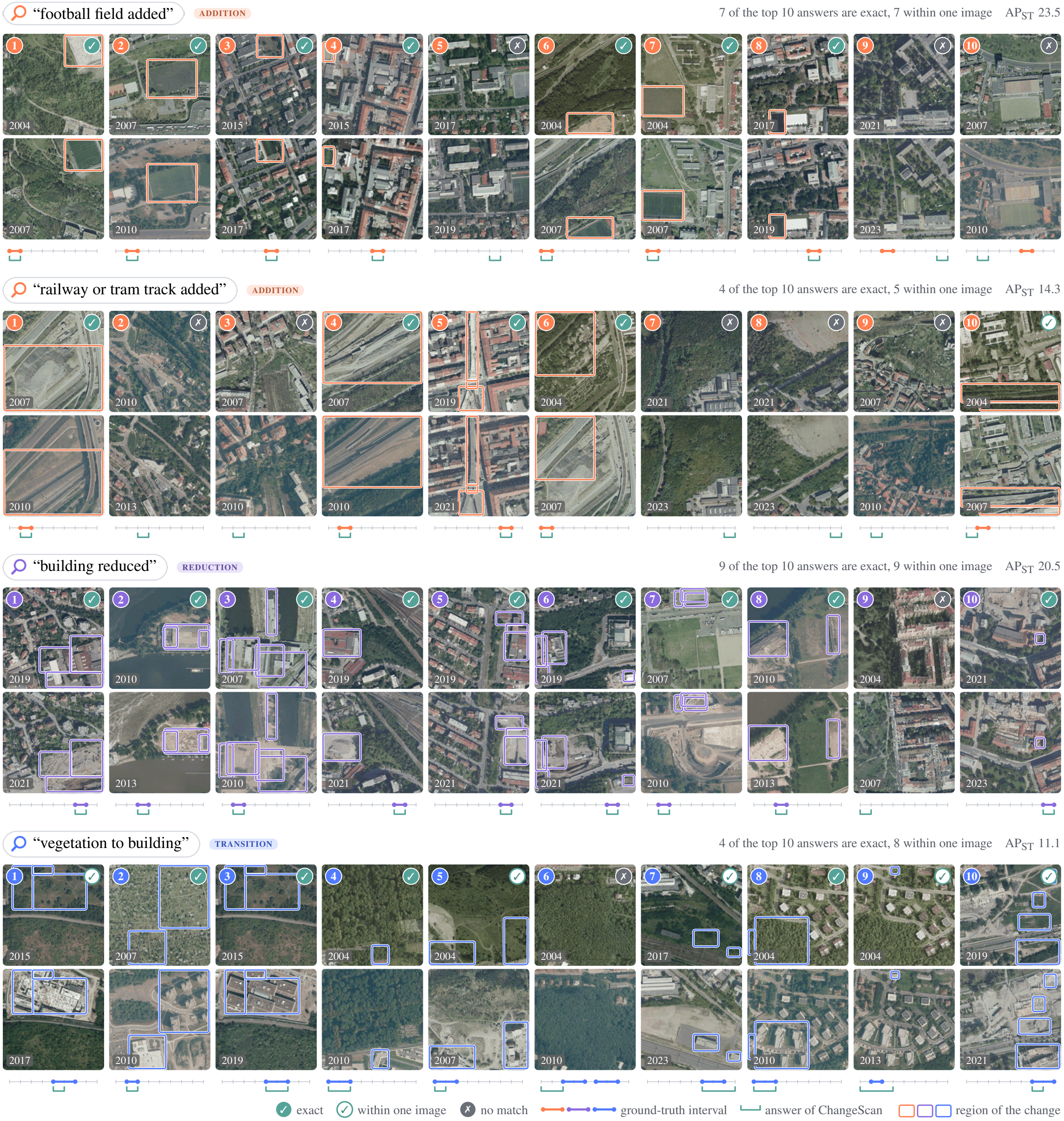}
\vspace{-4pt}
\caption{\textbf{Where and when.} The ten highest-ranked answers of the whole archive, of 9,424 steps for an addition or a reduction and 42,408 intervals for a transition, by \mtcs with WeMM-Emb.\ 9B. Each answer is a location and an interval, shown by its two images. \cuzk{2004--2023}}
\label{fig:qual_st}
\end{figure*}

\paragraph{Where and when.}
\Cref{fig:qual_st} ranks the intervals of all locations together. Nine of the ten first answers to \emph{building reduced} are exact, seven for the football field, and four for the railway. The transition is harder: four of ten are exact and eight fall within one image, because the end of a construction site is hard to date from above. Most errors are in space rather than in time: of the 10 answers that match no interval, exactly or within one image, 7 are at locations without the change.

\paragraph{Compared with the baselines.}
\Cref{fig:qual_compare_add,fig:qual_compare_red,fig:qual_compare_tra} place the five first answers of \mtcs next to those of the strongest baseline of each family. For the addition, the methods that read the pair with a model trained or prompted for it are as good as \mtcs: all five answers of Text-ITSR and four of the reranker are exact, against four for \mtcs. A new football field is what a pair model sees best, an object that is there in the later image. For the reduction, \mtcs is the only method whose five answers are all exact, although Text-ITSR has the higher AP$_\text{ST}$ over the whole ranking (32.3 against 20.5). For the transition, only three baselines have an exact answer among their five, SAM~3, classification, and linear segmentation, and several answer with a wide span, from the first meadow to the last building. Segmenters and change detectors return fields and meadows for the football field: only one of the ten answers of SAM~3 and DynamicEarth is correct. Temporal choice answers the reduction with the last step of five sequences, (2021, 2023), and one of the five is correct.

\paragraph{Why the baselines fail.}
\Cref{fig:qual_failures} shows one failure per family, each found by searching the rankings rather than by browsing: the first answers of a baseline that match no interval, and the intervals that \mtcs ranks in its first ten and a baseline ranks last. \emph{Classification} gives one label to an image, and the label of an unchanged meadow flips to football field when it is mown in stripes (a). \emph{Segmentation} scores a pair by area: a crop field is segmented as football field when it is green, so the first answer of SegEarth-OV is a field in two seasons (b). \emph{Change detection} finds the place but not the time: the pair with the largest changed area is the end of the construction, not the removal of the parking lot (c). The \emph{pair reranker} misses a reduction: the building is gone from the later image, and the true step gets its lowest score (d). Asked to choose the interval, the \emph{MLLM} picks the one visible change of the sequence, and gives the same answer to four different queries (e). A \emph{change point} has no direction: the first answer to an addition is the step where the construction site ends (f). \mtcs avoids these errors by construction: it compares the curves of the queried states, in the queried direction, and asks that the state is present.

\section{Limitations}\label{sec:limits_sup}
\paragraph{Within the image.}
\mtcs localizes a change at two scales: the image-level, and the best cell of a $3{\times}3$ grid, \eg, about $85{\times}85$\,m on \ourdataset. It does not return the region that changed. The grid helps most when a change is about the size of a cell: it adds 5.2 to 6.9 mAP$_\text{S}$ for boxes that cover between $1/81$ and $1/3$ of the image, but only 0.4 for smaller ones, which are diluted within a cell as they are within the image (\Cref{sec:grid_boxes_sup}). Small objects, such as a swimming pool, which covers 0.2\% of a tile of \ourdataset, therefore remain hard to find. A segmentation model could refine the cell that \mtcs points to, at the cost of a pass over the images that it selects.

\paragraph{Time.}
An interval can only be as precise as the archive is dense. On \ourdataset, flights are two to three years apart, so a change is dated to such a gap, and a change that appears and disappears between two flights, \eg, a temporary construction site, leaves no trace. Changes visible at the time of a flight count, even when they are seasonal: fields photographed at different stages of the growing season alternate between vegetation, bare soil, and dry field, which makes some queries frequent and repetitive (\Cref{sec:dataset_sup_fcp}).

\paragraph{Vocabulary.}
\mtcs sees a state through a frozen VLM, so it finds what the VLM can name and separate. Wording matters for CLIP models: rewriting each state with a synonym costs GeoRSCLIP 3.6 mAP$_\text{S}$, and with a description 6.8, while MLLM embedders lose at most 2.6 (\Cref{sec:text_sup}).

\paragraph{Annotation.}
Labels are only as specific as what an annotator can tell from above. When the use of a site is unclear at 50\,cm per pixel, the annotator may choose a broader term of the palette, \eg, \emph{sports field} for a football pitch with faint markings, or \emph{settlement} for garden cabins among trees, and the change is then missing from the ground truth of the narrower query. Every method is scored against the same labels, so the comparison between methods holds, but absolute APs can be underestimated, most for narrow queries such as \emph{football field added}.

\paragraph{Where and when together.}
Spatio-temporal localization remains far from solved. Across 18 VLMs, \mtcs reaches at most 38.4 mAP$_\text{ST}$ on \dataset and 15.9 on \ourdataset, and every baseline is lower. Its scores rank the candidates of one query, but they are not probabilities and are not calibrated across queries. A user thus gets a ranking to inspect, not a decision whether a change happened.

\clearpage

\begin{figure*}[tp]
\centering
\input{plots/sup_qual_compare_0}
\vspace{-4pt}
\caption{\textbf{\mtcs and eight baselines, where and when: an addition.} One row per method, the strongest of each family of Table~2 of the main paper on \ourdataset; AP$_\text{ST}$ is that of the method for this query. \cuzk{2004--2023}}
\label{fig:qual_compare_add}
\end{figure*}

\begin{figure*}[tp]
\centering
\input{plots/sup_qual_compare_1}
\vspace{-4pt}
\caption{\textbf{\mtcs and eight baselines, where and when: a reduction.} As \Cref{fig:qual_compare_add}. \cuzk{2004--2023}}
\label{fig:qual_compare_red}
\end{figure*}

\begin{figure*}[tp]
\centering
\input{plots/sup_qual_compare_2}
\vspace{-4pt}
\caption{\textbf{\mtcs and eight baselines, where and when: a transition.} As \Cref{fig:qual_compare_add}. \cuzk{2004--2023}}
\label{fig:qual_compare_tra}
\end{figure*}

\begin{figure*}[tp]
\centering
\input{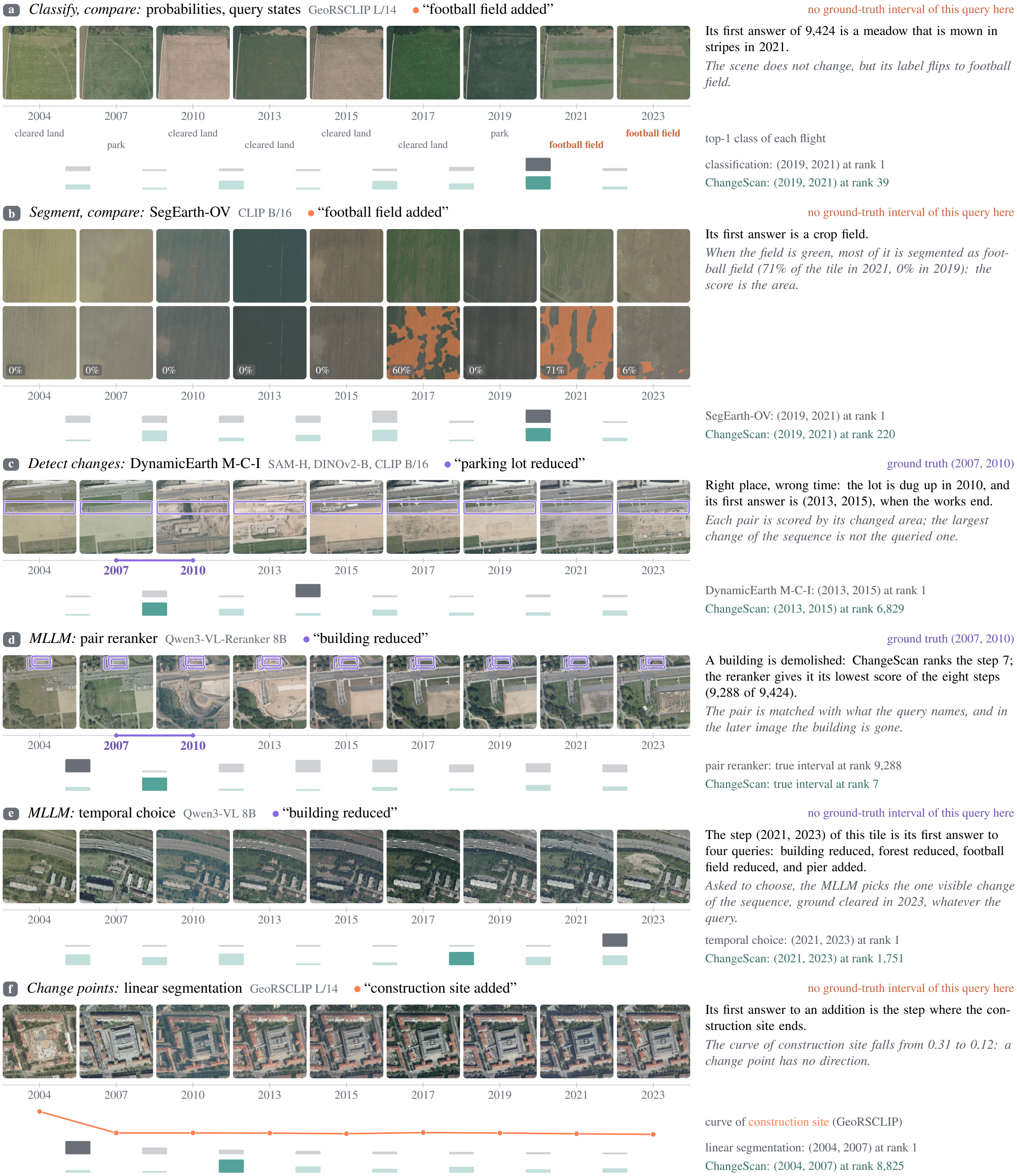}
\vspace{-2pt}
\caption{\textbf{Why the baselines fail,} one example per family. Under each sequence, the scores of the eight steps by the baseline (grey) and by \mtcs (teal), and what the baseline saved: the top-1 class of each flight (a), the area segmented as football field (b), and the curve (f). \cuzk{2004--2023}}
\label{fig:qual_failures}
\end{figure*}

\FloatBarrier

\end{document}